%% file: main.tex
\documentclass{article}
\usepackage{microtype}
\usepackage{graphicx}
\usepackage{booktabs}
\usepackage[hyperfootnotes=false]{hyperref}
\usepackage[preprint]{icml2027}
\usepackage{amsmath,amssymb}
\graphicspath{{figures/}}
\newif\ifspectralreview
\spectralreviewfalse
\definecolor{spectralred}{RGB}{196,18,26}
\newcommand{\spectralchanges}{\ifspectralreview
  \color{spectralred}\hypersetup{linkcolor=spectralred,citecolor=spectralred}\fi}
\DeclareRobustCommand{\spectraledit}[1]{{\spectralchanges #1}}
\newif\ifformalreview
\formalreviewfalse
\DeclareRobustCommand{\formaledit}[1]{%
  \begingroup
  \ifformalreview\color{spectralred}\hypersetup{linkcolor=spectralred}\fi
  #1\endgroup}
\newcommand{\E}{\mathbb{E}}
\newcommand{\fig}[2]{\centering\includegraphics[width=\linewidth]{fig#1}\caption{#2}\label{f#1}}
\icmltitlerunning{Stable but Wrong}
\hypersetup{pdfsubject={Preprint},pdfauthor={Zhiguo Zhao, Sanshan Gao, Xiaoxi Hu, Can Xu, Senyun Kuang, Wu Peng, Zhengxian Chen, Yue Cui, Hongming Li, Shulin Wu, Jun Li}}
\begin{document}
\twocolumn[
\icmltitle{Stable but Wrong: Revisiting Flow Matching\texorpdfstring{\\}{ }Uncertainty in Autonomous Driving}
\icmlsetsymbol{cor}{*}
\begin{icmlauthorlist}
\icmlauthor{Zhiguo Zhao}{tongji}\hspace{0.48em}
\icmlauthor{Sanshan Gao}{polyu}\hspace{0.48em}
\icmlauthor{Xiaoxi Hu}{thu}\hspace{0.48em}
\icmlauthor{Can Xu}{quorra}\hspace{0.48em}
\icmlauthor{Senyun Kuang}{thu}\hspace{0.48em}
\icmlauthor{Wu Peng}{quorra}
\\
\icmlauthor{Zhengxian Chen}{thu}\hspace{0.48em}
\icmlauthor{Yue Cui}{quorra}\hspace{0.48em}
\icmlauthor{Hongming Li}{quorra,cor}\hspace{0.48em}
\icmlauthor{Shulin Wu}{quorra}\hspace{0.48em}
\icmlauthor{Jun Li}{thu}
\end{icmlauthorlist}
\icmlaffiliation{tongji}{Tongji University}
\icmlaffiliation{polyu}{The Hong Kong Polytechnic University}
\icmlaffiliation{thu}{Tsinghua University}
\icmlaffiliation{quorra}{Quorra}
\icmlcorrespondingauthor{Hongming Li}{lihongmin@quorra.com}
\icmlkeywords{Autonomous driving, flow matching, motion planning, uncertainty quantification}
\vskip 0.3in
]
\begin{abstract}
\textbf{Does a stable generation process imply a reliable driving decision?} In robotic manipulation, denoising acceleration (\textit{accel}) measures velocity variation along a single flow-matching trace to detect failures without resampling. We evaluate \textit{accel} in autonomous driving and identify two limitations. Equivalent representations can reverse its correlation with predictive dispersion without changing the plan, and identical generation traces can conceal different decision risks. In a Gaussian family, one directional derivative reduces the minimax error for projector rank identification from 29.29\% to zero. We introduce representation-invariant Prediction Revision and a Jacobian estimator of local violation probabilities. \textbf{A single backward pass} through the generative planner reveals how sensitive a driving decision is to its initial noise, without additional training, repeated sampling, or explicit Jacobian construction. Compared with \textit{accel}, our method raises contact prediction AUROC from 0.658 to 0.793 and reduces logged overlap by 9.76\% on nuPlan. In NAVTEST replanning with a fine-tuned four-step flow matching planner, it reduces new-contact rates by 13.36\% under logged traffic and 14.87\% with follower response.
\end{abstract}
\printAffiliationsAndNotice{}
\input{sections/start}
\input{sections/framework}
\input{sections/related}
\input{sections/geometry}
\input{sections/method}
\input{sections/benchmark_v2}
\input{sections/experiments_new_v2}
\input{sections/close}
\label{end:main-body-v2}

\section*{AI Disclosure Statement}
OpenAI Codex assisted with research design, mathematical derivations, experiment implementation and execution, analysis, figures, and the drafting of this article and its appendix. The appendix distinguishes archived analyses, new conditional experiments and simulator interventions.

\section*{Impact Statement}
This work examines signals that could influence how autonomous vehicles evaluate a proposed plan. An internal statistic can be informative about dispersion while offering limited warning of contact after accounting for the plan and surrounding traffic. Using such a signal as a safety threshold can miss hazards or trigger unnecessary braking. Our evidence comes from recorded data and simulation. The results motivate evaluation under realistic perception and traffic responses before operational use.

\bibliography{references,method,extra}
\bibliographystyle{icml2027}

\clearpage
\appendix
\input{supplementary}
\end{document}

%% file: sections/start.tex
\begin{figure}[!t]
\centering\includegraphics[width=\columnwidth]{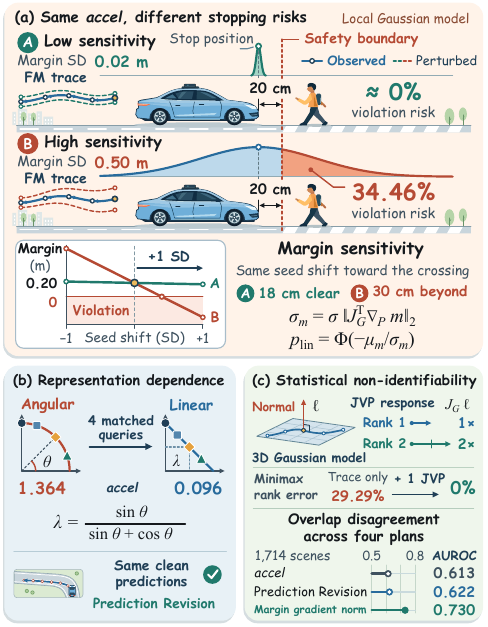}
\caption{\textbf{A single flow trace can conceal different stopping risks.}
\textbf{(a)} Equal gaps hide different sensitivities (unit-peak densities).
\textbf{(b)} Changing coordinates preserves the plan but changes \textit{accel}.
\textbf{(c)} One Jacobian--vector product identifies the projector rank. AUROCs measure how well one plan predicts overlap disagreement among four independent plans in 1,714 scenes.}
\label{fig:limits}
\end{figure}
\section{Introduction}
Imagine an autonomous vehicle approaching a crosswalk. Its generative planner proposes a smooth braking trajectory that stops the vehicle just 20\,cm short of the safety boundary. Would it still stop in time if the planner generated another trajectory? Flow matching (FM) and diffusion planners can generate several plausible trajectories for the same scene~\citep{flowplanner,diffusionplanner,diffusiondrive}. This diversity raises a question. \textbf{How can the driving system tell whether to trust the current trajectory?} Reliable uncertainty estimates can help it anticipate hazards, select safer trajectories and decide when to sample again or replan.

Repeated sampling estimates predictive dispersion from trajectory variance or disagreement, but the cost limits real-time use. \citet[Eq.~(11)]{rao2026geometry} introduced denoising acceleration (\textit{accel}) as an uncertainty proxy for flow matching models. By measuring velocity variation along a single generation trace, \textit{accel} supports failure detection in robotic manipulation without additional training or sampling. \textbf{Does a more stable generation process imply more certain predictions and safer driving decisions?}\looseness=-1

We make two unexpected observations (Fig.~\ref{fig:limits}). \textbf{First, identical trajectories can receive very different uncertainty scores.} On a Pittsburgh left turn (Fig.~\ref{fig:limits}b), switching from angular to linear coordinates lowers the \textit{accel} score from 1.364 to 0.096 without changing a single predicted pose. Across scenes, the correlation with predictive dispersion can even change sign (Fig.~\ref{fig:decision-evidence}a). \textbf{Second, identical generation traces can conceal very different driving risks.} At the crosswalk, two planners can generate the same braking trajectory. Under small perturbations of the initial noise, one still stops safely while the other may cross the boundary. A planner can even be \textbf{Stable but Wrong}, repeatedly making the same unsafe decision. These findings reveal two fundamental problems, \emph{representation dependence} (RQ1) and \emph{statistical non-identifiability} (RQ2).\looseness=-1

Because velocities depend on the representation, we track changes in the predicted final trajectory during generation. Our \emph{Prediction Revision} measure is invariant under equivalent representations at matched queries. \textbf{To understand the uncertainty of a generated trajectory, we need to know more than how it was generated. We also need to know how it would change if the initial noise were perturbed.} We differentiate a scalar physical safety margin with respect to the initial noise. A single backward pass through the generative planner reveals how sensitive a driving decision is to its initial noise, without additional training, repeated sampling, or explicit Jacobian construction. Linearizing the margin gives a local violation probability under Gaussian perturbations, even for differentiable one-step models such as MeanFlow~\citep{meanflow}.\looseness=-1

We evaluate four-step FM (FM4), four-step variance-preserving diffusion (VP4)~\citep{song2021ddim} and MeanFlow. In a Gaussian projection model, we prove that identifying the projector rank from one complete trace incurs a minimax error of \textbf{29.29\%}. One well-chosen directional derivative resolves the ambiguity. Under a fixed NAVTEST policy, the Jacobian estimator raises contact prediction AUROC from \textbf{0.658} (\textit{accel}) to \textbf{0.793}. Relative to \textit{accel}, our method reduces logged overlap by \textbf{9.76\%} across 35,154 open-loop nuPlan test decisions and by \textbf{50.60\%} when candidates disagree on predicted conflict. Across 12,145 initially contact-free NAVTEST windows, replacing \textit{accel} with our method in fine-tuned FM4 reduces the proportion of new-contact windows by \textbf{13.36\%} with logged traffic and \textbf{14.87\%} with follower response.\looseness=-1

Our work distinguishes three closely related concepts in generative planning: generation stability, predictive dispersion and decision risk. Our contributions are threefold.\looseness=-1
\begin{list}{\labelitemi}{\setlength{\leftmargin}{1em}\setlength{\topsep}{2pt}\setlength{\itemsep}{2pt}\setlength{\parsep}{0pt}}
\item We establish two fundamental limitations of single-trace uncertainty estimation. Equivalent representations can reverse the correlation between velocity variation and predictive dispersion. In a Gaussian family, one directional derivative reduces the minimax projector rank identification error from 29.29\% to zero.\looseness=-1
\item We introduce representation-invariant Prediction Revision and a Jacobian estimator of local violation probabilities. Using a single backward pass without additional training, resampling or explicit Jacobian construction, the estimator enables risk-aware trajectory selection for autonomous driving.\looseness=-1
\item Experiments on nuPlan and NAVTEST demonstrate improvements over \textit{accel} in risk identification, decision disagreement detection and both open-loop and closed-loop trajectory selection. Our approach reduces logged overlap by 50.60\% when candidates disagree on predicted conflict and the first-candidate replacement rate by 93.93\% under logged traffic with fine-tuned~FM4.\looseness=-1
\end{list}

%% file: sections/framework.tex
\begin{figure*}[!t]
\centering\includegraphics[width=.90\textwidth]{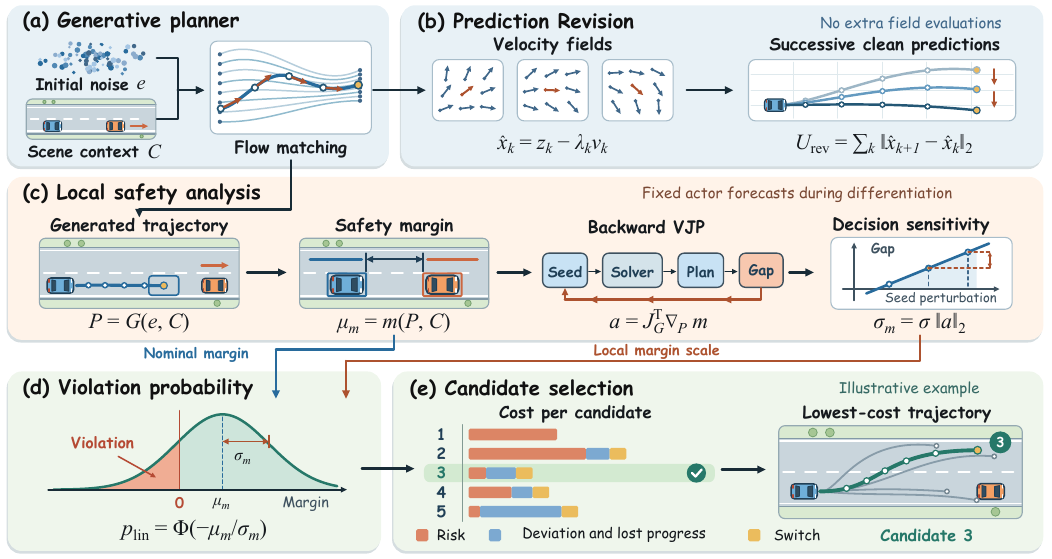}
\caption{\textbf{From generation to candidate selection.}
(a) The planner transforms initial noise and scene context into a trajectory.
(b) Prediction Revision compares successive estimates of the final plan to measure representation-invariant changes during generation.
(c) Independently of Prediction Revision, a reverse pass through the planner measures how the signed safety margin responds to the initial noise.
(d) The shaded tail estimates the probability of a negative margin under small Gaussian perturbations.
(e) Candidate~3 has the lowest total cost after accounting for risk, deviation from candidate~1, lost progress and switching.}
\label{j:3}
\end{figure*}

%% file: sections/related.tex
\section{Related Work}
\textbf{Uncertainty Estimation in Generative Models.} Ensembles quantify disagreement across independently trained models~\citep{ensembles}. For generative models with fixed weights, varying the initial noise induces predictive dispersion. To avoid repeated sampling, \textit{accel} measures velocity variation along a single generation trace. However, flow matching and diffusion admit different parameterizations of the generation process~\citep{lipman2022flow,score,edmcharts}. \spectraledit{\citet{singlestep} recover the posterior covariance of the clean sample by differentiating the velocity field with respect to the current state. \citet{extsimple} use the Jacobian spectral norm to quantify the maximum local sensitivity of generated actions to initial noise.} We investigate what generation stability can reveal about predictive dispersion \mbox{and decision risk}.\looseness=1

\textbf{Risk-Aware Trajectory Planning in Autonomous \mbox{Driving.}}~\mbox{Generative} planners produce diverse candidate trajectories for autonomous driving~\citep{diffusionplanner,diffusiondrive,flowplanner}. Risk-aware planning incorporates uncertainty in surrounding vehicle motion~\citep{tang,racp} and estimates collision probabilities through sampling~\citep{schmerling2017adaptive}. \spectraledit{Even with a fixed traffic forecast, the planner can generate different trajectories as its initial noise varies. However, the spectral norm alone cannot distinguish equally sensitive trajectories that differ in how perturbations affect their safety margins or in their proximity to physical decision boundaries. We capture both factors through the signed safety margin and its gradient with respect to the initial noise to estimate local violation probabilities.}

%% file: sections/geometry.tex
\section{Limitations of Single-Trace Uncertainty~Estimation}\label{sec:theory}
\subsection{Observations and targets}
Given scene $C$ and latent noise $E$, the planner generates a trace $Z$ and decodes a plan $P=g(Z,C)$. At fixed weights, the conditional law of $P$ given $C$ describes resampling variability. A decision $D=d(P,C)$ depends on the plan and context. An outcome $Y$ may also depend on traffic, tracking and replanning. The same maneuver can therefore lead to different outcomes as traffic evolves. We first examine what a single generation trace can reveal about the variability of plans generated under the same scene.

Write $\lambda$ for noise time, decreasing from one to zero during generation, and $t$ for physical time in seconds. For conditionally independent clean and noise samples $X,E$, the path $z_\lambda=(1-\lambda)X+\lambda E$ has a population squared-loss minimizer
\begin{equation}
 v(z,\lambda,C)=\E[E-X\mid z_\lambda=z,C].
\end{equation}
Thus $v$ gives a conditional mean velocity. The derivative with respect to $z$ can carry additional information about the conditional covariance~\citep{singlestep}. The intuition behind \textit{accel} is that variations in these velocities may indicate uncertainty during generation. We therefore begin by examining the information available from field values along a single generation trace.

Given $K\ge2$ reported vectors $w_k$, define the field ratio
\begin{equation}\label{eq:u}
 U=\frac{N}{D_v}=\frac{\sum_{k=0}^{K-2}\|w_{k+1}-w_k\|_2}
 {\sum_{k=0}^{K-1}\|w_k\|_2}.
\end{equation}
For the original flow matching velocities and an inactive denominator floor ($10^{-12}$), $\mathrm{accel}=KU$. We call the VP4 variant \emph{angular tangent variation}. Both $U$ and $\mathrm{accel}$ are dimensionless and can exceed one. For uniform queries on a smooth path of positive length, $KU$ converges to integrated acceleration norm divided by path length (Appendix~\ref{app:continuous-limit}).

\subsection{A controlled change of the reported field}\label{sec:coordinates}
If velocity variation reflects predictive dispersion, its interpretation should remain consistent when the same generation process is expressed in equivalent coordinates. We test this property by changing only the representation of the reported field.

At each query, write the linear state as $y_L=(1-\lambda)\hat x+\lambda\hat e$ for clean and noise estimates $(\hat x,\hat e)$. The same pair defines an angular state $y_A=y_L/q$, with $q=\sqrt{(1-\lambda)^2+\lambda^2}$ and $\theta=\operatorname{atan2}(\lambda,1-\lambda)$. Holding the pair fixed gives two tangents,
\begin{equation}\label{eq:scale}
 w_L=\hat e-\hat x,\qquad w_A=q w_L+(1-2\lambda)y_L/q .
\end{equation}
Differentiating the normalization adds a state term that can vary even for a fixed pair. Network inputs, updates and the decoded plan stay fixed.

\subsection{Opposite associations without estimation error}\label{sec:reverse}
A change in score magnitude alone need not affect how scenes are ranked. We therefore ask whether equivalent representations can also reverse the association between velocity variation and predictive dispersion.

\emph{Proposition.} Let the scene variance $a$ have a nondegenerate distribution on $(0,1/4]$. Interpolate independent $X_a\sim\mathcal N(-1,a)$ and $E\sim\mathcal N(0,1)$ linearly. Observe the exact population field at noise times 1 and $1/2$ along its exact solution or a two-step Euler solve. For $V$ equal to the endpoint variance or the sample variance of at least two independent peer solves in the same scene,
\begin{equation}
 \rho_S(U_L,V)>0>\rho_S(U_A,V).
\end{equation}
Here $\rho_S$ denotes the correlation of population midranks, including ties.

As $a$ increases, the two linear tangents separate in normalized variation, whereas angular variation decreases in stochastic order. This gives opposite associations with the same independent peer variance (Appendix~\ref{sec:population-reversal}).

\subsection{Statistical non-identifiability from one trace}\label{sec:trace-limit}
The preceding result concerns a particular statistic of the generation trace. We now ask whether the entire trace contains sufficient information to identify predictive dispersion.

Consider a three-dimensional standard normal initial state $e$ and an independent Gaussian target with mean zero and covariance $I+3\Pi$. The orthogonal projector $\Pi$ has unknown orientation and rank $r=1$ or 2. Both covariances have full rank, but their total predictive variances are 6 and 9, respectively. Identifying $r$ therefore distinguishes two levels of predictive dispersion. Even given the complete noiseless state and velocity record of one population flow, the minimax error of identifying $r$ is
\begin{equation}
 \inf_{\delta}\sup_{\Pi}\Pr_\Pi(\delta\ne r)=1-1/\sqrt{2}.
\end{equation}

Let $s=1-\lambda$, $p=\Pi e$ and $h_j(s)=\sqrt{(1-s)^2+js^2}$. Gaussian regression gives $z_s=h_4(s)p+h_1(s)(e-p)$. The endpoint reveals $p=z_1-e$, and $(e,p)$ determines the trace. Under a uniform orientation within each rank, only the relative projected energy
\begin{equation}
 W=\|p\|^2/\|e\|^2\sim{\rm Beta}(r/2,(3-r)/2)
\end{equation}
carries rank information. Thresholding $W$ at $1/2$ attains equal error at every orientation and rank. This rule is Bayes optimal under uniform orientations and equal rank priors, proving the matching lower bound (Appendix~\ref{app:minimax-trace}). Simulation gives 29.3748\% error over 200,000 trials per rank (Fig.~\ref{fig:limits-details}b, Appendix~\ref{app:rank-sim}).

\subsection{Identification with one directional derivative}\label{method:trace}
The trace determines $\Pi$ on the plane spanned by $p$ and $e-p$, leaving its action along the normal direction undetermined. We therefore probe this direction with a single Jacobian--vector product (JVP). Let $\ell$ be a unit normal to this plane. For the terminal map $G(e)=(I+\Pi)e$,
\begin{equation}\label{eq:rankjvp}
 J_G\ell=\begin{cases}
 \ell & \text{if } r=1,\\
 2\ell & \text{if } r=2.
 \end{cases}
\end{equation}
Almost surely, $p$ spans the range at rank one and $e-p$ spans the kernel at rank two. Thus one JVP identifies the rank exactly in this family (Fig.~\ref{fig:limits}c). Appendix~\ref{ext:rank} gives the exact query count for arbitrary dimensions and rank pairs.

%% file: sections/method.tex
\section{Representation-Invariant and Decision-Relevant Uncertainty Estimation}\label{sec:method}

\paragraph{Overview.}
The analysis in Section~\ref{sec:theory} reveals two limitations of uncertainty estimation from a single generation trace. To address representation dependence, we introduce Prediction Revision, which compares successive estimates of the final plan in common coordinates (RQ1, Fig.~\ref{j:3}a,b). To access information beyond the observed trace, we differentiate the physical safety margin with respect to the initial noise and use the resulting local violation probability for trajectory selection (RQ2, Fig.~\ref{j:3}c--e).

\subsection{Representation-Invariant Prediction Revision}\label{method:revision}
Since equivalent representations preserve the estimated final plan at matched queries, we measure its revision across solver steps. At each of $K\ge2$ solver queries, we recover the current estimate $\hat x_k$ of the final trajectory. In linear coordinates,
\begin{equation}\label{eq:rev}
 \hat x_k=z_k-\lambda_k v_k,\qquad
 U_{\rm rev}=\sum_{k=0}^{K-2}\|\hat x_{k+1}-\hat x_k\|_2 .
\end{equation}
Angular coordinates recover the same $\hat x_k$ via $\cos\theta_k\,y_{A,k}-\sin\theta_k\,w_{A,k}$. Any invertible encoding of the pair gives identical revisions for matched queries, norm and window. No extra field evaluations are needed. Planar Prediction Revision $U_{\rm XY}$ sums the root mean square displacements over forecast times between successive decoded predictions (Appendix~\ref{app:method}).

Prediction Revision resolves the representation dependence identified in Section~\ref{sec:coordinates}. However, as a statistic of a single generation trace, it remains subject to the information limitation established in Section~\ref{sec:trace-limit}.

\subsection{Jacobian-Based Decision Uncertainty}\label{method:jacobian}
Two plans that stop 20\,cm short of a crosswalk can respond differently to the same perturbation of the initial noise. One may remain behind the crosswalk, while the other crosses the decision boundary. To quantify this difference, we define a signed safety margin $f(e)=m(G(e,C),C)$, where $G$ maps $(e,C)$ to the decoded plan $P$. For collision avoidance we take the minimum separating-axis gap across actors and times under fixed constant-velocity forecasts. Negative gaps indicate overlap (Appendix~\ref{protocol:labels}). The signed margin determines which side of the decision boundary a plan occupies, but does not describe how readily a perturbation can move it across that boundary.

\spectraledit{The Jacobian spectral norm measures the maximum local amplification of noise in action space. Even a large displacement along the boundary can leave the margin nearly unchanged (Appendix~\ref{app:spectral-projection}). We therefore differentiate the margin with respect to all noise coordinates.}

\spectraledit{Section~\ref{method:trace} probes one noise direction with a JVP. Here a single vector--Jacobian product (VJP) gives $\nabla_e f=J_G^\top\nabla_P m$ wherever $f$ is differentiable, for both one-step and multi-step planners. We combine this sensitivity with the nominal margin to estimate the probability of a negative margin.} For $\xi\sim\mathcal N(0,I)$, the first-order approximation
\[
 f(e+\sigma\xi)\approx f(e)+\sigma\nabla_e f^\top\xi
\]
gives a Gaussian margin with
\begin{equation}\label{eq:margin-scale}
 \mu_m=f(e),\qquad \sigma_m^2=\sigma^2\|\nabla_e f\|_2^2 .
\end{equation}
For $\sigma_m>0$, the local violation probability is
\begin{equation}\label{eq:boundary-prob}
 \Pr\{f(e+\sigma\xi)<0\mid e,C\}
 \approx p_{\rm lin}=\Phi(-\mu_m/\sigma_m).
\end{equation}
Here $\Phi$ is the standard Gaussian CDF. The estimate is exact for affine margins. Transforming the physical map and perturbation law together preserves $\sigma_m^2$ under smooth invertible coordinate changes (Appendix~\ref{ext:local}).

\paragraph{Stable but wrong.}
The resulting probability distinguishes two properties of a driving decision: whether the decision violates the safety constraint and whether it changes under perturbations. At a fixed positive margin, $p_{\rm lin}$ rises toward $1/2$ as sensitivity increases. At a fixed negative margin, $p_{\rm lin}\to1$ as $\sigma_m\to0$ (Fig.~\ref{fig:decision-evidence}d). In this regime, the local model predicts persistent violation even as the probability of switching sides, $\Phi(-|\mu_m|/\sigma_m)$, vanishes.

To isolate the contribution of candidate-specific sensitivity, we also evaluate a fixed-scale variant that replaces $\sigma_m$ in Eq.~\eqref{eq:boundary-prob} with a common scale fitted on development data. Before selection penalties, it ranks plans by nominal margin and assigns equal probabilities to plans with the same margin, even when their sensitivities differ. Appendix~\ref{app:fixed-scale} examines the effect on closed-loop replanning.

\subsection{Efficient Estimation and Risk-Aware Planning}\label{method:selection}
\paragraph{Truncated VJP.}
When the cost of differentiating through all solver steps is prohibitive, we retain all $K$ forward steps but backpropagate through only the last $h$ updates. We calibrate the resulting gradient norm with a scalar fitted on development data (Appendices~\ref{ext:truncate} and~\ref{app:truncated-vjp}).

\paragraph{Paired correction.}
When additional samples are available, we use them to correct for deviations from the local linear approximation. We shrink the mean difference in violation indicators for the planner and its linear approximation under paired perturbations by a factor fitted on development data, add it to $p_{\rm lin}$ and clip to $[0,1]$ (Appendices~\ref{ext:hybrid} and~\ref{app:paired-correction}).

\paragraph{Selection.}
Minimizing the estimated violation probability alone can favor plans that deviate substantially from the nominal trajectory or sacrifice driving progress. We therefore balance the estimated violation probability against deviation, lost progress and the cost of switching from the first candidate. We score five candidates by
\[
 L_i=p_i+d_i+\eta\mathbf 1\{i>0\},\quad i=0,\ldots,4.
\]
Here $p_i$ estimates violation probability, $d_i\ge0$ penalizes deviation and lost progress relative to the first candidate ($d_0=0$), and $\eta$ is the switching cost. We minimize $L_i$, breaking ties by the lowest index. The switching cost also permits an exact early exit. Since every alternative has cost at least $\eta$, the first candidate is guaranteed to minimize the objective whenever $p_0\leq\eta$, provided that its generation is independent of batch composition.

%% file: sections/benchmark_v2.tex
\begin{figure*}[!t]
\centering
\includegraphics[width=\textwidth]{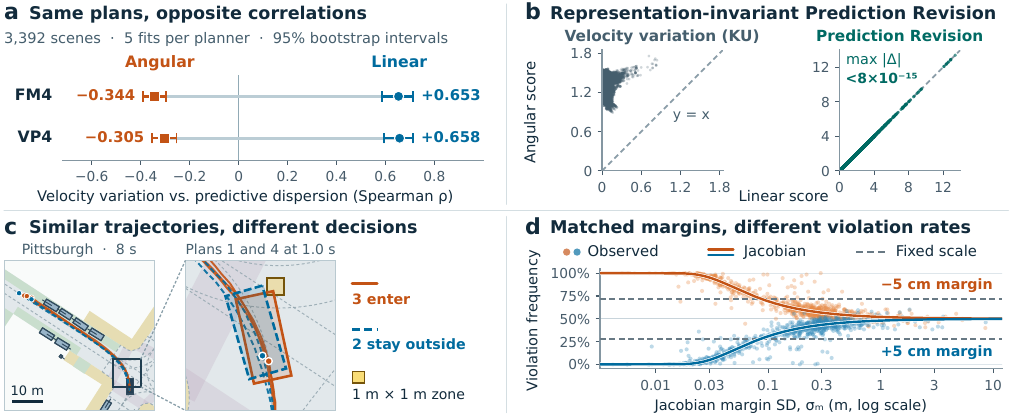}
\caption{\textbf{Representation dependence and decision-relevant uncertainty.}
\textbf{(a)} At fixed queries, changing coordinates reverses the correlation with the planar variance of four independent plans. Points average five fits per planner. Whiskers show 95\% intervals from 10,000 paired bootstrap resamples of 53 recordings.
\textbf{(b)} Each plot pairs linear and angular scores for 33,920 traces. The diagonal marks equality.
\textbf{(c)} The inset shows vehicle footprints at 1.0\,s. Three of five plans enter the square. None overlaps a logged actor.
\textbf{(d)} Each point shows the violation frequency over 128 independent Gaussian perturbations of one of 1,596 FM4 anchors. Solid curves use margins of $\pm5$\,cm. Dashed lines use a fixed scale of 8.56\,cm.}
\label{fig:decision-evidence}
\end{figure*}

\section{Experiments}\label{sec:bench}
We first examine how equivalent representations affect uncertainty estimation and whether Prediction Revision restores consistent measurements. We then evaluate the contribution of local sensitivity to decision uncertainty estimation. Finally, we assess how Jacobian-based trajectory selection affects driving performance in open-loop and closed-loop settings.

\subsection{Experimental Setup}\label{sec:setup}
We evaluate four-step flow matching (FM4), four-step variance-preserving diffusion (VP4), and one-step MeanFlow on nuPlan~\citep{nuplan} and NAVSIM's NAVTEST split~\citep{dauner2024navsim}. We use 3,392 development and 1,728 historical scenes to study predictive dispersion. For local violation probability estimation, we screen 4,224 scenes from 44 recordings. The planning experiments cover 35,154 nuPlan decisions and 12,146 NAVTEST windows.

\formaledit{At each $\pm5$\,cm anchor, we apply 128 Gaussian perturbations ($\sigma=0.1$). At a shared state, all selectors receive the same five candidates. Open-loop plans span 8\,s. On NAVTEST, policies replan every 0.5\,s for 4\,s from their own states using paired noise draws.} \formaledit{We evaluate Jacobian spectral norms in native action and decoded planar coordinates on historical scenes, matched-margin anchors and the open-loop and closed-loop benchmarks (Appendix~\ref{sup:I}).}

\begin{table}[!t]
\caption{\textbf{Estimating predictive dispersion and trajectory overlap.} On 1,728 historical nuPlan scenes \spectraledit{with FM4}, dispersion $\rho$ is the Spearman correlation with the planar variance of four independent trajectories. Overlap AUROC measures detection of logged overlap for the first candidate.}
\label{tab:revision}
\centering\fontsize{8}{9.2}\selectfont
\setlength{\aboverulesep}{1.4pt}\setlength{\belowrulesep}{1.4pt}
\setlength{\tabcolsep}{2pt}
\begin{tabular*}{\columnwidth}{@{\extracolsep{\fill}}lrr@{}}\toprule
Score & Dispersion $\rho\,\uparrow$ & Overlap AUROC $\uparrow$\\\midrule
\textit{accel} & 0.705 & \spectraledit{0.706}\\
Latent Prediction Revision & 0.728 & 0.694\\
Planar Prediction Revision & 0.742 & 0.689\\
Heading Prediction Revision & 0.639 & 0.663\\
Five extra plans & \spectraledit{0.779} & 0.637\\\midrule
\spectraledit{Jacobian spectral norm} & \spectraledit{\textbf{0.805}} & \spectraledit{0.665}\\
\spectraledit{Margin gradient norm} & \spectraledit{0.474} & \spectraledit{0.701}\\
\spectraledit{Negative nominal margin} & \spectraledit{$-0.113$} & \spectraledit{\textbf{0.818}}\\
\spectraledit{Jacobian violation probability} & \spectraledit{0.094} & \spectraledit{0.810}\\\bottomrule
\end{tabular*}
\end{table}

\subsection{Representation Dependence and Predictive Dispersion}\label{sec:dispersion}
We report the same solver queries in linear and angular coordinates, leaving every decoded plan unchanged. The Spearman correlation between velocity variation and predictive dispersion changes from $0.653$ to $-0.344$ for FM4 and from $0.658$ to $-0.305$ for VP4 (Fig.~\ref{fig:decision-evidence}a). To isolate the effect of the coordinates, we hold the first clean and noise estimates fixed across all four queries. The angular tangent still changes with the rotation angle, even though the clean estimate never changes. For FM4, this control reproduces much of the observed angular ranking ($\rho=0.977$, Appendix~\ref{app:frozen-scores}). These results confirm the correlation reversal established in Section~\ref{sec:reverse} and show that the coordinate transformation alone can largely reproduce the observed angular ranking in FM4.

We next evaluate whether Prediction Revision eliminates this representation dependence. Across all 33,920 generation traces, the absolute difference in latent Prediction Revision between linear and angular coordinates remains below $8\times10^{-15}$, and all within-fit rankings agree (Fig.~\ref{fig:decision-evidence}b, Appendix~\ref{app:revision-replay}). These results verify the representation invariance of Prediction Revision established in Section~\ref{method:revision}, preserving both score values and trajectory rankings to numerical precision.

We next test whether closer agreement with predictive dispersion also improves detection of logged overlap. \spectraledit{In Table~\ref{tab:revision}, the Jacobian spectral norm~\citep{extsimple} tracks dispersion most closely ($\rho=0.805$), ahead of five extra plans ($0.779$) and \textit{accel} ($0.705$). Yet its overlap AUROC falls below that of \textit{accel} ($0.665$ vs.\ $0.706$). Negative nominal margin and Jacobian violation probability yield the highest AUROCs ($0.818$ and $0.810$). Closer agreement with dispersion therefore need not improve overlap detection.}

\begin{table}[!t]
\caption{\textbf{Local violation probability estimation at matched safety margins.} We evaluate 1,596 FM4, 1,662 VP4 and 290 MeanFlow anchors at matched nominal margins of $\pm5$\,cm. Extra draws count perturbations and VJPs count reverse passes. MC8 uses violation counts and RMS8 uses continuous margin changes.}
\label{tab:probability}
\centering\fontsize{8}{9.2}\selectfont
\setlength{\aboverulesep}{1.4pt}\setlength{\belowrulesep}{1.4pt}
\setlength{\tabcolsep}{1.5pt}
\begin{tabular*}{\columnwidth}{@{\extracolsep{\fill}}lccrrr@{}}\toprule
& \multicolumn{2}{c}{Computation} & \multicolumn{3}{c@{}}{Brier loss $\downarrow$}\\
\cmidrule(lr){2-3}\cmidrule(l){4-6}
Estimator & Extra draws & VJPs & FM4 & VP4 & MeanFlow\\\midrule
Fixed scale & 0 & 0 & 0.21855 & 0.22208 & 0.16017\\
MC8 & 8 & 0 & 0.21389 & 0.21625 & 0.14065\\
RMS8 & 8 & 0 & 0.19256 & 0.19521 & 0.12972\\
Jacobian & 0 & 1 & 0.19324 & 0.19510 & 0.12761\\\addlinespace[1.5pt]
\begin{tabular}{@{}l@{}}Jacobian +\\paired correction\end{tabular} & 8 & 1 & \textbf{0.19131} & \textbf{0.19396} & \textbf{0.12681}\\\bottomrule
\end{tabular*}
\end{table}

\subsection{Decision Uncertainty near Safety Boundaries}\label{sec:tests}
\spectraledit{Do independently generated plans agree on a driving decision?} In the Pittsburgh left-turn scenario, all five plans turn left, yet only three vehicle footprints enter the marked square (Fig.~\ref{fig:decision-evidence}c, Appendix~\ref{app:pittsburgh}). This example illustrates how plans with the same maneuver can lead to different spatial decisions. We next test whether independent plans agree on predicted overlap under a constant-velocity forecast. They disagree in 171 of 1,714 eligible scenes. Disagreement AUROC is $0.613$ for \textit{accel}, $0.622$ for planar Prediction Revision and $0.730$ for the margin gradient norm (Appendix~\ref{app:plan-disagreement}, Table~\ref{tab:jac-mix}). \spectraledit{The margin gradient thus better identifies scenes where plans disagree on predicted overlap.}

\spectraledit{We next study the response of each plan to local noise perturbations at matched nominal margins of $\pm5$\,cm} (Fig.~\ref{fig:decision-evidence}d, Appendix~\ref{app:matched-margins}). As sensitivity increases, observed violation frequencies tend to rise at $+5$\,cm and fall at $-5$\,cm. These opposite trends confirm the prediction in Section~\ref{method:jacobian}. At a negative margin, low sensitivity makes the violation persist across perturbations, providing direct empirical evidence for the stable-but-wrong phenomenon.

\formaledit{The margin gradient norm tracks the empirical margin standard deviation more closely than the native spectral norm on FM4 ($\rho=0.954$ vs.\ $0.233$), VP4 ($0.960$ vs.\ $0.372$) and MeanFlow ($0.974$ vs.\ $0.611$). Measuring spectral sensitivity in physical coordinates narrows this gap, but the margin gradient remains more strongly correlated with margin variation across all three planners (Appendix~\ref{app:spectral-projection}). With leave-one-recording-out calibration, the margin gradient norm reduces Brier loss by 12.51\%, 10.89\% and 14.19\% relative to the native spectral norm, respectively (Appendix~\ref{app:spectral-calibration}).}

\spectraledit{We apply opposite noise shifts of length $0.1$ to each FM4 anchor (Appendix~\ref{app:spectral-directions}). Along the margin gradient, the median planar RMS distance between paired trajectories is smaller than along the leading right singular vector (0.193 vs.\ 0.230\,m). Yet the plans disagree on predicted overlap more often (74.62\% vs.\ 71.18\%). Larger displacements thus need not change the decision more often.}

\spectraledit{The Jacobian estimator in Section~\ref{method:jacobian} uses the specified noise scale directly, without fitting a calibration coefficient (Table~\ref{tab:probability}, Appendix~\ref{app:transfer}).} Relative to the fixed-scale variant, the Jacobian estimator reduces Brier loss by 11.58\% on FM4, 12.15\% on VP4 and 20.33\% on MeanFlow. With a single backward pass, it outperforms MC8 across all three planners and achieves Brier losses close to those of RMS8. Paired correction further reduces Brier loss in all three settings. \spectraledit{Across planners, sensitivity of the signed safety margin improves local probability estimates.}

\input{sections/selection_tables_v2}

We next evaluate the computational cost of the extensions introduced in Section~\ref{method:selection}. On an A100 at batch size 16, a calibrated two-step VJP achieves a Brier loss of 0.1970 in 96.2\,ms, compared with 0.2149 in 99.0\,ms for Jeffreys-smoothed MC8 (Appendix~\ref{app:batch-timing}). In a separate selection benchmark, early exit reduces sequential selection time from 206.9 to 132.3\,ms (36.07\%) while preserving every selected candidate, and parallel selection takes 110.2\,ms (Appendix~\ref{app:early-exit}). These results demonstrate that truncated differentiation can improve probability estimation at a comparable computational cost, while early exit reduces redundant candidate evaluations.

%% file: sections/selection_tables_v2.tex
\newcommand{\experimenttable}{%
  \centering\fontsize{8}{8.4}\selectfont
  \setlength{\aboverulesep}{1.15pt}\setlength{\belowrulesep}{1.15pt}%
  \setlength{\tabcolsep}{1.5pt}}
\newcommand{\experimentgroup}[2]{%
  \multicolumn{#1}{@{}l@{}}{%
    \setlength{\fboxsep}{0pt}%
    \makebox[0pt][l]{\colorbox{black!7}{%
      \makebox[\linewidth][c]{\rule[-2.65pt]{0pt}{9.6pt}\bfseries #2}}}}}

\begin{table}[!t]
\caption{\textbf{Risk-aware trajectory selection on nuPlan.} Mixed denotes decisions in which one to four of five candidates conflict with the constant-velocity forecast. Net reduction is the number of logged overlaps under \textit{accel} minus that under Jacobian selection. Positive values indicate fewer overlaps with Jacobian selection.}
\label{tab:select-main}
\experimenttable
\begin{tabular*}{\linewidth}{@{\extracolsep{\fill}}lrr@{}}\toprule
\experimentgroup{3}{(a) Overall selection performance}\\\addlinespace[1pt]
Metric & \makebox[33pt][r]{\textit{accel}} & \makebox[40pt][r]{Jacobian}\\\midrule
Predicted conflict (\%) $\downarrow$ & 22.22 & \textbf{18.35}\\
Logged overlap (\%) $\downarrow$ & 8.02 & \textbf{7.23}\\
\end{tabular*}\par\smallskip
\begin{tabular*}{\linewidth}{@{\extracolsep{\fill}}lrrrr@{}}
\experimentgroup{5}{(b) Logged overlap by predicted conflict status}\\\addlinespace[1pt]
Candidate status & Decisions & \shortstack[r]{\textit{accel}\\(\%) $\downarrow$} & \shortstack[r]{Jacobian\\(\%) $\downarrow$} & \shortstack[r]{Net reduction\\(\#) $\uparrow$}\\\midrule
Mixed & 2,966 & 22.66 & \textbf{11.19} & $+340$\\
All conflict & 6,451 & \textbf{18.93} & 19.28 & $-23$\\
All clear & 25,358 & \textbf{3.64} & 3.80 & $-42$\\
No target & 379 & \textbf{0.79} & \textbf{0.79} & 0\\\midrule
Overall & 35,154 & 8.02 & \textbf{7.23} & $+275$\\\bottomrule
\end{tabular*}
\end{table}

\begin{table*}[!t]
\begin{minipage}[t]{\columnwidth}
\captionsetup{type=table}
\caption{\textbf{Risk identification and closed-loop driving performance of fine-tuned FM4.} We use (a) 11,895 eligible NAVTEST windows under a fixed first-candidate policy, (b) 12,145 initially contact-free windows and (c) all 12,146 under logged traffic. Bold marks the better value for each directional metric.}
\label{tab:closed-summary}
\experimenttable
\begin{tabular*}{\linewidth}{@{\extracolsep{\fill}}lrr@{}}\toprule
Metric & \makebox[33pt][r]{\textit{accel}} & \makebox[40pt][r]{Jacobian}\\\addlinespace[1.1pt]
\experimentgroup{3}{(a) Risk identification under fixed execution}\\\addlinespace[1pt]
Contact prediction AUROC $\uparrow$ & 0.658 & \textbf{0.793}\\\addlinespace[1.1pt]
\experimentgroup{3}{(b) New-contact windows under replanning}\\\addlinespace[1pt]
Logged traffic $\downarrow$ & 217 & \textbf{188}\\
Follower response $\downarrow$ & 195 & \textbf{166}\\\addlinespace[1.1pt]
\experimentgroup{3}{(c) Driving performance under logged traffic}\\\addlinespace[1pt]
NC penalty windows $\downarrow$ & 251 & \textbf{227}\\
TTC penalty windows $\downarrow$ & 503 & \textbf{467}\\
DAC penalty windows $\downarrow$ & \textbf{616} & 618\\
Replanning PDM $\uparrow$ & 85.64 & \textbf{85.72}\\
Comfort $\uparrow$ & 98.58 & \textbf{98.60}\\
Mean travel (m) & 20.04 & 19.92\\
First-candidate replacement (\%) & 47.23 & 2.87\\\bottomrule
\end{tabular*}
\end{minipage}\hfill
\begin{minipage}[t]{\columnwidth}
\captionsetup{type=table}
\caption{\textbf{Closed-loop driving safety across generative planners.} New-contact windows ($\downarrow$) among 12,145 contact-free NAVTEST starts. Ref. is \textit{accel} for FM4, angular tangent variation for VP4 and the first candidate for MeanFlow. Superscripts give relative reductions for Jacobian vs. Ref. Bold marks row minima.}
\label{tab:contact-main}
\experimenttable\renewcommand{\arraystretch}{1.197}
\newcommand{\withreduction}[2]{%
  #1\kern.12em\makebox[25pt][l]{\raisebox{2.9pt}{$\scriptstyle\downarrow$\fontsize{6.2}{7}\selectfont\kern.08em#2\%}}}
\begin{tabular*}{\linewidth}{@{\extracolsep{\fill}}lccc@{}}\toprule
& \multicolumn{2}{c}{Main comparison} & \\
\cmidrule(lr){2-3}
Planner & Ref. $\downarrow$ & Jacobian $\downarrow$ & Fixed scale $\downarrow$\\\addlinespace[1.1pt]
\experimentgroup{4}{(a) Logged traffic}\\\addlinespace[1pt]
Fine-tuned FM4 & 217 & \withreduction{188}{13.36} & \textbf{178}\\
Original FM4 & 231 & \withreduction{223}{3.46} & \textbf{211}\\
VP4 & 205 & \withreduction{191}{6.83} & \textbf{180}\\
MeanFlow & 186 & \withreduction{\textbf{185}}{0.54} & \textbf{185}\\\addlinespace[1.1pt]
\experimentgroup{4}{(b) Follower response}\\\addlinespace[1pt]
Fine-tuned FM4 & 195 & \withreduction{166}{14.87} & \textbf{155}\\
Original FM4 & 213 & \withreduction{207}{2.82} & \textbf{195}\\
VP4 & 187 & \withreduction{166}{11.23} & \textbf{156}\\
MeanFlow & 164 & \withreduction{\textbf{162}}{1.22} & \textbf{162}\\\bottomrule
\end{tabular*}
\end{minipage}
\end{table*}

%% file: sections/experiments_new_v2.tex
\begin{figure}[t]
\centering
\includegraphics[width=\columnwidth]{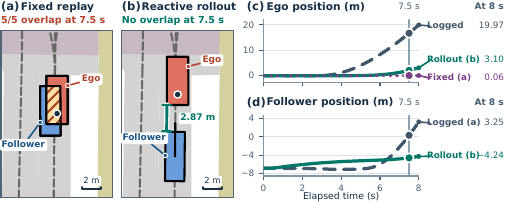}
\caption{\textbf{Stable but wrong in a Boston queue.} All five generated trajectories overlap the logged follower at 7.5\,s. In a separate reactive simulation, repeated replanning and follower response maintain a separation of 2.87\,m at the same time.}
\label{f01}
\end{figure}

\subsection{Open-Loop Trajectory Selection}\label{sec:open}
Across 35,154 nuPlan decisions, Jacobian selection reduces predicted conflict from 22.22\% to 18.35\% and logged overlap from 8.02\% to 7.23\% relative to \textit{accel}, corresponding to 275 fewer overlaps and a 9.76\% relative reduction (Table~\ref{tab:select-main}a, Appendix~\ref{app:paired-overlap}).

Among 2,966 decisions with both conflicting and conflict-free candidates, logged overlap decreases by 50.60\%, and the mean selected signed margin increases from 0.159 to 1.092\,m (Table~\ref{tab:select-main}b). These decisions account for only 8.44\% of the test set but contribute the entire net reduction in logged overlap (Appendix~\ref{app:feasibility}). Appendix~\ref{app:physical-criteria} compares physical selection criteria.

In the Boston queue (Fig.~\ref{f01}, Appendix~\ref{app:queue}), all five plans overlap the logged follower at 7.5\,s. With replanning and follower response, the gap at that instant is 2.87\,m, illustrating how traffic interaction can change the executed outcome.

\subsection{Closed-Loop Driving Safety}\label{sec:closed}
Under a fixed first-candidate policy, the Jacobian estimator improves contact prediction AUROC from 0.658 to 0.793 across 11,895 NAVTEST windows (95\% CI for the gain [0.064, 0.215]). At first disagreement under logged traffic, Jacobian selection chooses a conflict-free alternative in 455 windows where \textit{accel} selects a conflicting plan, with no reverse cases (Appendix~\ref{app:first-disagreement}, Table~\ref{tab:cl-first}).

\formaledit{Jacobian selection lowers new-contact rates for all planners (Table~\ref{tab:contact-main}). For fine-tuned FM4, reductions vs.\ \textit{accel} are 13.36\% under logged traffic and 14.87\% with follower response. Fixed scale yields lower rates than Jacobian for both FM4 checkpoints and VP4 (Appendix~\ref{app:fixed-scale}).} \formaledit{Appendix~\ref{sup:I} further evaluates Jacobian spectral norms, which reduce new-contact rates relative to \textit{accel} with follower response but replace the first candidate substantially more often.}

Under logged traffic, Jacobian selection reduces NC and TTC penalty windows from 251 to 227 and from 503 to 467, respectively (Table~\ref{tab:closed-summary}). The first-candidate replacement rate falls from 47.23\% to 2.87\%, a \textbf{93.93\% relative reduction} (Appendix~\ref{app:executed-motion}). Jacobian selection reduces contact-related penalties and replaces fewer trajectories while maintaining comparable overall driving performance.

%% file: sections/close.tex
\section{Discussion and Conclusion}\label{sec:discussion}
A stable generation process can consistently produce an unsafe driving decision. Among 318 nuPlan scenes classified as stable, six exhibit logged overlap in all five generated plans (Appendix~\ref{app:persistent-errors}). Our analysis explains why velocity variation alone can be misleading. Equivalent representations can reverse its correlation with predictive dispersion, and a single generation trace can leave the response to noise perturbations undetermined.

Prediction Revision restores a consistent measurement across equivalent representations. \spectraledit{On FM4, the Jacobian spectral norm tracks predictive dispersion most closely, yet the margin gradient better predicts how much the safety margin varies. A single backward pass recovers this gradient, which we combine with the signed margin to estimate local violation probabilities.}

Candidate-specific sensitivity improves local violation probability estimation across all three generative planners, while nominal clearance provides a strong criterion for closed-loop trajectory selection. This distinction may reflect the additional effects of tracking, replanning and traffic interaction on executed outcomes. Relative to \textit{accel}, Jacobian selection reduces new-contact rates by 13.36\% under logged traffic and 14.87\% with follower response for fine-tuned FM4. Together, these findings motivate uncertainty estimation grounded in the physical consequences of generated plans.\looseness=-1

%% file: supplementary.tex
\raggedbottom
\section*{Supplementary Material}
\noindent\textbf{Stable but Wrong: Revisiting Flow Matching Uncertainty in Autonomous Driving}

\medskip
\noindent The same plan can have several mathematical descriptions. Appendix~\ref{sup:C} varies the description while fixing the plan. Appendix~\ref{sup:D} varies the initial noise while fixing the scene and, in the boundary experiment, the nominal clearance. Appendices~\ref{sup:G} and~\ref{sup:H} follow the resulting decisions from a shared candidate set to driving under feedback.

\medskip
\noindent\begin{tabular*}{\linewidth}{@{}l@{\extracolsep{\fill}}llr@{}}
\toprule
 & Topic & Main text & Page\\
\midrule
\ref{sup:A} & Theory and proofs & Sections~\ref{sec:theory}--\ref{sec:method} & \pageref{sup:A}\\
\ref{sup:B} & Data and experimental design & Section~\ref{sec:bench} & \pageref{sup:B}\\
\ref{sup:C} & Representation and invariance & RQ1 (\S\ref{sec:dispersion}) & \pageref{sup:C}\\
\ref{sup:D} & Decision sensitivity & RQ2 (\S\ref{sec:tests}) & \pageref{sup:D}\\
\ref{sup:E} & Generators and computation & \S\ref{method:selection} and \S\ref{sec:tests} & \pageref{sup:E}\\
\ref{sup:F} & Behavior and persistent errors & Section~\ref{sec:discussion} & \pageref{sup:F}\\
\ref{sup:G} & Open-loop selection & Section~\ref{sec:open} & \pageref{sup:G}\\
\ref{sup:H} & Closed-loop planning & Section~\ref{sec:closed} & \pageref{sup:H}\\
\ref{sup:I} & Jacobian spectra and risk & \S\ref{sec:setup}--\ref{sec:closed} & \pageref{sup:I}\\
\bottomrule
\end{tabular*}

\newcounter{protocoltable}[section]
\renewcommand{\theprotocoltable}{\thesection.\arabic{protocoltable}}
\newcommand{\protocolcaption}[2]{%
  \refstepcounter{protocoltable}\label{#1}%
  \caption*{\textit{Table \theprotocoltable.} #2}}
\newcommand{\judfig}[2]{\begin{figure*}[t]\centering\includegraphics[width=\linewidth]{jud#1.pdf}\caption{#2}\label{j:#1}\end{figure*}}
\input{sections/appendices/A}
\input{sections/appendices/B}
\input{sections/appendices/C}
\input{sections/appendices/D}
\input{sections/appendices/E}
\input{sections/appendices/F}
\input{sections/appendices/G}
\clearpage
\input{sections/appendices/H}
\clearpage
\input{sections/appendices/I}

\section*{Data and Code Availability}
The driving experiments use nuPlan and NAVSIM under their respective data licenses. Reproduction requires the corresponding planner checkpoints and the data splits described in Appendix~\ref{sup:B}. The Pittsburgh replay in Fig.~\ref{fig:limits-details} uses the nuPlan map and recorded actor states. The Gaussian experiments in Appendices~\ref{app:scalar-reversal} and~\ref{app:rank-sim} are self-contained.

%% file: sections/appendices/A.tex
\section{Theoretical foundations and proofs}\label{sup:A}\label{app:geometry}

We first analyze how coordinate transformations affect velocity-based uncertainty measurements and establish the information limits of a single generation trace. We then derive the representation invariance of Prediction Revision and the local violation probability estimator. Finally, we quantify the approximation errors introduced by linearization, truncated differentiation and finite sampling.

\subsection{Velocity variation in the continuous limit}\label{app:continuous-limit}
We require positive total norm and use a numerical floor of $10^{-12}$. For the original flow matching velocities and an inactive floor, $\mathrm{accel}=KU$, where $U$ is the field ratio in Eq.~\eqref{eq:u}. With constant Euler spacing, state increments give the same ratio up to numerical error. At fixed $K$, $U$ and $\mathrm{accel}$ induce the same ranking before selection penalties are added. We use the full score for selection. For a continuously differentiable velocity along a path on $[0,1]$, exact uniform left samples give
\begin{equation}
 KU \longrightarrow \frac{\int_0^1\|w'(s)\|_2\,ds}{\int_0^1\|w(s)\|_2\,ds}.
\end{equation}
Indeed, uniform continuity makes each difference quotient converge uniformly to the derivative at the left endpoint. The denominator divided by $K$ is a Riemann sum. The omitted final interval vanishes in this limit. At finite resolution its contribution can be decisive.

\subsection{Fixed-query changes of state and clock}
For a nonnegative coefficient pair $(l,h)\ne(0,0)$, let
$z=l\hat x+h\hat e$, $S=l+h$, $R=\sqrt{l^2+h^2}$,
$\lambda=h/S$, $\theta=\operatorname{atan2}(h,l)$ and $q=R/S$.
Holding the estimates locally fixed gives
\begin{align}
 y=z/S&=(1-\lambda)\hat x+\lambda\hat e,\\
 z/R&=\cos\theta\,\hat x+\sin\theta\,\hat e,\\
 w_L&=\hat e-\hat x,\\
 w_A&=\cos\theta\,\hat e-\sin\theta\,\hat x
     =q w_L+\frac{l-h}{RS}z.
\end{align}
In decreasing noise time an Euler proposal defines $\hat x=z-\lambda w_L$ and $\hat e=z+(1-\lambda)w_L$ when $S=1$. An interval average defines a secant by the same algebra, without identifying the underlying instantaneous velocity. A cosine denoiser gives $\hat e=(z-l\hat x)/h$ for $h>0$.
For a new pair $(l',h')$ the local update is
\begin{align}
 z' &=l'\hat x+h'\hat e=S'[y+(\lambda'-\lambda)w_L]\\
    &=R'[(z/R)\cos(\theta'-\theta)+w_A\sin(\theta'-\theta)].
\end{align}
These identities give identical recovered proposals in exact arithmetic when evaluated at the original queries. Re-solving a transformed differential equation may change the queries.

The geometric interpolation between these state scales and clock rates is $y_p=q^{-p}y$, $d\tau_b/d\lambda=q^{-2b}$ for $p,b\in[0,1]$, with origin $\tau_b(0)=0$. Since $q^2=(1-\lambda)^2+\lambda^2\ge1/2$, the transformations are smooth and invertible. The clocks at $b=0,1$ are $\lambda,\theta$. Direct differentiation yields
\begin{equation}
 w_{p,b}=q^{2b-p}
 \left[w_L-p\frac{2\lambda-1}{q^2}y\right].
\end{equation}
The finite set of tangents varies continuously in $p,b$. Its score is continuous for positive denominator. Empirical rank correlations can jump as ties form or separate.

\emph{Adjacent revisions.}
For adjacent local updates that reuse the pair to advance the state (Euler or deterministic DDIM), at consecutive query indices $i,j=i+1$, define $\delta w=w_{L,j}-w_{L,i}$. Since $y_j=y_i+(\lambda_j-\lambda_i)w_{L,i}$, the local estimates change by
$\hat x_j-\hat x_i=-\lambda_j\delta w$ and
$\hat e_j-\hat e_i=(1-\lambda_j)\delta w$.
Consequently
\begin{align}
 w_{A,j}-w_{A,i}&=r_i+q_j\delta w,\\
 r_i&=(\cos\theta_j-\cos\theta_i)\hat e_i\nonumber\\
 &\quad -(\sin\theta_j-\sin\theta_i)\hat x_i.
\end{align}
Here $r_i$ is the rotation with the old pair frozen. The angular numerator is $N_A=N_{\rm rot}+N_{\rm rev}-C$ where the first two terms sum the respective norms and $C\ge0$ is the total triangle-inequality slack. In particular $|N_A-N_{\rm rot}|\le N_{\rm rev}$. The two components need not align. For nonzero speeds, OLS slopes with an intercept on any fixed scalar predictor obey $\beta(\log U)=\beta(\log N)-\beta(\log D)$ when $N,D>0$. Rank correlations do not obey this subtraction.

\paragraph{Which transformations preserve the measurement?}
Write $v=dz/ds$ and $a=d^2z/ds^2$. For $C^2$ transformations $\tilde z(u)=A(u)z(\phi(u))+b(u)$ with $A$ invertible and $\phi$ increasing,
\begin{align}
 \tilde v&=A'z+A\phi'v+b',\\
 \tilde a&=A''z+(2A'\phi'+A\phi'')v
              +A(\phi')^2a+b''.
\end{align}
A smooth nonlinear spatial map also contributes its Hessian on the velocity pair. Changed derivatives need not represent learned revisions. At corresponding knots, any common map $w_i\mapsto cQw_i$, $c>0$, $Q^\top Q=I$, preserves the field ratio $U$ and its rankings if the denominator floor is inactive or jointly scaled. This includes constant similarities, fixed translations of state and affine clock changes. Among fixed invertible linear maps this is necessary for universal equality of the two-knot score. Indeed, take $w_1,w_2$ to be orthogonal unit right singular vectors. The transformed ratio is $\sqrt{\sigma_1^2+\sigma_2^2}/(\sigma_1+\sigma_2)$, which equals $1/\sqrt2$ only for equal singular values. The same necessity holds for universal order preservation including ties, since collinear vectors can achieve the original ratio unchanged. An anisotropic passive coordinate change can instead transport the inner product as $A^{-\top}A^{-1}$ for fixed $A$. For a moving coordinate system one must also undo frame motion before comparing velocities at different times.

Under increasing smooth clocks with positive rate, continuous arc length, total turning of the unit tangent and chord-to-arc ratio are invariant on a regular curve. Curvature magnitude as a function of arc length is clock invariant but scales inversely with uniform dilation. Arc length scales directly. Finite knot changes can alter all polygonal approximations. A moving translation illustrates the limits. For $z_j(u)=z_0+2u+a_j\sin(2\pi u)/(2\pi)$ with $0<a_j<1$, subtract $\sin(2\pi u)/(2\pi)$ from every state. Endpoints stay fixed. At $u=0,1/4,1/2,3/4$ the scores change from $3a_j/8$ to $3(1-a_j)/8$, reversing every distinct order. Higher-frequency translations can make integrated acceleration arbitrarily large. The field ratio $U$ is bounded by 2 by the triangle inequality. A fixed endpoint decoder after inverse transformation preserves the physical law and deterministic decisions. Risk is preserved only when all inputs to the outcome rule and any downstream randomness are also fixed.

\subsection{How a fixed pair can mimic revision}
\label{sec:frozen-proxy}
The preceding decomposition separates changes induced by the coordinate transformation from changes in the estimated plan. To quantify the contribution of the former, we construct a control in which the clean and noise estimates remain fixed throughout generation.

Freeze the very first pair across all queries, with $r=\|\hat x_0\|/\|\hat e_0\|>0$ and cosine $h_0$ between the estimates. In this paragraph let $a_i=\cos\theta_i$ and $b_i=\sin\theta_i$. Define $d(a,b)=\sqrt{a^2+r^2b^2-2rh_0ab}$. The resulting angular ratio is
\begin{equation}
 F(r,h_0)=\frac{\sum_i d(\Delta a_i,\Delta b_i)}{\sum_i d(a_i,b_i)} .
\end{equation}
All linear tangents of the fixed pair coincide. $F$ is an algebraic probe of the score using the first estimate. It does not modify any learned query, proposal or evaluation target. Freezing across all queries also differs from computing the local rotation $r_i$ with each step's own estimates.

\emph{A finite-grid effect.} Under orthogonality $h_0=0$, $F(r,0)$ is strictly decreasing for $r>0$ on both four-query grids used here. The coefficient cosines in order are
$0,1/\sqrt{10},1/\sqrt{2},3/\sqrt{10}$ for linear noise time and $\sin(j\pi/8)$, $0\le j\le3$, for angular time. The corresponding sines are $1,a_3,a_2,a_1$. To certify the sign, substitute $s=r^2/(1+r^2)$ and divide lengths by $\sqrt{1+r^2}$. With $A_i=(\Delta a_i)^2$, $B_i=(\Delta b_i)^2$, $C_j=a_j^2$ and $D_j=b_j^2$, define
\begin{align}
 X_i&=(1-s)A_i+s B_i, &
 Y_j&=(1-s)C_j+s D_j.
\end{align}
If $N=\sum_i\sqrt{X_i}$ and $D=\sum_j\sqrt{Y_j}$ then
\begin{equation}
 2(N'D-ND')=\sum_{i,j}\frac{B_i C_j-A_i D_j}{\sqrt{X_iY_j}} .
\end{equation}
Our integer-arithmetic check partitions $[0,1]$ into 128 equal subintervals. It encloses each radical $\sqrt v$ between $\lfloor\sqrt{10^{28}v}\rfloor/10^{14}$ and this bound plus $10^{-14}$. Linear functions are enclosed by their endpoint extrema. For a positive numerator bound use the lower denominator bound, and for a negative one use the upper bound. At the zero endpoint all terms with vanishing denominator have negative numerators and the conclusion concerns $s>0$. The resulting upper bounds are below $-2.37$ and $-2.57$, respectively, proving strict decrease. Thus with this restriction the frozen ratio ranks exactly by inverse magnitude ratio.

The missing terminal endpoint matters. Adding $(a,b)=(1,0)$ makes either coefficient grid symmetric under swapping the coordinates and reversing the order. This gives $F(r,0)=F(1/r,0)$ on the completed grid. With a uniform angular mesh and fixed $r>0$, the uncompleted ratio satisfies $K F(r,0)\to\pi/2$. Indeed the numerator approaches the quarter-ellipse arc length, and the mean denominator approaches $2/\pi$ times the same integral by complementary angles. The theorem does not assume that the learned pairs are exactly orthogonal or constant. Those restrictions are diagnostic controls.

\subsection{A population sign reversal under independent noise}
\label{sec:population-reversal}
For a pair of scalars define $U(u,v)=|v-u|/(|u|+|v|)$ when the denominator is positive. We use population Spearman correlation with midranks, i.e., Pearson correlation of $H_Z(Z)$ and $H_Y(Y)$, where
$H_Z(z)=\Pr(Z<z)+\Pr(Z=z)/2$.
This accommodates an atom at $U=1$.

\emph{Proposition.}
Let a scene index $a$ have any nondegenerate law on $(0,1/4]$. Conditional on $a$, use the independent straight interpolation $Z_\lambda=(1-\lambda)X_a+\lambda E$ with $X_a\sim\mathcal N(-1,a)$ and $E\sim\mathcal N(0,1)$. The planner uses the exact population velocity, queried at $\lambda=1,1/2$. Follow either the exact ODE or two equal Euler steps. For each run, compare the linear and angular tangent scores of the same trace. Let $V$ be the variance of the resulting endpoint law or the usual sample variance of $m\ge2$ independent peer endpoints conditional on the same scene. Then
\begin{equation}
 \rho_S(U_L,V)>0>\rho_S(U_A,V).
\end{equation}
Both charts yield identical endpoints under the exact population field.

\emph{Proof.}
Gaussian conditioning gives
\begin{align}
 d(\lambda)&=\lambda^2+a(1-\lambda)^2,\\
 w_L(z,\lambda)&=1+
 \frac{\lambda-a(1-\lambda)}{d(\lambda)}
 (z+1-\lambda).
\end{align}
The exact ODE trajectory from noise $e$ is $-(1-\lambda)+\sqrt{d(\lambda)}e$. The Euler midpoint is $(e-1)/2$. Write
\begin{align}
 c_{\rm ex}&=(1-a)/\sqrt{1+a},&
 c_{\rm Eu}&=(1-a)/(1+a).
\end{align}
In each case $c$ decreases strictly in $a$ and $3/5\le c<1$. The two queried linear tangents are $(1+e,1+ce)$. The angular tangents are $(1,(1+ce)/\sqrt{2})$, by local re-expression. The endpoint is $-1+s(a)e$ where $s(a)$ is $\sqrt a$ or $a/(1+a)$, respectively. Thus $s^2$ increases strictly in both cases.

For fixed $e$ the second linear tangent is the convex combination $c(1+e)+(1-c)$. As $a$ increases, this tangent moves monotonically away from $1+e$ toward 1. On the same side of zero as $1+e$, the relative difference $U_L$ increases with this motion. Once the signs differ it equals 1. The order is strict for $e>0$.

For $0<t<1$, put $L=\sqrt{2}(1-t)/(1+t)-1$ and $B=\sqrt{2}(1+t)/(1-t)-1$. The event $U_A\le t$ is $L\le ce\le B$, with probability $\Phi(B/c)-\Phi(L/c)$. Its derivative in $c$ has the sign of
$L\exp(-L^2/(2c^2))-B\exp(-B^2/(2c^2))$.
This is negative if $L\le0$. If $L>0$, then $0<t<(\sqrt2-1)/(\sqrt2+1)$ and $L+B=2\sqrt2(1+t^2)/(1-t^2)-2\le1$. Hence
\begin{equation}
 \log(B/L)>\frac{2(B-L)}{B+L}>
 \frac{B^2-L^2}{2c^2},
\end{equation}
where the first inequality follows by differentiating $\log u-2(u-1)/(u+1)$ for $u>1$, and the second uses $2c>B+L$. Thus $U_A$ decreases strictly in stochastic order as $a$ increases.

Both score laws place positive probability on every open subinterval of $(0,1)$. Consequently the conditional expected midrank of $U_L$ increases strictly with $a$ and that of $U_A$ decreases strictly. For independent peer draws, $V=s^2(a)\chi^2_{m-1}/(m-1)$ in law, so its conditional expected midrank increases strictly. For exact variance, the corresponding order holds almost surely for distinct sampled scene indices. Conditional independence reduces each rank covariance to that between the conditional mean ranks. If $a'$ is an independent copy of $a$, twice this covariance equals
\begin{equation}
 \mathbb E[(f(a)-f(a'))(g(a)-g(a'))],
\end{equation}
with $f,g$ the respective conditional means. This gives the two strict signs. \hfill$\square$

\emph{Three distinct senses of reversal.}
For the common initialization $e=1$ the scores become $(1-c)/(3+c)$ and $(1+c-\sqrt2)/(1+c+\sqrt2)$. For any finite set of distinct variances these induce completely opposite orders. The same result holds throughout an open neighborhood of the chosen initialization. A two-scene interchange is the simplest special case. Under independent noise the proposition asserts opposite signs of two population associations, without asserting a complete reversal of individual scene ranks. These conclusions concern the specified two observations and unregularized ratio. An inactive numerical floor leaves them unchanged.

\subsection{Minimax error for a single Gaussian trace}\label{app:minimax-trace}
The preceding result characterizes the limitations of velocity variation as an uncertainty proxy. We now consider the more general question of how much information any estimator can recover from a complete generation trace.

Here the generation clock $s$ runs from noise to data, and the initial state $Z_0$ equals the initial noise $e$ in Section~\ref{sec:trace-limit}. For $Z_0\sim\mathcal N(0,I_3)$ and an independent centered Gaussian target of covariance $I_3+3\Pi$, let $\Pi$ be an unknown orthogonal projector of rank $r\in\{1,2\}$. Assume the continuous population field of linear interpolation, exact arithmetic and access only to one full state and velocity path. Define $h_j(s)=\sqrt{(1-s)^2+js^2}$, $p=\Pi Z_0$, and $q=Z_0-p$. Gaussian regression acts on each eigenspace by $h'_j/h_j$. Integration gives $z_s=h_4(s)p+h_1(s)q$. The trace and $(p,q)$ are measurably equivalent, since $p=z_1-Z_0$ and the path and its derivative are continuous functions of $(p,q)$.

For each fixed projector, $\|p\|^2$ and $\|q\|^2$ are independent chi-squares with $r$ and $3-r$ degrees of freedom. Thus $W=\|p\|^2/\|Z_0\|^2$ is independent of total length and follows $\mathrm{Beta}(r/2,(3-r)/2)$. Choose rank two for $W>1/2$ and rank one otherwise, assigning any value on the null zero-length event. This Borel rule has constant error $1-1/\sqrt2$, giving the upper bound. For the lower bound put equal prior mass on both ranks and use Haar-uniform orientation within rank. Given nonzero lengths, the two directions have the invariant probability on ordered orthonormal pairs under either rank, by transitivity and uniqueness of this probability. Only $W$ carries rank information. Its densities $1/(2\sqrt w)$ and $1/(2\sqrt{1-w})$ cross at $1/2$. The preceding rule is Bayes optimal. The prior risk lower-bounds worst-case risk over fixed projectors, including for randomized rules. Hence the minimax error equals $1-1/\sqrt{2}$.

Unknown orientation over a continuum and repeated eigenvalues matter. Any two distinct fixed candidate projectors can be distinguished almost surely by comparing their products with $Z_0$. A second independent initial noise draw recovers rank from the span of the projected vectors. A full spatial Jacobian at $s=1/2$ is $1.2\Pi$. In a positive-definite simple-spectrum family, the exact trace $z_s/(1-s)=(I+b\Sigma)^{1/2}Z_0$ with $b=(s/(1-s))^2$ recovers $\Sigma^jZ_0$ for $0\le j\le d$ by Taylor coefficients at zero. The first $d$ columns are almost surely a basis by the Vandermonde determinant, yielding the covariance by a shift of columns. This inverse need not be numerically stable. Neither experiment sets a numerical lower bound for a driving classifier.

The projector experiment is related to rank inference from matrix queries~\citep{matq,traceq,hutchplus}.

\subsection{Exact rank queries after observing a Gaussian flow}\label{ext:rank}

Let $\Pi$ be an unknown orthogonal projector on $\mathbb R^d$ and let $\Sigma=I+3\Pi$. Both candidate covariances have full rank. The target is the multiplicity of the eigenvalue four, equivalently $(\operatorname{tr}\Sigma-d)/3$. Consider the population flow of the interpolation $(1-t)E+tY$ between independent $E\sim N(0,I)$ and $Y\sim N(0,\Sigma)$. Gaussian conditioning gives velocity $(t\Sigma-(1-t)I)C_t^{-1}z$ with $C_t=(1-t)^2 I+t^2\Sigma$. All these matrices commute. Differentiating $z_t=C_t^{1/2}e$ verifies the flow from $e$. In particular,
\begin{align}
 G(e)&=(I+\Pi)e,& J_G u-u&=\Pi u .
\end{align}
The trace determines $\Pi e=G(e)-e$. Conversely $\Pi e$ and $e$ determine the entire trace by splitting $e$ into its two spectral components. Thus the trace supplies one random matrix-vector product. Matrix query and trace estimation have an extensive literature \citep{matq,traceq,hutchplus}. We specify the observation model because changing the oracle or the target changes the query count.

\paragraph{Proposition (two multiplicities).}
For candidate ranks $0\le r<s\le d$, the least total number of products for zero error almost surely at each fixed orientation is
\begin{equation}
 k_*=\min\{r+1,d-s+1\}.
 \label{ext:threshold}
\end{equation}
After observing the trace the cost is $\min\{r,d-s\}$ additional JVPs. Queries may be adaptive and randomized. The claim assumes exact arithmetic and no other observations of the unknown projector.

\paragraph{Proof.}
Use a matrix $Q_{\rm qry}$ with $k$ independent uniform unit columns, the first given by $e/\|e\|$. At rank $a$ the ranks of $\Pi Q_{\rm qry}$ and $(I-\Pi)Q_{\rm qry}$ are $\min(k,a)$ and $\min(k,d-a)$ almost surely. This follows by rotating to a diagonal projector and normalizing independent Gaussian columns. At $k=k_*$ at least one of these ranks separates the hypotheses.

For necessity put equal prior mass on the ranks and choose a Haar-uniform orientation at each rank. Condition on the private randomness of the algorithm. After $j$ informative directions there are known orthogonal subspaces of dimension $j$ each, one in the range and one in the kernel. In their orthogonal complement the conditional projector has uniform orientation, dimension $d-2j$ and rank $a-j$. This holds initially by construction. A query in the known span is redundant. Otherwise subtract the known component and normalize the residual to $u$. For $j<k_*-1$, both residual eigenspaces are nonempty under either hypothesis. The new response has the form
\begin{align}
 W&=\|\Pi u\|^2\sim
 \operatorname{Beta}\big((a-j)/2,(d-a-j)/2\big),\notag\\
 \Pi u&=Wu+\sqrt{W(1-W)}\,v ,
 \label{ext:beta}
\end{align}
where $v$ is uniform on the residual unit sphere perpendicular to $u$, conditionally on $W$. Indeed, squared coordinates of a random unit vector are normalized squared independent Gaussians, and rotations fixing $u$ give the conditional uniformity. The response reveals one new direction in each subspace, $\Pi u$ and $u-\Pi u$. Rotations fixing the revealed vectors act transitively on the remaining projectors, preserving conditional uniformity. This proves the induction. Both beta densities are positive on $(0,1)$, and the conditional law of $v$ is shared. Hence every transcript with fewer than $k_*$ products has mutually absolutely continuous laws under the two priors, even for adaptive queries. A zero-error rule would require disjoint supports up to null sets, a contradiction. \hfill$\square$

For unrestricted ranks, $\lceil d/2\rceil$ total products suffice by the same two rank readouts and are necessary by taking adjacent central ranks. The 3D result extends to any pair with $\min(r,d-s)=1$. For the 3D pair $(1,2)$, a unit direction orthogonal to $\Pi e$ and $(I-\Pi)e$ has responses zero and itself, respectively. Its unit separation is preferable to a chance projection onto the remaining line.

\paragraph{Error below the threshold.}
For odd $d=2r+1$ and $s=r+1$ each informative product contributes $\tfrac12\log(W/(1-W))$ to the log likelihood ratio in favor of $s$. The normalizing constants coincide by symmetry. Independent random columns can be residualized at each step to yield these independent conditional beta draws at every fixed orientation. The equal-prior likelihood rule has equal error for both ranks by $W\mapsto1-W$. It attains the Haar Bayes lower bound since omitting an informative direction only discards information. For $d=3$, one product yields error $\Pr_{r=1}(W>1/2)=1-1/\sqrt2$. No universality across generators is implied.

\paragraph{Numerical stability.}
Select the product matrix whose smaller possible rank is $k_*-1$. If each normalized response has Euclidean error at most $\epsilon$, its matrix perturbation has operator norm at most $\sqrt{k_*}\epsilon$ by the Frobenius bound. The smallest singular value changes by at most that amount. Thresholding at $\sqrt{k_*}\epsilon$ is correct in the deficient case and in the full case if the clean smallest singular value exceeds $2\sqrt{k_*}\epsilon$. Random columns give no uniform positive gap. For eigenvalues $\lambda_1,\lambda_2$, recovering $\Pi u$ from the square-root map divides additive error by $|\sqrt{\lambda_1}-\sqrt{\lambda_2}|$. Nearly coincident eigenvalues can be ill conditioned.

\paragraph{Directional accuracy.}
In \eqref{eq:rankjvp}, the trace supplies both projected components. Without it, one isotropic random JVP with known direction $u$ reveals just $\Pi u=J_Gu-u$ and $u-\Pi u$, giving the same rank experiment as a single trace. With the trace, an approximate unit normal making angle $\gamma$ with the normal line has Rayleigh quotient for $J_G-I$ at most $\sin^2\gamma$ for rank one and at least $\cos^2\gamma$ for rank two. This follows by bounding the length of its projection onto the observed plane.

\subsection{Spectral structure and the limits of local observations}
For a general positive definite $\Sigma$ with $b$ distinct eigenvalues $\lambda_i$ and projectors $\Pi_i$, set $w=(t/(1-t))^2$. An exact continuous trace gives
\[
 z_t/(1-t)=(I+w\Sigma)^{1/2}e .
\]
Taylor coefficients at $w=0$ determine $\Sigma^j e$ for every $j$ since $\binom{1/2}{j}\ne0$. With known eigenvalues, a Vandermonde system on $0\le j<b$ recovers each $\Pi_i e$. Even with unknown spectrum, the moments $e^\top\Sigma^j e$ identify the discrete measure with masses $\|\Pi_i e\|^2$ at $\lambda_i$. Two candidate measures have at most $2d$ distinct support points in union, so equality of the first $2d$ moments starting at order zero forces equality by Vandermonde inversion. Every eigenspace has positive mass almost surely. For a simple spectrum the observed vectors give every eigendirection. Repeated eigenvalues leave $d-b$ directions to assign. If just one direction remains, one product there identifies its eigenvalue.

More generally $b-1$ applications of $J_G=\Sigma^{1/2}$ to form successive powers on a new vector suffice to separate its blocks by polynomial interpolation. With a known multiplicity bound $B$ on all but one specified block, $B-1$ extra independent directions, together with the original seed, span those blocks almost surely. The last follows by orthogonality. Restricting ambiguity to a known two-block subspace gives the lower bound in \eqref{ext:threshold} within that subspace. These bounds need not coincide for larger spectra. Recovering high derivatives from a finite noisy trace is a separate inverse problem.

The full Jacobian determines $J_G J_G^\top$ exactly and hence the output covariance for an affine generator with standard Gaussian seed. A chosen JVP gives one directional change. A scalar-margin VJP gives one pullback vector, which need not probe the unobserved subspace. For example the scalar output $e^\top G(u)$ with the observed $e$ held fixed as readout gives no new information at $u=e$ in the symmetric projector family. For nonlinear models even all local derivatives can fail. The maps $G_0(u)=u$ and $G_1(u)=u+\eta b(u)v$ agree off the support of a smooth nonnegative bump $b$ in a ball away from the observed seed, with $v$ a fixed unit vector. The interpolation $u+t\eta b(u)v$ gives identical traces outside the ball and defines a smooth invertible flow when $|\eta|\|\nabla b\|_\infty<1$ by contraction inversion. Global means differ for nonzero $\eta$. The variance along $v$ differs except possibly at one nonzero root of the quadratic in $\eta$, since $\operatorname{Var} b(E)>0$. This construction concerns general smooth flows.

\subsection{Matched queries and physical units}\label{app:method}

We now turn to the estimators introduced in Section~\ref{sec:method}. For Prediction Revision, the central requirement is that equivalent representations recover the same sequence of estimated final plans at matched queries.

At one query, suppose the state and reported field encode a common pair via
\begin{equation*}
 y=\alpha\hat x+\beta\hat e,\qquad
 w=\alpha'\hat x+\beta'\hat e .
\end{equation*}
Primes use the reported clock and the second row holds the pair fixed.
The standard conversion of an affine field to endpoints~\citep{flowguide} gives
$\hat x=(\beta'y-\beta w)/(\alpha\beta'-\alpha'\beta)$ whenever the determinant is nonzero. Thus equivalent encodings yield the identical ordered list of clean estimates at matched nodes. Any deterministic decoder and metric applied identically to these lists preserve the resulting statistic. The argument does not cover a new numerical solve on a different grid. Inversion can also amplify roundoff when coefficient products nearly cancel.

Writing $\Delta$ for the forward difference and $r_k=\Delta z_k-\Delta\lambda_k v_k$ for the update residual, subtraction gives
\begin{equation*}
 \Delta\hat x_k=r_k-\lambda_{k+1}\Delta v_k.
\end{equation*}
Euler sets $r_k=0$. Other solvers may have nonzero residuals even in exact arithmetic. In continuous noise time, $dz/d\lambda=v$ implies $d\hat x/d\lambda=-\lambda\,dv/d\lambda$ by differentiating $\hat x=z-\lambda v$ along the solve. Adjacent clean estimates have also been compared for stopping generation in language models~\citep{zuo2026adaelf}. Here we evaluate the resulting trace summary against physical dispersion, keeping its normalization separate from the speed denominator in the original score.

Let $b_{kt}$ be the decoded rear-axle position in metres at forecast index $t$ for query $k$. For a nonempty horizon $H$ we compute
\begin{equation*}
 U_{\rm XY}(H)=\sum_{k=0}^{K-2}
 \left(|H|^{-1}\sum_{t\in H}\|b_{k+1,t}-b_{kt}\|_2^2\right)^{1/2}.
\end{equation*}
The full horizon uses all 80 indices. A single coordinate gives longitudinal or lateral revision in the initial ego frame. Heading uses wrapped angular differences in radians and excludes traces with decoded sine--cosine norm at or below $10^{-6}$. These quantities retain the same network evaluations, with additional decoding and reductions.

\subsection{Within-decision and between-decision variation}\label{app:total-variance}

At fixed context, the covariance of a square-integrable plan $P$ combines variation within each decision class $D$ and variation across class means,
\begin{equation*}
 \operatorname{Cov}(P)=\E[\operatorname{Cov}(P\mid D)]
 +\operatorname{Cov}(\E[P\mid D]).
\end{equation*}
To see this, write $P-\E P=(P-\E[P\mid D])+(\E[P\mid D]-\E P)$. The cross moment vanishes because the first term has zero conditional mean given $D$. If all samples have one label, all variation in that sample is within the class. Conversely, plans on opposite sides of a boundary can be arbitrarily close.

\subsection{Local constraint probabilities and approximation error}
\label{ext:local}

This distinction motivates measuring uncertainty relative to a specified decision boundary. We derive the probability that a perturbation of the initial noise moves a generated plan into the violating region.

The margin VJP differentiates the numerical output with respect to its initial noise. For example, a fixed Euler step contributes $I+\Delta\lambda_k\,\partial_z v_k$ to the chain of Jacobians. Any further random inputs are held fixed. This derivative differs from spatial differentiation of a population velocity at an interior noisy state, which can identify a posterior covariance under a Gaussian interpolant~\citep{singlestep}. Initial noise sensitivity, reverse differentiation through a terminal reward, and differentiation through diffusion policies have established uses~\citep{song2025ccs,tang2024dno,yang2025bpdt}. Here the sampler and its weights stay fixed.

For a fixed scene let $f=m\circ G$, $\mu=f(e)$, $a=J_G^\top\nabla m$, $\xi\sim N(0,I_d)$ and $s=\|L^\top a\|$. Here $d$ counts independent noise coordinates and $L$ maps them to seed space. Define
\begin{align}
 Y&=\mathbf{1}\{f(e+\sigma L\xi)<0\},\notag\\
 Z&=\mathbf{1}\{\mu+\sigma a^\top L\xi<0\},\notag\\
 p&=\mathbb E Y,\qquad p_0=\mathbb E Z=\Phi(-\mu/(\sigma s)).
 \label{ext:event}
\end{align}
The Gaussian CDF expression assumes $\sigma s>0$. Otherwise the tangent event is deterministic. For a nonzero nominal margin, the corresponding tangent flip probability uses $|\mu|$ in place of $\mu$. An already unsafe plan can have near-unit violation probability and negligible flip probability.

This is first-order Gaussian propagation at the seed, a delta-method calculation \citep{extdelta}. Classical reliability analysis can instead optimize a design point in standardized coordinates \citep{hasofer1974reliability}. Smoothing certificates target robust classification \citep{cohen2019smoothing}. Tracking uncertainty enters through a separate perturbation of vehicle motion~\citep{schmerling2017adaptive}. For a prior-preserving perturbation $\rho e+\sqrt{1-\rho^2}\xi$ of a standard Gaussian seed, replace $\mu$ by $\mu+(\rho-1)a^\top e$ in the tangent law and $\sigma s$ by $\sqrt{1-\rho^2}\|a\|$. The nominal sign still refers to $\mu$. A Taylor bound must include the drift in the displacement.

\paragraph{Coordinate and event conventions.}
For a smooth change of seed coordinates with invertible differential $T$, the local perturbation factor becomes $L'=TL$ and the gradient becomes $a'=T^{-\top}a$. Hence $L'^\top a'=L^\top a$ and the local variance $\sigma^2\|L^\top a\|^2$ is invariant. For an affine change this also transports the full Gaussian perturbation law exactly. Resetting the perturbation to isotropic in both coordinate systems generally changes the question. A differentiable invertible re-encoding of the plan cancels in the pullback if the physical margin is composed with the inverse decoder. Multiplying the margin by a positive constant preserves the linearized violation probability. The magnitude of the margin also matters. For example, $\tilde f=\exp(f)-1$ preserves all labels but changes $\mu/s$ to $(1-\exp(-\mu))/s$ for $s>0$. Thus the physical definition and units of the intervention must be specified.

Under a mean-square first-order expansion, $\sigma^{-2}\operatorname{Cov}(G(e+\sigma L\xi))$ converges to $J_G LL^\top J_G^\top$ as $\sigma\to0$. Differentiability at the anchor and a global Lipschitz bound suffice by dominated convergence. The same pullback applies to internal representations that agree on the physical map in a neighborhood of the seed.

\paragraph{Absolute error at a smooth anchor.}
Write $\delta=\sigma L\xi$, $\mu_m=\mu$ and $B=\mu+a^\top\delta$.

Assume $\|L^\top H_f L\|_{\rm op}\le M$ on the segments from $e$ to $e+\sigma L\xi$ for $\|\xi\|\le R$, with twice continuous differentiability there. Taylor's theorem bounds the residual by $b=M\sigma^2R^2/2$. For $s>0$ a disagreement between the true and linear signs requires a perturbation outside that ball or $|B|\le b$. Let $\Delta_p$ denote the absolute difference between $\Pr(f(e+\delta)<0)$ and $\Pr(B<0)$. Bounding the Gaussian density by its maximum gives
\begin{align*}
 \Delta_p&\le \Pr(\|\xi\|>R)+\Pr(|B|\le b)\\
 &\le \Pr(\|\xi\|>R)+
 \frac{M\sigma R^2}{s\sqrt{2\pi}} .
\end{align*}
For fixed dimension, uniformly bounded curvature near the anchors and $s$ bounded away from zero, $R=\sigma^{-1/4}$ makes both terms vanish as $\sigma\to0$. Thus when $\mu_m/(\sigma s)\to t$, the violation probability tends to $\Phi(-t)$. This controls absolute error. Relative tail accuracy can still fail. For instance, $1+x$ and $1+x+x^2/2$ at zero have identical linearizations, but $1+x+x^2/2$ never violates the constraint. If $s=0$, even the local limit can fail. At $e=0$ the family $f_\sigma(x)=\sigma^2-x^2$ has positive constant linearization but violation probability $2\Phi(-1)$ under additive jitter of scale $\sigma$. For a minimum across actors or times, switches in the active constraint can also invalidate smoothness.

\subsection{A dimension-dependent bound on paired disagreement}
Let $D=\Pr(Y\ne Z)$, so $|p-p_0|\le D$. Suppose the active smooth branch at the anchor extends over $\|u\|\le R$ in $f(e+Lu)$, with Hessian operator norm at most $M$ in $u$. Let $S$ denote a change of branch inside this ball and $\delta=\Pr(S)+\Pr(\sigma\|\xi\|>R)$. For $s>0$, write $X=a^\top L\xi/s$, $t=\mu/(\sigma s)$ and $\alpha=M\sigma/(2s)$. For $\alpha>0$,
\begin{align}
 D &\le \delta+\Pr\{|X+t|>1/(4\alpha)\}\notag\\
 &\quad +4\alpha(2t^2+d-1)/\sqrt{2\pi}.
 \label{ext:bound}
\end{align}
Cap all bounds at one. For $M=0$, $D\le\delta$.

\paragraph{Proof.}
By Gaussian rotation, $Q=\|\xi\|^2-X^2$ is independent of $X\sim N(0,1)$ and has law $\chi^2_{d-1}$ (zero for $d=1$). Off the exceptional events a sign mismatch requires $|X+t|\le\alpha(X^2+Q)$ by Taylor's theorem. Put $y=X+t$ and use $X^2\le2y^2+2t^2$. If $|y|\le1/(4\alpha)$ then $2\alpha y^2\le |y|/2$, so $|y|\le2\alpha(2t^2+Q)$. Condition on $Q$, bound the normal density by $1/\sqrt{2\pi}$ and integrate. \hfill$\square$

For bounded $t$, fixed $d,R>0$, bounded $M$, $s$ bounded below and a stable branch, this gives $O(\sigma)$ absolute error as $\sigma\to0$. For distant margins one can use any $0<b\le R$: add $\Pr(S)$ and $\Pr(\sigma\|\xi\|>b)$ to the normal mass in $[-Mb^2/2,Mb^2/2]$ for a variable with mean $\mu$ and deviation $\sigma s$. Small absolute errors need not yield small relative tail errors. At $e=0$, $f(u)=-u^2$ has zero tangent violation and true violation one for every $\sigma>0$.

\paragraph{Switches and joint events.}
For a minimum of branches with unique winner $i$, gap $g_j>0$ to branch $j$, and Lipschitz constant $K_j$ of the branch difference on the ball, switching requires $\sigma\|\xi\|\ge\min_j g_j/K_j$ (positive gaps with $K_j=0$ impose no restriction). Maxima obey the same argument after negation. For nested extrema one may union-bound over nodes on the active path, using Lipschitz constants of the child outputs. Ties, contact discontinuities and discrete rules can invalidate the local model. A log-sum-exp soft minimum differs from the hard minimum by at most $\tau\log n$ for $n$ children and temperature $\tau$, by factoring out the minimum exponential. Such errors add along the worst path because extrema are nonexpansive in the sup norm. An output error bound $b$ confines sign changes to $|f|\le b$ and does not control gradient error.

For a union of unsafe branches, retain every affine event with the same noise draw. The tangent covariance between margins $i,j$ is $\sigma^2 a_i^\top LL^\top a_j$. The union mismatch is at most the sum of individual mismatches by inclusion of events. Multiplying marginal survival probabilities generally fails. Evaluating a joint normal probability and forming several VJPs incur additional costs.

The minimum in a physical gap makes the active vehicle and time depend on the seed. A single VJP differentiates just one active branch when the minimizer is unique. Let $m_i$ and $a_i$ be a gap and its seed gradient for one actor at one time. For a set $S$ of competing gaps we approximate their union by
\begin{equation}
 q_S=\Pr\!\left[\min_{i\in S}(m_i+\sigma a_i^\top\xi)<0\right].
\end{equation}
The random vector of gaps has covariance $\sigma^2 (a_i^\top a_j)_{i,j\in S}$. Ignoring those off-diagonal terms counts nearly identical events repeatedly. A larger set can also add inaccurate tangents.

\paragraph{Synthetic checks.}
At zero with $L=I$ consider $f(u)=\mu+u_1-\kappa\|u_{2:d}\|^2/2$, $\kappa>0$. Conditioning on $Q$ gives $p=\mathbb E\Phi(-t+\kappa\sigma Q/2)$. Here $Z\le Y$ and
\begin{equation}
 D=p-p_0\le\min\{1-p_0,\kappa\sigma(d-1)/(2\sqrt{2\pi})\}.
 \label{ext:quadratic}
\end{equation}
This sharper example-specific bound follows from the maximum normal density. In one dimension $f(u)=\min(\mu+u,\mu+g-u)$ with $\mu,g>0$ has two disjoint unsafe tails. The missed mass $\Phi(-(\mu+g)/\sigma)$ is bounded by the switch probability $\Phi(-g/(2\sigma))$ even though both branches are affine.

\subsection{Truncated derivatives and probability error}
\label{ext:truncate}
The previous bound quantifies the error of the local linear approximation. We next analyze the additional error introduced when the gradient itself is approximated by a truncated backward pass.

Truncated backpropagation through generative samplers is established in differentiable reward optimization \citep{extdraft,yang2025bpdt}. Here the estimand is a scalar event probability. Suppose the discrete sampler is a chain of $K$ differentiable square updates in a common Euclidean coordinate system followed by a physical decoder. Condition on all auxiliary randomness. For the last $h$ updates let $b_h$ be the backward sensitivity at their input, including the decoder and margin. Let $A_h$ be the Jacobian of the omitted prefix. Then
\[
 a=A_h^\top b_h,\qquad
 \ell_h\|b_h\|\le\|a\|\le u_h\|b_h\|,
\]
where $\ell_h,u_h$ are products of per-step lower and upper singular-value bounds. The inequalities follow by applying the bounds to each transposed factor in reverse order. For Euler steps with step size $\Delta_i$ and field Jacobian norm bounded by $B_i$, the triangle and reverse triangle inequalities give bounds $(1-|\Delta_i|B_i)_+$ and $1+|\Delta_i|B_i$. A shorter step can improve a single bound while a larger number of factors still yields a broad interval. One-step differentiable decoders admit a full VJP even when adjacent velocities cannot be compared.

\paragraph{Conditional stopping criterion.}
Assume additive isotropic perturbations, $\ell_h>0$ and $b_h\ne0$. Put $F(x)=\Phi(-\mu/(\sigma x))$ for $x>0$. The two values $F(\ell_h\|b_h\|)$ and $F(u_h\|b_h\|)$ enclose $p_0$ by monotonicity for either sign of $\mu$. Their midpoint minimizes worst absolute loss over that interval, since any estimate errs by at least half the width at one endpoint. Reverse until the half-width falls below a chosen tolerance or the full pass is reached. At full depth $\ell_K=u_K=1$. A zero $b_h$ implies zero full gradient. For a vanishing lower bound include the deterministic zero-gradient case or continue. This bounds truncation error relative to the full linearized violation probability. Equation~\eqref{ext:bound} concerns the separate linearization error. Estimating constants from development data only gives an empirical stopping rule. Computing certified bounds can itself defeat the cost advantage.

An alternative correction uses $c\|b_h\|$ with $c>0$. The derivative of $F$ with respect to $\log x$ has absolute value $|z|\phi(z)\le\phi(1)$ at $z=\mu/(\sigma x)$, for standard normal density $\phi$. Thus
\begin{align}
 |F(c\|b_h\|)-p_0|&\le\phi(1)
 \max_{q\in\{\ell_h,u_h\}}|\log(c/q)|.
\end{align}
The geometric midpoint $c=\sqrt{\ell_h u_h}$ minimizes this bound. Contraction can make raw truncation overstate the scale, and expansion can understate it. The four scalar factors $(1/2,2,1/2,2)$ yield an exact raw scale for $h=0,2,4$ and twice the scale for $h=1,3$. Error need not decrease monotonically. Norm correction cannot generally recover drift projections, cross-margin covariance or a coupled noise direction. A skipped non-square projection, a direct seed skip connection or coordinate-dependent noise requires the corresponding chain rule.

For positive full and calibrated truncated scales $\sigma_m=\sigma\|a\|$ and $\sigma_h=\sigma c\|b_h\|$, the same derivative bound gives
\[
 \big|\Phi(-\mu/\sigma_h)-\Phi(-\mu/\sigma_m)\big|
 \le \phi(1)\big|\log(\sigma_h/\sigma_m)\big|.
\]
The probability is most sensitive to relative scale error when $|\mu|$ equals one standard deviation. For a prefix that acts as a scaled isometry, setting the correction to its scale recovers the exact norm. Anisotropic changes of units at the truncation point can change the norm of the retained gradient.

\subsection{Paired sampling and shrinkage}
\label{ext:hybrid}\label{app:details}

When additional sampling is affordable, paired evaluations of the nonlinear planner and its linear approximation provide a direct estimate of the correction required by the local model.

Reliability analysis already couples a cheap linear system with nonlinear simulations and uses multifidelity control variates \citep{extlinear,extbifi}. For a fixed anchor, let $Z$ denote any binary affine surrogate with known mean $q$ under the chosen intervention. Couple it to the same perturbed seed as $Y$ in \eqref{ext:event}. For $n$ independent pairs define
\begin{align}
 \widehat p&=q+\frac1n\sum_{i=1}^n(Y_i-Z_i),\notag\\
 \operatorname{Var}(\widehat p)&=\frac{D-(p-q)^2}{n},
 \qquad D=\Pr(Y\ne Z).
 \label{ext:cv}
\end{align}
Linearity gives unbiasedness before clipping and $(Y-Z)^2=\mathbf{1}\{Y\ne Z\}$ gives the variance. The control mean must match its own intercept, gradient, truncation and perturbation law. Clipping to $[0,1]$ can introduce bias but cannot increase squared error. At equal measured cost with $m$ independent direct samples the unclipped estimator wins in squared error precisely when
\[
 D-(p-q)^2 < (n/m)p(1-p).
\]
A sufficient condition replaces the left side by an upper bound on $D$. This is a retrospective diagnostic unless the probabilities or useful bounds are available before selection. Selection on the same pairs can introduce bias. Use a separate pilot and charge its cost. Antithetic pairs \citep{extanti} require covariance terms for the paired residuals. For instance an even event gives identical labels at opposite noises. No universal variance improvement follows.

\paragraph{A sharp check on the direction of the gradient.}
Two centered Gaussian half-spaces with unit normals at angle $\theta$ both have mean $1/2$. Their disagreement is $\theta/\pi$ by uniform polar angle in the span of the normals, with the collinear endpoints following directly. Their unit-coefficient control beats the same number of direct samples exactly for $\theta<\pi/4$, ignoring overhead. An opposite normal gives four times the direct variance despite a perfect probability estimate. The approximation needs direction fidelity for coupling, even when the marginal scale is exact.

\paragraph{Weight across anchors.}
Let $p_{\rm lin}=q$ in the control variate above. The estimator used in Section~\ref{sec:method} clips

\begin{equation}
 \hat p_w=p_{\rm lin}+\frac{w}{k}\sum_{j=1}^k(Y_j-Z_j)
 \label{eq:shrink}
\end{equation}

to $[0,1]$. Across anchors let $A=\E[(p-p_{\rm lin})^2]$ and $B=\E[\operatorname{Var}(Y-Z\mid e,C)]$. Before clipping, squared error averages to $(1-w)^2A+w^2B/k$ by conditional centering. The optimal common weight is $A/(A+B/k)$ when the denominator is positive. We estimate it on development data. The correction trades approximation bias against finite-sample variance. It also incurs the cost of both methods.

\paragraph{Finite reference panels.}
For a prediction $v$ independent of a reference mean $\bar Y$ from $N>1$ i.i.d.\ Bernoulli probes conditional on the anchor,
\begin{align}
 \mathbb E[(v-\bar Y)^2\mid v]&=(v-p)^2+p(1-p)/N,\notag\\
 \mathbb E[\bar Y(1-\bar Y)/(N-1)]&=p(1-p)/N.
\end{align}
Subtracting $\bar Y(1-\bar Y)/(N-1)$ corrects mean squared probability error in expectation. The correction cancels in paired differences on shared panels. The per-event Brier loss instead has irreducible expectation $p(1-p)$ in addition to $(v-p)^2$. Absolute errors, rankings and post-selection strata have no corresponding automatic cancellation. Independent reference noise does not remove dependence between anchors from the same source recording.

\paragraph{Exact early exit.}
For the selection objective of Section~\ref{sec:method}, $L_0=p_0$ and $L_i\geq\eta$ for all $i>0$ because both the probability and the deviation penalty are nonnegative. When $p_0\leq\eta$, the first candidate wins all ties. A sequential implementation can return it immediately if the generator produces the same plan independently of the rest of the candidate set. With no actors the selector returns the first candidate by construction.

%% file: sections/appendices/B.tex
\section{Experimental setup and reproducibility}\label{sup:B}\label{app:sample}\label{app:context}

\subsection{Training and evaluation cohorts}\label{app:cohorts}

We organize the evaluation into three complementary studies. The first examines predictive dispersion across independently generated plans, the second measures local decision sensitivity under controlled perturbations, and the third evaluates trajectory selection under open-loop and closed-loop driving. Table~\ref{tab:cohort-guide} lists the unit of analysis for each cohort.

\begin{table}[!ht]
\protocolcaption{tab:cohort-guide}{Evaluation cohorts and their primary purposes.}
\centering\footnotesize
\setlength{\tabcolsep}{2pt}
\renewcommand{\arraystretch}{1.13}
\begin{tabular*}{\linewidth}{@{\extracolsep{\fill}}lrl@{}}
\toprule
Evaluation cohort & Size & Primary purpose\\\midrule
Fine-tuning & 13,824 examples & Planner training\\
Development & 3,392 scenes & Calibration and\\
 & & representation analysis\\
Historical & 1,728 scenes & Held-out uncertainty\\
 & & evaluation\\
Perturbation & 4,224 scenes & Local violation\\
 & & probability estimation\\
nuPlan test & 35,154 decisions & Open-loop trajectory\\
 & & selection\\
NAVTEST & 12,146 windows & Closed-loop driving\\
 & & evaluation\\
\bottomrule
\end{tabular*}
\end{table}

We fine-tuned Flow Planner~\citep{flowplanner} on 13,824 nuPlan examples from 108 source recordings, with 128 examples per recording. The development panel has 3,392 scenes from 53 recordings. The historical panel contains 1,728 previously evaluated scenes from 27 other recordings. All three partitions are disjoint by source recording, log and scene. The evaluation panels share 14 vehicle identifiers and 17 vehicle--date groups. The pretraining split is unknown. Each evaluation example supplies 80 time-indexed poses at 10\,Hz, retaining slow and stationary traffic. We fit calibrators and select operating points on development data.

\paragraph{Perturbation cohort.}
We used 96 preprocessed scenarios from the longest eligible new segment of each recording. The public validation cache was filtered by recording against the fine-tuning pool, historical panels and prior confirmation sets. We excluded known prior input segments and checked scene tokens. All 44 sources have earlier exposure on other segments. All focal trajectories were decoded without future labels. For the first 4,032 scenes we verified input digests, current boxes, speeds and timestamps against the evaluation manifest. Among 4,224 scenes 56 had no observed vehicle, pedestrian or cyclist. These have no actor gap.

The selection experiments use 35,154 nuPlan test decisions and 12,146 NAVTEST windows. Their units differ from a perturbation anchor, which is a scene paired with an initial noise vector. Appendices~\ref{app:open-protocol} and~\ref{app:navtest-protocol} specify the horizons and outcomes for each evaluation.

\subsection{Model architecture and trajectory encoding}

Both temporal models have 14,275,092 parameters and share a transformer backbone.

The supervised target consists of 80 future rear-axle poses at 10~Hz. We subtract $(10,0)$~m from planar coordinates and divide by 20~m. Cosine and sine encode heading. Seven windows of 20 poses at stride ten duplicate interior poses in the training loss. Each window receives independent Gaussian entries. Overlapping predictions are averaged and heading is recovered by the two-argument arctangent. The released example perturbs a complete sequence before forming windows. The present training conclusions are conditional on independent entries.

The conditioning dictionary contains neighbor histories, lanes, speed limits, validity flags, static objects and route inputs. The isolated ego-speed field is absent from this dictionary. In an eight-case implementation check, perturbing this field by 0.2~m/s or clearing future labels did not change either arm's output. Moving valid neighbor histories by 0.2~m did. The route can provide navigation intent, and history may encode ego motion indirectly.

\subsection{Paired optimization}

The five training seeds are 3402, 2026, 1106, 214 and 815. Both arms add a width-64 interval network with zero final layer, using the noisy channels and two times. Its output multiplied by noise time is added to the noisy decoder input. We use AdamW, weight decay 0.01, global gradient norm limit one and constant learning rates $10^{-6}$, $5\times10^{-6}$ and $10^{-4}$ for encoder, decoder and interval adapter. Batch size is 32. Arithmetic is single precision. No moving average, classifier-free dropout or external augmentation is used. An epoch has 432 updates. We preserve optimizer state across epochs.

Within this subsection $t$ denotes noise time. Sample $t$ uniformly on $[0.02,1)$. The instantaneous arm uses $r=t$. The interval arm uses the diagonal with probability one quarter and otherwise draws $r$ uniformly on $[0,t)$. For a matched pair, batch, noise, conditioning, mask and $t$ agree. The interval arm includes a forward-mode directional derivative and stops gradients through its target. Training costs can therefore differ at the same update count.

The FM target is $E-X$. MeanFlow subtracts $(t-r)$ times the directional derivative of the predicted interval velocity along the sampled interpolation. At inference the solvers receive matched latent tensors and only inputs available at the planning instant.

\paragraph{Derivatives through the sampler.}
The derivatives use one archived fit per arm (training seed 3402, 432 updates). FM4 makes four Euler updates, VP4 makes four deterministic DDIM updates and MeanFlow uses a single interval. We differentiate through the complete physical decoder, including the conversion of sine and cosine to yaw. The initial noise $e$ has $7\times20\times4$ standard normal coordinates. Context features are held fixed, with future ego and neighbor fields cleared. FM4 and MeanFlow use the archived initial noise for the focal plan. For VP4 the historical plans were regenerated from stored seeds, with archived plan checks on development data.

\subsection{Forecast errors and distributional scores}\label{app:pair-score}

\paragraph{Distance, forecast scoring and exchangeability.}
For $T=80$ let $d(P,Q)=\|P-Q\|_2/\sqrt{T}$ on the flattened planar
path. The energy score for $m=5$ independent draws conditional on the
observed input, evaluated at reference $Y$, has the unbiased estimate
\begin{equation}
 \widehat{\mathrm{ES}} =
 \frac1m\sum_i d(P_i,Y)-
 \frac{1}{m(m-1)}\sum_{i<j}d(P_i,P_j).
\end{equation}
The joint score uses the whole path in a single norm. Let $W_{\mathrm{pair}}$ denote the mean pairwise planar distance between independently generated trajectories, averaged over the forecast horizon. Averaging norms
taken separately at each timestamp gives a marginal score equal to
$\mathrm{ADE}-W_{\mathrm{pair}}/2$. Both scores are minimized in expectation by the
target law. Only the joint construction can distinguish all path laws
with finite first moments. One reference trajectory per case suffices
to compare average scores and leaves conditional calibration unresolved.

As an additional diagnostic, set $P_0=Y$ and assign each path
$S_i=d(P_i,m^{-1}\sum_{j\ne i}P_j)$. Equivalently,
$S_i=(m+1)d(P_i,\bar P)/m$ for the common mean $\bar P$.
If $(P_0,\ldots,P_m)$ is conditionally exchangeable, permuting the
paths permutes this score vector in the same way. Each rank has total
mass one after equal tie splitting. By symmetry, each index has expected
mass $1/(m+1)$ at each rank. In particular the expected reference mass
at the largest distance is $1/6$. Exchangeability also equates the
expected distance to the reference with the expected pairwise distance
for any common integrable symmetric distance, yielding
$\mathbb E[\mathrm{ADE}-W_{\mathrm{pair}}]=0$. These are necessary conditions.
Bias, restricted sampling and differences between model and human
conditioning can each produce departures.

\paragraph{Five-draw error decomposition.}
For each scene and fixed reference, the time average of
$m^{-1}\sum_i\|P_i(t)-Y(t)\|^2$ equals the corresponding average of
$\|\bar P_{1:m}(t)-Y(t)\|^2+
m^{-1}\sum_i\|P_i(t)-\bar P_{1:m}(t)\|^2$.
The cross term vanishes because the deviations sum to zero.
The first term is the error of the finite ensemble mean. It is not
an unbiased estimate of the squared population bias. The identity
does not extend to the average unsquared error.

\subsection{Geometric definitions and decision labels}\label{protocol:labels}
The preceding metrics characterize trajectory accuracy and distributional fidelity. To evaluate the consequences of trajectory variation for driving, we additionally define geometric safety margins and operational decision labels.

The frame is fixed at the rear axle at forecast time, with $x$ forward and $y$ left. A prediction $(x,y,\psi)$ defines a box of length 5.176~m and width 2.297~m centered 1.461~m ahead of that axle along $\psi$. Given two boxes, let $n$ vary over the four unit axes of their edges. For each box $i$ with center $c_i$ and half-edge vectors $a_i,b_i$, put $h_i(n)=|a_i^\top n|+|b_i^\top n|$. The signed axis margin is
\begin{equation}
 g=\max_n\{|(c_1-c_2)^\top n|-h_1(n)-h_2(n)\}.
\end{equation}
A nonpositive value means intersection, including tangency. Positive values measure separation along a box axis. With $g_{it}$ the gap to actor $i$ at time $t$, the plan margin is $m(P,C)=\min_{i,t}g_{it}$. The derivative in Section~\ref{method:jacobian} follows the active actor, time and axis. A tie between active constraints can make the margin nonsmooth. At each 0.1~s sample from 0.1 through 8~s we compare the plan to all observed vehicle, pedestrian and bicycle boxes at that time. A separate proximity target uses $m\le1$~m. Both criteria refer to the sampled poses.

We assign five types of label. $D_1$ describes displacement and turn direction, $D_2$ distinguishes kinematic states such as braking and stopping, and $D_3$ describes departure from a sampled route corridor. $D_4$ uses interaction order or a lead-vehicle response. $D_5$ refines $D_4$ by time gap or minimum longitudinal spacing. Only the last pair is constructed as nested partitions. These labels describe observable behavior.

\emph{Endpoint, speed and corridor.}
The endpoint label first groups all net motions of at most 5~m. Larger displacements are split by final heading at $\pm15^\circ$. A second rule uses the final one-second displacement projected on the final heading, in meters per second. In priority order it tests reverse speed below $-0.5$, absolute speed below 0.5, then speed below 1.5. For other trajectories the mean forward speed from 1 to 2~s minus initial forward speed is split at $-2,-1,+1$~m/s. For the corridor label we sample every fifth pose starting at 0.1~s. Each pose is compared to the route segments with the six nearest sampled origins, projecting onto the finite segment. At least two sampled distances above 5~m indicate a large departure. Failing that test, at least two above 2~m indicate a smaller departure. Empty route geometry has a separate code. The corridor label measures distance to the route.

\emph{Crossing.}
Use current actor position $(x,y)$ and velocity $(u,v)$ in the fixed frame. For initial longitudinal ego speed $v_0$, all quantities in SI units, we require
\begin{align}
 |v|&>\max(0.5,0.45|u|),\quad 0.05<t_*=-y/v\le8,\\
 4&<x_*=x+ut_*\le\min(65,8\max(2,v_0)+12).
\end{align}
Choose the earliest center crossing. The constant-velocity (CV) forecast translates the actor at constant velocity with fixed orientation. Compute the first contiguous sampled occupancy of the square of side 1~m centered at $(x_*,0)$ for the actor and for each ego proposal including time zero. If the selected actor misses the square on this grid, leave the interaction unassigned. With occupancy endpoints inclusive, classify an absent ego, an ego exit strictly before actor entry, an ego entry strictly after actor exit, or concurrent occupancy. For present vehicles, the refinement separates gaps of at least one second from shorter gaps, including zero for simultaneous occupancy. Absence is right-censored at the planning horizon.

\emph{Lead vehicle.}
If no transverse actor qualifies, choose the closest forward vehicle by $x$ with $4<x<60$, $|y|\le1.65$ and $\cos\psi>0.87$. In the first three seconds, classify any lateral departure beyond 1.65~m first. Among remaining proposals, call a reduction in longitudinal speed over seconds two to three exceeding 1.5~m/s relative to $v_0$ a slowdown. The rest continue. The refinement tests whether the minimum spacing from the ego front support to the extrapolated rear station $x+ut-\ell/2$ is below $\max(2,v_0)$ in SI units. Here $\ell$ is lead vehicle length. There is no separate cut-in classifier or inference of consent or right of way.

\emph{Validity.}
We used independent polygon intersection on 8,640 historical proposals, obtaining the same 926 positives as the axis test. The two methods share the actor annotations. Of 835 plans in scenes with observed gate entry by the chosen actor, 833 received the same categorical label after substituting that actor's recorded occupancy. An absent ego accounts for 789 predicted labels. This class accounts for most of the agreement. Varying the speed assumption can also change the selected actor. Here the reference labels come from recorded occupancy.

\subsection{Physical margins under perturbation}\label{protocol:margins}

The continuous surrogate for a projected time-to-collision threshold of two seconds is the minimum gap on ticks 1 through 20. An extra actor gate measures overlap with a one-metre square on the initial longitudinal axis during a crossing actor's predicted occupancy. For that actor, the temporal margin is the signed gap between contiguous occupancy intervals, with linear interpolation of entrance and exit times. The following margin subtracts one second of nonnegative forward speed plus one metre from projected longitudinal bumper clearance for an initially aligned lead car over three seconds. We retain times with lateral separation at most 2.6\,m. The acceleration margin is $4\,\mathrm{m/s^2}$ minus peak absolute longitudinal second differences divided by $(0.5\,\mathrm{s})^2$ in the initial ego frame. This is a comfort proxy. It is not a full vehicle dynamics test. We require each margin to exist at the seed and throughout all 160 perturbations, conditioning arrival and following on stable availability.

A map check uses the signed distance to the boundary of the union of nuPlan drivable polygons, positive inside. It takes the minimum across the ego center and four corners at 80 ticks, differentiating the active point and edge. The map test evaluates the sampled poses.

\subsection{Estimation and uncertainty intervals}

For the historical analyses, all methods use the same bootstrap multiplicities for each recording. We draw 5,000 samples of recordings with replacement and recompute each paired contrast. The intervals use the 2.5th and 97.5th percentiles unless otherwise specified. In the representation, expanded perturbation and planning experiments we use 10,000 paired recording resamples. Each interval conditions on the fitted checkpoints and the sampled scenes.

For area under the risk--coverage curve, we average the positive fraction among retained cases over all nonempty prefixes ordered by increasing score, averaging over within-tie permutations.

\paragraph{Reference perturbations.}
For the 44-recording study, we kept the first 32 independent perturbations for candidate estimators and the last 128 for evaluation. For a reference fraction $u$ the variance of its estimation error is estimated by $u(1-u)/127$. For predictions $p,q$ the reference component of the variance of the average loss difference over $N$ independent perturbation banks is estimated by $4\sum_i(p_i-q_i)^2u_i(1-u_i)/(127N^2)$. For the fixed-scale and eight-draw contrasts in Section~\ref{sec:tests}, the corresponding standard errors are 0.00029 and 0.00034. Recording bootstrap intervals separately reflect the observed between-recording variation. We clip probabilities only for log loss at $10^{-7}$ and $1-10^{-7}$ and report calibration error using ten equal-width bins.

\subsection{Hardware and numerical precision}

Training and simulation shared NVIDIA A100-SXM4-40GB devices. The timing experiments synchronize CUDA and distinguish generation with cached conditioning from inference that includes the encoder (Appendix~\ref{app:batch-timing}). The timing study reports FP32 and mixed-precision results separately. In the reactive nuPlan experiments in Appendix~\ref{app:feedback}, simulation on shared GPUs ran slower than real time.

%% file: sections/appendices/C.tex
\section{Representation dependence and invariance}\label{sup:C}\label{app:replay}

\textit{accel} uses velocity variation to monitor failures in embodied policies. Ensemble variation~\citep{ensembles} concerns multiple fits. We distinguish it from variation induced by varying the initial noise for a single fit. Mapping either source to collision frequency requires calibration against outcomes~\citep{guo2017calibration,ovadia2019trust}.

For RQ1 we hold both the solver trajectory and the four independent reference plans fixed. This isolates the effect of reporting a velocity in different coordinates. We also vary the observation times on a stored trajectory to separate measurement from integration.

\subsection{Matched queries in Pittsburgh}\label{app:pittsburgh}

\begin{figure*}[t]
\centering\includegraphics[width=\linewidth]{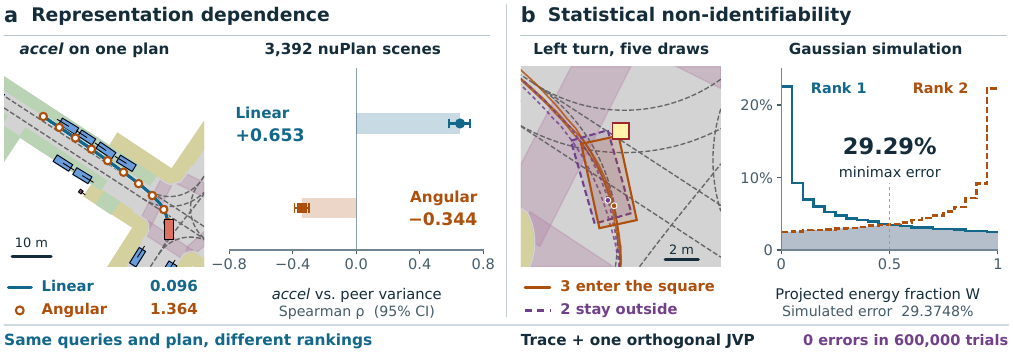}
\caption{\textbf{Matched-query replay and Gaussian rank simulation.}
\textbf{a} In Pittsburgh, the line and circles trace the same plan, scored in linear and angular coordinates at the same four FM4 queries. The scores correlate in opposite directions with planar variance across four independent plans. Points average five fits across 3,392 nuPlan scenes. Whiskers give 95\% intervals from 10,000 paired resamples of 53 recordings.
\textbf{b} Three of five vehicle footprints enter the marked square. Outlines show plans 1 and 4 at 1.0\,s (scale bar 2\,m). In a separate Gaussian experiment, histograms show the projected energy fraction $W$ for 200,000 trials per rank of $\Pi$. Shading shows empirical overlap. Half the overlap integral of the population densities gives the minimax rank error. A separate check adds the orthogonal product in Eq.~\eqref{eq:rankjvp}, with 300,000 trials per rank.}
\label{fig:limits-details}
\end{figure*}

Figures~\ref{fig:decision-evidence}c, \ref{fig:limits-details}b and~\ref{f06}b show plans 1 and 4 in sampling order (training seed 3402, 432 updates). We use plan 1 for the matched-query comparison. Each of the five trajectories in the four-query replay matches the corresponding archived array of 80 poses exactly. The two views in Fig.~\ref{fig:limits-details} use the rear axle at the planning instant as their origin, forward up and vehicle left to the left. The left view overlays the first trajectory with circles at intervals of eight forecast ticks. The right view enlarges the crossing and superposes two vehicle bodies at 1.0\,s. The square has side length 1\,m. Its center is 8.63\,m ahead of the initial rear axle on the ego axis. Occupancy is computed from the full oriented vehicle footprint at each tick.

At each $\lambda\in\{1,0.75,0.5,0.25\}$ the state and velocity are flattened into 560 coordinates. Convert to $w_A$ using Eq.~\eqref{eq:scale}, leaving the network inputs and solver steps fixed. With $K=4$, the original score is $\mathrm{accel}=4U_L=0.095681$. Applying the same formula to the angular tangents gives $4U_A=1.363773$. The two descriptions recover the same positions and headings at all 80 forecast times. The same driving plan therefore receives uncertainty scores that differ by a factor of approximately 14.25 solely because of the chosen representation. We next examine whether this discrepancy also affects the association with predictive dispersion across scenes.

\subsection{Gaussian Simulation of the Correlation Reversal}\label{app:scalar-reversal}

In the scalar Gaussian experiment of Section~\ref{sec:reverse}, two Euler steps with independent noise gave correlations 0.333 and $-0.064$ with four-peer variance. Using the endpoint law instead gave 0.409 and $-0.084$. The population sign survives replacing exact variance by its noisy estimate here because the focal noise is independent of the peer noises.
\begin{figure*}[!t]
\centering\includegraphics[width=.86\linewidth]{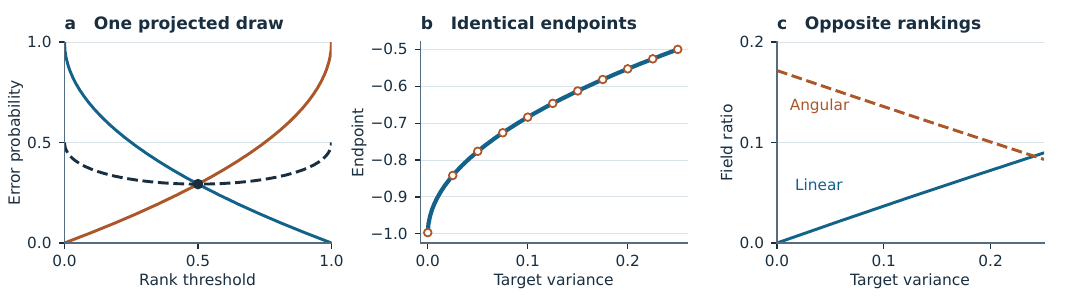}\caption{Analytical examples. (a) Conditional errors under ranks one (blue) and two (orange) and their equal-prior average (dashed). The common minimum of the worst-case and average risks is marked. (b) In a separate scalar Gaussian example, the exact endpoint at noise value one is identical under linear (line) and angular (circles) descriptions. (c) The two field ratios order these same scenes in opposite directions. Random initializations preserve the opposite signs of the population associations, without requiring a complete reversal of individual ranks.}\label{f02}
\end{figure*}

Appendix~\ref{app:rank-sim} details the rank test in Fig.~\ref{f02}a. In Fig.~\ref{f02}b,c, the two rankings are exactly reversed at $e=1$.

With independent noises, the population claim is weaker. In 400,000 analytical draws of scenes with $a$ uniform on $[0.01,0.25]$ and four peers, the correlations were $0.266$ and $-0.039$ on the exact path. The driving experiments below measure the effect in learned fields.

\subsection{State normalization and time parameterization}

Unless otherwise specified, fixed-query comparisons average Spearman correlations across five paired fits of each four-step planner at 432 updates on all 3,392 development scenes. Intervals use 10,000 paired recording resamples.

\begin{figure*}[!t]
\centering\includegraphics[width=.92\linewidth]{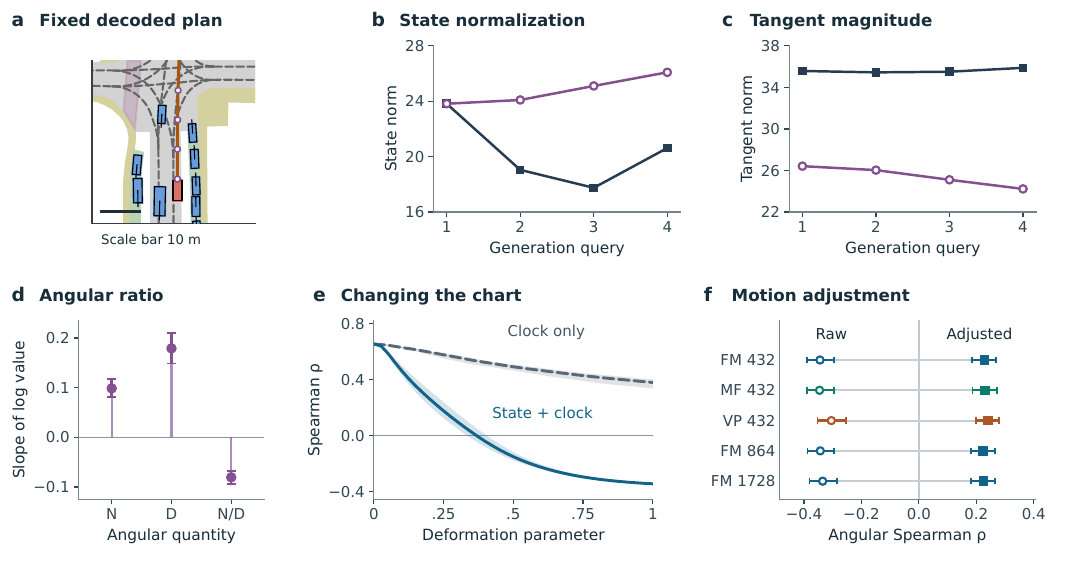}
\caption{Representation dependence at fixed queries. (a) The first development plan in the WoTE bird's-eye view. The line shows the linear description and open markers show the identical angular plan at every seventh forecast sample from 0.4~s within the crop. (b,c) State and tangent norms at the same four calls, in normalized action coordinates. (d) Regressions of log angular numerator, denominator and ratio on fractional rank of peer variance. (e) Changing the clock alone leaves the association positive. Changing state and clock together crosses zero. Bands span the five training runs. (f) Angular associations before and after linear rank adjustment for initial longitudinal speed, plan displacement, length and mean absolute lateral offset. Numbers give training updates. Panels (d,e) use FM4 at 432 updates. Panels (d--f) average five fits over 3,392 scenes. Bars in (d,f) give pointwise 95\% intervals from 10,000 paired resamples of 53 recordings.}\label{f03}
\end{figure*}

On the development panel at 432 updates, the linear association was $0.653$ [0.586, 0.714] and the angular association was $-0.344$ [$-0.389$,$-0.295$]. The paired difference (linear minus angular) was 0.998 [0.913, 1.070]. Their mutual rank correlation was only $-0.138$. The sign change concerns the association of each score with peer variance. The decoded plans matched the stored plans exactly. Local reconstruction error was below $10^{-6}$ in normalized coordinates.

Changing only the clock reduced the correlation to $0.379$. Changing only state normalization gave $-0.267$. Along $p=b$ the mean correlation crossed zero between 0.350 and 0.375 on the sampled grid (Fig.~\ref{f03}). The VP4 control with deterministic denoising updates~\citep{song2021ddim} gave $0.658$ and $-0.305$ on its own unchanged queries. At 1,728 updates the FM4 pair was $0.653$ and $-0.335$ in development and $0.703$ and $-0.296$ on 27 separate historical recordings. State normalization alone is sufficient to reverse the correlation in this experiment, while changing the clock alone preserves its positive sign. These controls identify state normalization as a key contributor to the observed representation dependence.

\subsection{Explaining the Correlation Reversal}\label{app:frozen-scores}
In a regression on fractional rank of peer variance, the slopes for $\log N_A$ and $\log D_{v,A}$ were 0.099 and 0.179. Their difference, $-0.081$ before rounding, is the slope for $\log U_A$. This identity concerns linear slopes on a common regressor. It does not apply to differences of Spearman coefficients.

We next froze the first clean and noise estimates across all four queries. The Spearman correlation between the frozen and observed angular scores was $0.977$ [0.971, 0.981] for FM4 and $0.979$ [0.974, 0.983] for VP4. Merely rotating the coefficients of one pair therefore reproduced much of the ranking. For FM4, preserving the norms while imposing orthogonality gave a correlation of $-0.356$ with $V$. Keeping the angle but equalizing the norms gave $-0.003$. In the orthogonal control, the four-query ratio decreases with $\|\hat x\|/\|\hat e\|$ on this grid (Appendix~\ref{sec:frozen-proxy}). The frozen score can encode the scale of a proposed action even in the absence of later revisions.

The dependence of the frozen score on the magnitude of the estimated action raises a further question. How much of its association with predictive dispersion can be explained by the vehicle's nominal motion? Residualizing both ranks linearly on initial speed, plan length, displacement and mean absolute lateral offset gave $0.228$ [0.185, 0.268] for the angular score. A nonlinear, recording-disjoint adjustment gave $0.042$ [0.012, 0.071]. Thus even the adjusted magnitude depends on how motion is controlled.

\begin{figure}[t]
\fig{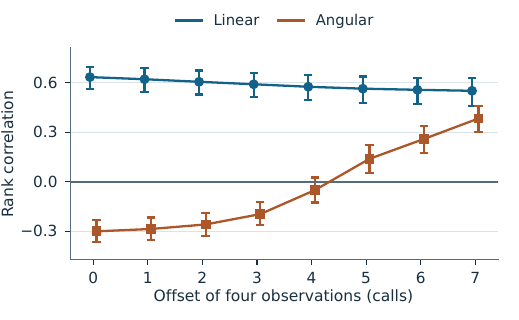}{Four observations from a stored 32-call FM solve. At offset $j$ we read indices $j,j+8,j+16,j+24$. All five generated trajectories per scene stay fixed. Estimates use 848 development scenes from 53 recordings, one fit and paired 95\% recording intervals.}
\end{figure}

\subsection{Sampling position at fixed integration steps}
To separate observation from numerical integration, we stored 32-call solves for 16 scenes per development recording at seed 3402. The first draw supplies the observation and the same four peers supply $V$ throughout. Reading indices $0,8,16,24$ gave an angular correlation of $-0.300$. Reading all 32 gave $0.372$. This comparison changes both density and the last time observed (Fig.~\ref{f11}).

At fixed count and spacing, moving the four observations to $7,15,23,31$ alone gave $0.384$ [0.300, 0.460], a paired change of $0.683$ [0.554, 0.806]. Densifying only the early window to all 25 indices from 0 through 24 gave $-0.292$. Spanning both ends with $0,10,21,31$ gave $0.023$ [$-0.049$, 0.092]. Reading the full grid over those endpoints added $0.349$ [0.275, 0.415]. A scalar correction based solely on the number of calls cannot account for these differences. These offset comparisons use training seed 3402.

\paragraph{Replication across fits.}
Each source contributes its first 16 cached scenes. We keep the five solves, scene order and definitions fixed within a fit. The first 32-call trace supplies the measurements. The remaining four endpoint plans supply the reference variance. Table~\ref{tab:rep} gives within-fit rank correlations, averaged over the indicated fits. For each bootstrap replicate we resample recordings with replacement, re-rank observations with their multiplicities and average over the same fits. Intervals condition on these fits.
\begin{table}[t]\centering\footnotesize
\caption{Angular field association on 32-call solves. Early uses indices 0, 8, 16, 24. Late adds seven to each index. The last column gives the paired late-minus-early difference.}
\setlength{\tabcolsep}{4.7pt}
\begin{tabular}{lrrrrl}\toprule
Cohort & Updates & Fits & Early & Late & Difference [95\%]\\\midrule
Dev. &432&5&$-.321$&.442&.763 [.648,.872]\\
Hist. &432&5&$-.337$&.489&.825 [.661,.974]\\
Dev. &3456&1&$-.295$&.394&.689 [.556,.812]\\
Hist. &3456&1&$-.280$&.427&.707 [.508,.891]\\\bottomrule
\end{tabular}\label{tab:rep}
\end{table}
The development and historical panels have 848 and 432 scenes, respectively. The initial offset analysis used the first of five training seeds. We then fixed the contrast and replicated it on the other fits and historical records. The long-training arm uses seed 3402. On the five original fits the linear correlations vary from 0.650 to 0.539 across the two windows in development and from 0.723 to 0.662 in the historical panel. In all comparisons the readout changes while the stored states remain fixed.

All five fits gave opposite signs across these windows on both panels (Table~\ref{tab:rep}). The linear association remained positive throughout. The sign of the association therefore depends on where the generation trace is observed, even when the integration steps, candidate trajectories and number of observations remain fixed.

\subsection{Prediction Revision in physical coordinates}\label{app:revision-replay}

We next return to matched observation points and examine whether Prediction Revision preserves its values and rankings across equivalent representations.

For Fig.~\ref{fig:decision-evidence}b we replay the first sampled plan in each of 3,392 development scenes for five fits each of FM4 and VP4. At each of the four stored queries we recover the clean estimate independently in linear and angular coordinates using Eq.~\eqref{eq:rev} and the angular inverse in Section~\ref{method:revision}. We use double precision and the same latent norm in both coordinates. Across the 16,960 paired traces per planner, the maximum absolute differences in $U_{\rm rev}$ were $2.66\times10^{-15}$ for FM4 and $7.99\times10^{-15}$ for VP4, rounded to three significant figures. The two representations gave identical scene rankings within every fit. The left plot compares $4U_L$ with $4U_A$ on the same traces. The linear score for FM4 is $\mathrm{accel}$, and the angular score for VP4 is angular tangent variation.

For each of the four matched queries we recover the clean trajectory before measuring a change in position or heading. We retain the same decoder, time indices and norm for each representation. In a separate check across four representations on 1,728 historical scenes, the maximum discrepancy in latent Prediction Revision was at most $8\times10^{-15}$ and all scene rankings agreed. Table~\ref{tab:revision} separates the effect of this invariant decoding from the choice of physical channel. Planar Prediction Revision tracked peer planar variance more closely than the latent and heading variants, with no additional solves.

%% file: sections/appendices/D.tex
\section{Jacobian estimates of decision uncertainty}\label{sup:D}\label{app:jactests}

A directional product can reveal a missing component of an affine map. For a nonlinear planner we ask how a small change in noise affects a specified physical margin. We compare the predicted scale with empirical variation, then compare probabilities at the same nominal clearance.

\subsection{Directional probes in the Gaussian family}\label{app:rank-sim}

\judfig{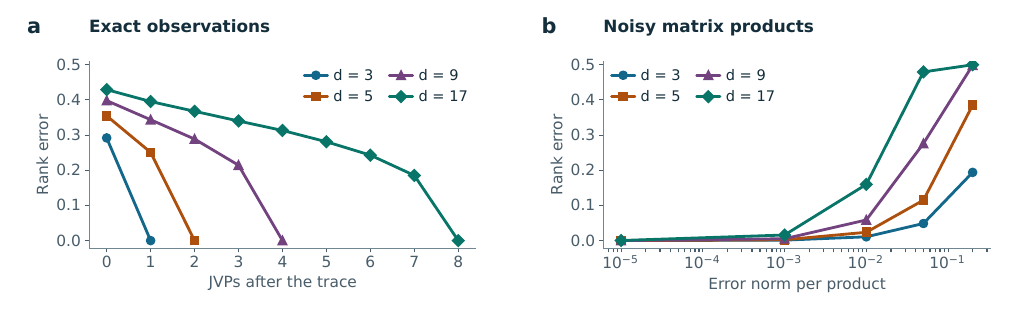}{\textbf{How many products resolve the ambiguity?} In the two central ranks of each odd dimension, the trace supplies the first random projection. Left, simulated equal-prior error for the optimal rule, with 200,000 beta draws per rank at each nonterminal point. Terminal zeros follow from the rank theorem. Right, rank errors for 4,000 sets of random directions per rank at a fixed diagonal projector with noisy product observations at the minimum sufficient query count. The two ranks are weighted equally. See Appendix~\ref{ext:rank}.}

Draw a uniform unit vector $d$ in three dimensions by normalizing a standard Gaussian vector. Use $dd^\top$ for rank one and $I-dd^\top$ for rank two. Each trial draws its own direction and independent initial noise $e$. In Fig.~\ref{fig:limits-details}b the two step functions give normalized counts in 20 equal bins on $[0,1]$. Shading denotes the smaller bin mass. We evaluate errors on the underlying observations, assigning rank two for $W>1/2$. The threshold coincides with a bin edge. The minimax calculation uses the continuous densities in Appendix~\ref{app:minimax-trace} and does not depend on bin width.

The Monte Carlo calculation with 200,000 independent initial noise draws per rank gave errors 0.29297 and 0.294525. Their average, 29.3748\%, is within two Monte Carlo standard errors of the analytical risk. Numerical integration of the two beta densities gave 0.29289322. Figure~\ref{f02}a shows the conditional and average errors as the threshold varies.

In three dimensions, an observed trace fixes the plane spanned by the two projected components of the noise. We query the terminal Jacobian along a unit normal to this plane (Eq.~\eqref{eq:rankjvp}). In a separate simulation with 300,000 trials per rank the trace alone produced errors of $29.322\%$ and $29.314\%$ for ranks one and two. The additional product resolved every trial. Figure~\ref{j:2} tests the query threshold in larger dimensions and with noisy products.

\subsection{Noise sensitivity on nuPlan}

The Gaussian experiment demonstrates how a directional derivative reveals information absent from the observed trace. For a driving planner, we now examine whether differentiating a physical safety margin provides an accurate estimate of its response to perturbations of the initial noise.

\judfig{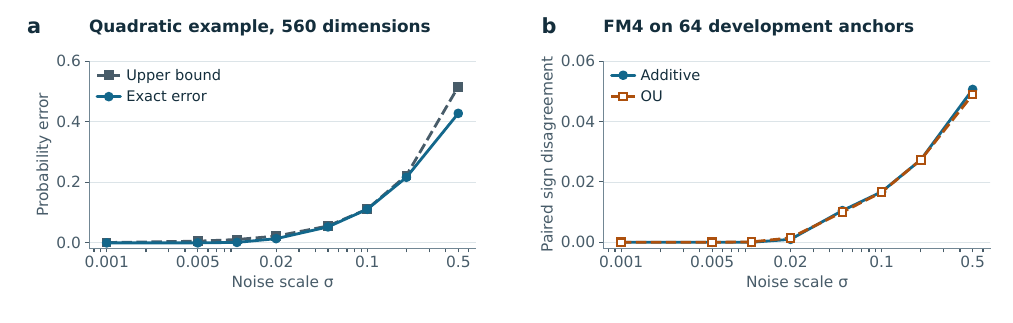}{\textbf{Two effects of noise scale.} Left, the analytic error and example-specific bound of Eq.~\eqref{ext:quadratic} for $\mu=0.02$, $\kappa=0.01$. Right, the empirical disagreement between the tangent and nonlinear events at the same perturbation, averaged over 64 development anchors. Additive and Ornstein--Uhlenbeck (OU) perturbations share innovations. The quadratic bound applies only to the left panel.}

\paragraph{Development sweep.}
We used 32 development scenes from 23 recordings, two signed anchors per scene, eight logarithmically spaced or intermediate scales from 0.001 to 0.5, and 128 reference perturbations per law and scale. Innovations were paired. At 0.1 and 0.5, additive sign disagreement was 0.0167 and 0.0507, versus 0.0166 and 0.0490 under OU. The OU transition preserves the prior only if its input has that prior. Neither a bisection anchor nor a fixed conditional seed is a random draw from the prior.

\paragraph{Historical panel.}
We select eight scenes by hash per historical recording, giving 216 scenes. Two lack current actors. For each of the remaining 214 we generate 64 independent additive perturbations with coordinate standard deviation 0.1, holding the actor forecast fixed. The target standard deviation is computed from all 64 resulting signed margins with one degree of freedom removed. Each model uses the same innovations. Spearman correlations between predicted and sampled margin standard deviations are 0.985 for FM4, 0.983 for VP4 and 0.995 for MeanFlow. The recording intervals are [0.963, 0.995], [0.961, 0.998] and [0.990, 0.997], respectively. The associated mean binary Brier losses are 0.00320, 0.00451 and 0.00095. Few signs change at this radius.

Central differences along the unit margin gradient, at step 0.001 on 12 historical examples per model, have median relative discrepancies of 0.73\%, 1.05\% and 8.94\% from the corresponding gradient norms. Small derivatives and switches of the limiting constraint make the MeanFlow check particularly sensitive. We also scale the four seed channels by $(0.4,2,3,0.75)$ and undo that scaling inside the generator. Multiplying the transformed gradients by these channel factors restores the original gradients to within $1.8\times10^{-7}$ in maximum absolute coordinate error on these examples.

\paragraph{Validation panel.}
We sample 48 scenes per recording by hash to evaluate ordinary anchors and use two independent initial noise draws per scene. Of 2,112 scenes, 31 had no eligible actors. The uncalibrated full VJP tracked the empirical standard deviation of the signed safety margin ($\rho=0.964$). Brier loss was 0.00267 for the full VJP and 0.00297 for eight sampled indicators, a paired difference of $-0.00030$ [$-0.00050,-0.00014$]. With 32 perturbations, the difference shrank to $-0.00004$ [$-0.00008,0.00001$]. Gains depend on the constraint. For overlap at an interaction gate the nominal sign alone scored better than the full VJP (Table~\ref{tab:margins}).

\paragraph{Distance strata.}
Among the 4,162 ordinary anchors, 958 have negative nominal margins, of which 55 exhibit both violation and non-violation outcomes under perturbations. The remaining 46 mixed-outcome anchors have nonnegative nominal margins. For margins in $[0,0.05)$, $[0.05,0.25)$, $[0.25,1)$ and $[1,\infty)$ metres, the counts of mixed anchors were 13/19, 15/94, 14/696 and 4/2,395. The respective Brier scores for the full VJP were 0.14842, 0.02224, 0.00088 and 0.00006. These results show that local perturbations are most likely to change the decision near the safety boundary.

Only 101 of the 4,162 ordinary anchors (2.43\%) exhibit both outcomes under perturbation. Most anchors therefore provide limited information about how sensitivity affects decisions near the boundary. We address this imbalance by constructing anchors at matched nominal margins.

\subsection{Violation probability at matched clearance}\label{app:matched-margins}

The historical and validation experiments share the same targets, $-5$ and $+5$\,cm, and evaluate each anchor with 128 independent reference perturbations. They differ in the size of the initial seed bank and the number of bisection steps.

\paragraph{Validation recordings.}
The ordinary design selects scenes by a hash of the scenario identifier. The boundary design uses all scenarios and can include the same scenes. The first two of the 64 independent noise draws also supply the ordinary anchors, with separate perturbations. We prespecified the two FM4 comparisons with Fixed scale and MC8. We bootstrap mean loss over anchors by resampling the 44 recordings in pairs across estimators.

We select the two closest qualifying seeds, one with a gap strictly below $-0.05$\,m and the other with a gap strictly above $+0.05$\,m. Each target undergoes 14 sequential bisection steps on this segment. We keep both anchors if both errors are at most 35\,mm. The maximum FM4 error was at most 4.71\,mm.

We screened 64 seeds in each of 4,224 scenes from the same segments. In 798 scenes the signed gap spanned both $-5$ and $+5$\,cm. All 1,596 anchors met the tolerance and 1,543 had mixed reference outcomes. After bisection the median seed norm fell from 23.64 to 19.93.

\paragraph{Seed geometry.}
Bisection between two initial noise samples can reduce the norm of the resulting seed. To examine whether this geometric effect influences the estimator comparison, we repeat the boundary search while fixing the seed norm.

Only 279 of 1,596 FM4 anchors lie in the central 90\% radial interval of a standard Gaussian in 560 dimensions. In a post hoc stress test we normalized both search endpoints and every midpoint to radius $\sqrt{560}$, used independent new perturbations and retained 644 pairs meeting the original sign and tolerance rules. The full VJP minus MC8 loss difference was $-0.02243$ [$-0.02435,-0.02032$]. The improvement over MC8 persists under the fixed-radius construction, supporting the contribution of local sensitivity when seed magnitude is controlled.

\paragraph{Historical recordings.}
Using five archived proposals per scene, we require gaps bracketing both $-0.05$ and $+0.05$~m. Among seeds on each side we choose the closest qualifying gap to that side's target. We take up to three scenes per recording in fixed hash order, without inspecting logged overlaps. On the segment joining the seeds we perform 11 bisection steps per target, retaining a bracket around that level. All selected anchors meet the 0.035~m tolerance, with maximum absolute errors of 0.0172~m on development and 0.0072~m on evaluation after rounding upward. No anchor has a zero gradient.

For Fixed scale, we fit a separate scale $s$ for $\Phi(-\mu_m/s)$ under each perturbation law by minimizing binary cross-entropy over 302 anchors from 151 scenes in 53 development recordings. The resulting scales are 0.08560~m (additive) and 0.08589~m (Ornstein--Uhlenbeck). The 150 evaluation anchors have disjoint recording sources. Each has 128 reference perturbations per law. For observed fraction $q$ of negative margins, the average binary Brier score of prediction $p$ equals
\[
  (p-q)^2+q(1-q).
\]
Each anchor has equal weight. The maximum conditional standard error of a reference fraction is $1/(2\sqrt{128})\simeq0.044$. When the nominal gap is negative, the probability of switching to separation is the complement of the violation probability. We score violations on both sides.

The historical evaluation comprises 75 scenes from 26 recordings. Of 150 anchors, 144 produced both signs. The full VJP reduced mean Brier loss from 0.222 to 0.196 relative to Fixed scale, a paired difference of $-0.0264$ [$-0.0313$,$-0.0216$]. The corresponding difference for the Ornstein--Uhlenbeck transition was $-0.0263$ [$-0.0312$,$-0.0215$].

\begin{figure}[t]
\centering\includegraphics[width=\linewidth]{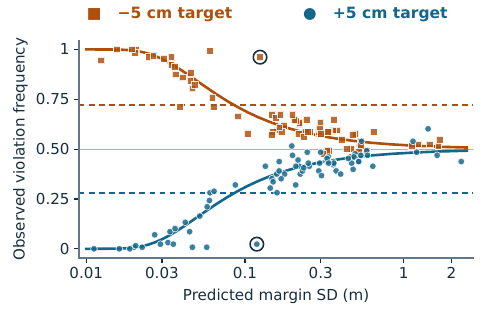}
\caption{\textbf{At nearly fixed clearance, sensitivity separates plans.} Each point is the observed frequency of CV overlap in 128 independent perturbations of one seed. Solid curves show $\Phi(-\mu_m/\sigma_m)$ at the two target gaps. Dashed lines show Fixed scale. Scores use each seed's actual gap. Rings identify the two largest absolute frequency errors, both from one scene.}
\label{fig:response}
\end{figure}

Figure~\ref{fig:response} shows why the gradient helps. With approximately 5\,cm of clearance, some plans almost never enter the violating region while others do so in nearly half their perturbations. Fixed scale predicts almost the same probability for all plans on that side. For negative gaps the trend runs in the opposite direction. Only nine of the 150 estimates differ from their measured frequencies by more than 0.10.

For the additive law, the unscaled linear approximation lowers Brier loss by 0.0278 at positive nominal gaps and 0.0250 at negative gaps (75 anchors each). It reduces average absolute error against the empirical frequencies from 0.1585 to 0.0402 and cross-entropy from 0.6375 to 0.5654, clipping probabilities to $[10^{-6},1-10^{-6}]$ for logarithms. Changing the perturbation to $\sqrt{0.99}\,e+0.1\xi$ gives Brier losses 0.22236 and 0.19602 with the first-order drift included in the derivative estimate. This transition preserves a standard Gaussian marginal only when started from that marginal. The selected seeds have a different law.

\subsection{Physical constraints and calibration}

\judfig{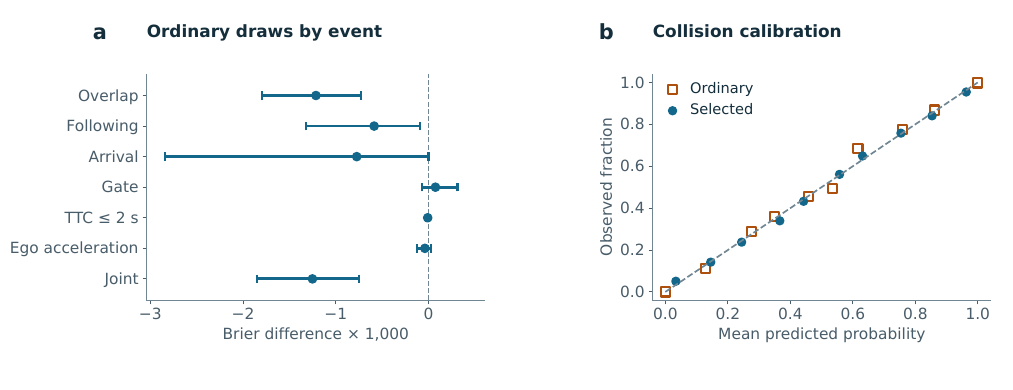}{\textbf{Different constraints, different effective sample sizes.} Left, full VJP minus nominal sign in binary Brier loss on ordinary draws, with 95\% paired recording intervals. Negative values favor the derivative. Right, full VJP calibration in ten equal-width bins. In ordinary draws 4,114 of 4,162 predictions lie in the two outer bins, leaving just 2--11 anchors per interior bin. The diagonal is perfect calibration.}

We applied the margins in Appendix~\ref{protocol:margins} to all anchors for which the relevant actor and margin remained available across all 160 perturbations. Table~\ref{tab:margins} compares the local violation probability with predicting the nominal sign. Figure~\ref{j:5} reports calibration and the number of anchors with both outcomes.

\begin{table}[ht]
\centering\small
\caption{Violations under ordinary draws. $n$ counts eligible anchors, $b$ counts anchors with both signs. Losses are Brier scores multiplied by 1,000.}\label{tab:margins}
\begin{tabular}{@{}lrrrr@{}}\toprule
Constraint & $n$ & $b$ & Sign & Full VJP\\\midrule
CV overlap & 4162 &101&3.887&2.674\\
Following &1438&16&1.896&1.310\\
Arrival gap &237&2&1.846&1.072\\
Gate &1014&4&0.200&0.275\\
TTC threshold &4162&4&0.071&0.062\\
Acceleration &4224&7&0.194&0.155\\
Overlap or acceleration &4162&105&4.011&2.760\\\bottomrule
\end{tabular}
\end{table}

The Jacobian estimator reduces Brier loss relative to the nominal sign for six of the seven evaluated constraints. Among the individual constraints, the largest absolute improvement occurs for constant-velocity overlap, where the reference perturbations also provide the most mixed-outcome anchors. The number of anchors exhibiting both outcomes varies substantially across constraints, making the constant-velocity overlap experiment particularly informative for evaluating probabilistic predictions.

We integrated the two-dimensional Gaussian for the last row using the gradient correlation and 64-point quadrature of the derivative of the bivariate normal CDF with respect to correlation. Multiplying the two survival probabilities yielded the same loss to the displayed precision. The stop-line analysis lacked paired signal states and applicability labels.

\paragraph{Following, crossing and road departure.}
In the historical panel, three focal plans had a defined temporal arrival gap. The spatial gate and following rules use the geometry in Appendix~\ref{protocol:margins}.

For FM4, requiring a valid nominal margin and all perturbations yields 94 following scenes (23 recordings) and 40 crossing-square scenes (22 recordings). Only one scene in each set exhibits both signs across 64 perturbations. The map check uses two scenes per historical recording and 32 perturbations per scene, with both signs in 2 of 54 scenes. Estimated versus empirical standard deviations correlate at 0.994, 0.995 and 0.996, respectively. These correlations measure margin variation across perturbations.

\subsection{Changes in the active constraint}

The local approximation assumes that the constraint determining the nominal margin remains informative under nearby perturbations. In driving scenes, a perturbation can change either the closest actor or the time of closest approach. We investigate how these changes affect probability estimation.

\judfig{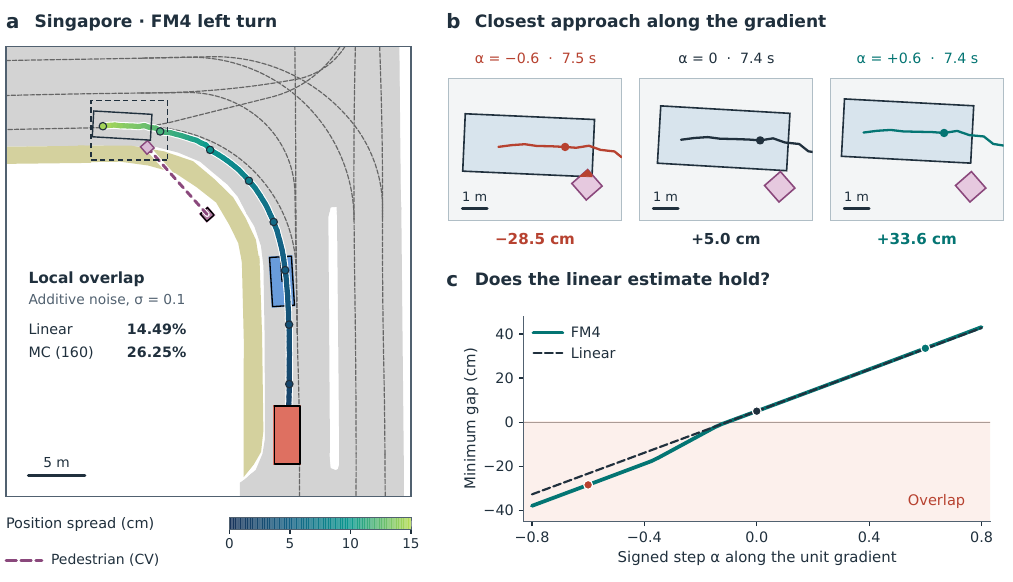}{\textbf{When a turn moves the active time.} A left turn in the nuPlan development set (Singapore).
(a) Color gives the square root of the summed position variances over 160 perturbations.
The dashed path extrapolates a pedestrian at constant velocity.
(b) Offsets along the unit gradient of the gap with respect to initial noise change the closest approach from 7.4 to 7.5 s.
(c) Across 65 FM4 evaluations, the signed gap departs from its tangent on the overlap side.
The local estimate is 14.49\%, compared with 42 projected overlaps in 160 draws (26.25\%). We selected the positive anchor with greatest absolute terminal heading in the development sweep. This descriptive visualization pools the 32 candidate and 128 reference draws. Reported estimator comparisons use only the independent reference draws.}

\judfig{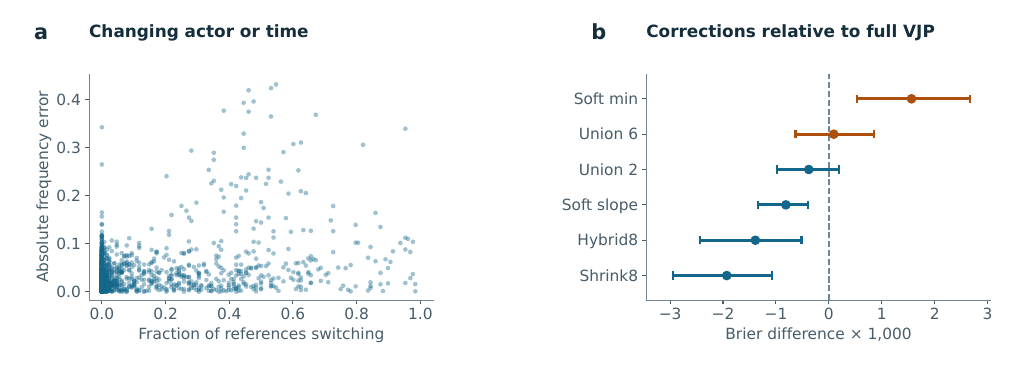}{\textbf{Nonlinearity and active constraints.} Left, each of the 1,596 FM4 anchors contributes its observed fraction of actor or time changes and absolute probability error. Both use the same reference perturbations. Right, paired Brier differences from the full single-branch VJP. Negative favors the alternative. Hybrid8 uses the unshrunk correction and Shrink8 uses the paired correction with shrinkage. Bars show unadjusted 95\% recording intervals.}

A single VJP differentiates the gap for the closest actor at the time of closest approach. Figure~\ref{j:8} illustrates a shift in this time during a turn. We compare errors across observed switch frequencies (Fig.~\ref{j:10}).

On 865 anchors with no observed actor or time switch the mean absolute frequency error was 0.0315. It rose to 0.0524 on the other 731 anchors and to 0.0867 for the 129 with switches in at least half the references. This stratification tracks changes in actor and time. The separating axis can also change at a fixed actor and time. More frequent changes in the active constraint are associated with larger probability estimation errors.

We formed the affine union by retaining the two or six smallest actor-time gaps. We applied 8,192 scrambled Sobol points to a correlated Gaussian via a Cholesky factor of the gradient Gram matrix with a $10^{-13}$ diagonal ridge. Both contrasts with the full VJP were unresolved. A negative log-sum-exp minimum with temperature 0.02\,m worsened loss to 0.19480. Using only its derivative and retaining the exact gap gave 0.19242.

\paragraph{Historical comparison.}
Across the additive perturbations, the limiting actor changes at least once for 34 of 150 anchors. The limiting time changes by at least 0.5~s for 35 anchors. Mean absolute error in probability is 0.0474 for those 35 versus 0.0380 for the rest. Adding curvature along the gradient from two extra solves at offsets $\pm0.1$ raises aggregate Brier loss from 0.19575 to 0.19600. This correction ignores orthogonal curvature and changes of the active constraint.

In a Las Vegas scene the two anchors yield 123 and 3 violations in 128 perturbations, compared with predicted probabilities of 0.657 and 0.337. The estimated standard deviations of 12.4 and 11.9\,cm are about four times the observed 2.9 and 3.1\,cm. The limiting actor stays fixed, but the limiting time changes in 82 and 55 perturbations, respectively. The closest time can therefore shift even when the same vehicle determines the gap.

\subsection{Continuous sampling and paired correction}\label{app:paired-correction}

The observed deviations from the local linear approximation motivate using a small number of additional perturbations to refine the probability estimate. We evaluate two approaches that use these samples differently.

Let $m_j$ be the gap from an additional perturbation. The RMS control ($k=8$ for RMS8) uses $\hat s^2=k^{-1}\sum_j(m_j-\mu)^2$ and returns $\Phi(-\mu/\hat s)$. Under an affine response, $k\hat s^2/s^2$ has a chi-square law with $k$ degrees of freedom, where $s$ is the exact perturbed gap standard deviation. The estimator captures some nonlinear motion but also folds mean shifts into its scale. Table~\ref{tab:rms} compares RMS8 with the full VJP across objectives and seed selection rules.

Paired correction uses the difference between violation indicators for the nonlinear planner and its linear approximation under the same perturbation (Appendix~\ref{ext:hybrid}).

We estimated $B$ by the average within-anchor variance of the indicator residuals on the development sweep at $\sigma=0.1$. We estimated $A$ by subtracting $B/128$ from the mean squared residual mean and flooring the aggregate at zero. The estimates 0.00337 and 0.01335 for $A$ and $B$ yield $w=0.669$ for eight draws. On the expanded FM4 panel, the unshrunk estimator yielded 0.19185. With shrinkage, the loss fell from 0.19324 for the uncorrected estimate to 0.19131. With eight additional perturbations, paired correction reduces Brier loss by 0.00193 relative to the uncorrected Jacobian estimator, demonstrating the value of estimating the residual error of the local approximation. The paired 95\% recording interval for the reduction is [0.00108, 0.00294].

\subsection{Decision disagreement among independent plans}\label{app:plan-disagreement}

The preceding experiments evaluate perturbations around a fixed initial seed. We now examine whether the local sensitivity of one plan also helps identify scenes in which independently sampled plans disagree on a driving decision. The additive experiment uses $e'=e+\sigma\xi$ for fixed $e$, whereas each peer plan here uses an independent $e'\sim\mathcal N(0,I)$.

\begin{table}[t]
\caption{Detecting mixed CV outcomes among four peer plans. The extra plans used for scoring are disjoint from the peers. AP is average precision. Lower area under the risk--coverage curve (AURC) is better.}
\label{tab:jac-mix}
\centering\small
\begin{tabular}{@{}lrrr@{}}
\toprule
Scene score & AUROC & AP & AURC \\
\midrule
\textit{accel} & 0.613 & 0.156 & 0.062 \\
Planar Prediction Revision & 0.622 & 0.162 & 0.060 \\
Margin gradient norm & 0.730 & 0.266 & 0.050 \\
Absolute change (+1 plan) & 0.760 & 0.283 & 0.044 \\
Margin variance (+5 plans) & 0.831 & 0.346 & 0.033 \\
\bottomrule
\end{tabular}
\end{table}

For the disagreement test, 14 of 1,728 historical scenes lack a current actor. A scene is positive when one to three of its four independent peer plans have a nonpositive CV gap. None of the peer gaps is exactly zero. The other five plans used for comparison form an independent bank. We report the absolute gap difference between its first plan and the focal plan, and the sample variance of gaps within the bank. Using just the fraction of disagreeing pairs within that bank gives AUROC 0.827 and AP 0.475. Applying $2p(1-p)$ to the focal local violation probability gives 0.662 and 0.274. The score $2p(1-p)$ describes two local perturbations. Its sampling law differs from the four independent draws defining the target. Coarse endpoint maneuver disagreement occurs in 191 scenes. The auxiliary crossing and following decision tests have only two mixed scenes among 40 and three among 78, respectively.

On 1,714 historical scenes, four independent peers produced both CV outcomes in 171 scenes. The gradient norm improved disagreement AUROC over \textit{accel} by 0.117 [0.070, 0.164] (Table~\ref{tab:jac-mix}). Negative absolute clearance alone reached 0.720. A single extra plan, scored by the absolute change in margin, averaged 0.757 over five disjoint choices of sample. Its mean advantage over the gradient was 0.027 [0.003, 0.051]. For coarse maneuver disagreement, the gradient scored 0.583 against 0.677 for \textit{accel}. The contrast between overlap disagreement and maneuver disagreement shows that the predictive value of a margin gradient depends on the decision encoded by that margin.

\subsection{Planar variance across independent draws}

For dispersion, let $B$ denote the Jacobian of all decoded planar coordinates divided by the square root of the number of poses. The mean of $\|Br\|^2$ over eight independent Rademacher directions estimates $\|B\|_F^2$ conditionally on the focal seed. A disjoint set of 16 Gaussian seeds gives the reference sample variance summed over these normalized coordinates. The sampling comparator uses the cached focal plan and eight fresh draws. Both procedures use eight additional primal traversals. The JVP method also propagates eight tangents.

For global planar dispersion, eight terminal Jacobian--vector products (JVPs) achieve rank correlations of 0.831, 0.783 and 0.950 for FM4, VP4 and MeanFlow on 192 scenes. Reusing the focal plan and sampling eight more gives 0.868, 0.848 and 0.947 against a separate 16-plan reference. The vectorized JVPs take 2.6--2.7 times as long. A derivative tailored to a scalar event has a different cost profile from estimating variability in every direction.

A numerical pilot uses 10 scenes from five recordings, with two directions per scene. At finite-difference step 0.009, median relative errors against forward differentiation are 0.026\% for FM4, 0.024\% for VP4 and 0.211\% for MeanFlow. The correlation comparison uses four scenes each from 48 other development recordings. Bonferroni intervals for JVP minus sampling rank correlation, adjusted for four comparisons within each model, are $[-0.102,0.024]$, $[-0.140,0.006]$ and $[-0.019,0.032]$. In a separate vectorized timing check, eight measurements over two FP32 batches of 12 on shared A100s give median JVP times of 312, 314 and 80~ms versus 118, 117 and 29~ms for direct sampling. Both methods are warmed up, interleaved and synchronized on the GPU. Times include score aggregation with cached context. They differ in batch size and scoring from Table~\ref{tab:jac-cost}.

%% file: sections/appendices/E.tex
\section{Generative objectives and computational efficiency}\label{sup:E}\label{app:extensions}

We vary the training objective and the number of solver calls separately. This design distinguishes variation in the learned map from variation introduced by its numerical evaluation. The timing comparisons then measure the cost of estimating a scalar constraint on the resulting plans.

\subsection{Which velocity is observed?}
MeanFlow predicts an interval average of velocity and supports one-step generation~\citep{meanflow,imeanflow}. Consistency models learn a related mapping along the solution~\citep{cm}. Driving applications already exploit one-step prediction~\citep{meanfuser}. Interval averages can lose temporal structure~\citep{momentflow}, while derivatives can reveal conditional moments inaccessible from values alone~\citep{singlestep}. We use a common transformer backbone~\citep{dit} and an interval-conditioned adapter to distinguish the consequences of changing the training target from those of making fewer calls.

For an exact flow $z_\lambda$ the interval velocity is
\begin{equation}
 u(z_\lambda,\lambda,r)=\frac{z_\lambda-z_r}{\lambda-r}
  =\frac{1}{\lambda-r}\int_r^\lambda v(z_s,s)\,ds .
\end{equation}
Differentiating along the path at fixed $r$ gives $v=u+(\lambda-r)\,du/d\lambda$~\citep{meanflow}. One interval can preserve a displacement while losing the variation inside it. We mark $U$ unavailable for a one-call solve. For several intervals we can compare predicted secants. They carry a different interpretation from instantaneous tangents.

\paragraph{What the interval residual constrains.}
Fix the scene and noise draw. Write $z=x+t(\epsilon-x)$, $v=\epsilon-x$,
$D=\partial_t+v^\top\nabla_z$ with $r$ fixed, and let $f(z,t,r)$ denote
the clean-state decoder, including its adapter. For $t>0$ let $u=(z-f)/t$.
Since $Dz=v$, we have $Du=(v-Df-u)/t$. The forward residual is
\begin{align}
 u-v+(t-r)Du
 &=\frac{r}{t^2}(x-f)-\left(1-\frac rt\right)Df .
\end{align}
Thus the diagonal $r=t$ directly penalizes clean-state error scaled by
$1/t$. At $r=0$, the forward residual is $-Df$. This cancellation holds
for a differentiable decoder on the sampled conditional path. Its
interpretation is limited to the forward value because the derivative
target is detached during optimization. The endpoint $r=0$ has zero
probability under the continuous interval component in training.
For a controlled inference probe we replace each right endpoint by $r=t$
in the trained interval network and keep the same integration mesh,
weights, initial state and update length. Subsequent latent states may
diverge. Each query in this probe uses the diagonal time relation that
appears on one quarter of the training examples.

\subsection{Paired training and measurement}\label{app:training}

The FM and MeanFlow models start from the same parameters and use the paired batches and masks in Appendix~\ref{sup:B}. We evaluate both models with one and four calls.

For five draws, $W_{\mathrm{pair}}$ from Appendix~\ref{app:pair-score} is the mean of the ten pairwise planar distances, each averaged over 80 timestamps. Write $W_{\mathrm{pair}}(o,K)$ for objective $o$ and $K$ equally spaced solver calls at fixed weights. Define
\begin{equation}\begin{aligned}
 \Delta W_{\mathrm{pair}}&=\big[W_{\mathrm{pair}}(\mathrm{MF},4)-W_{\mathrm{pair}}(\mathrm{MF},1)\big]\\
 &\quad-\big[W_{\mathrm{pair}}(\mathrm{FM},4)-W_{\mathrm{pair}}(\mathrm{FM},1)\big],
\end{aligned}\end{equation}
where MF denotes MeanFlow. With a common starting network and an initially zero adapter output, the contrast begins at zero. We track the contrast, the mean displacement error to the logged plan (ADE) and a joint energy score~\citep{energyscore} along the training trajectory.

\subsection{Effect of the call budget}
Comparing one-step MeanFlow with FM4 changes both the training objective and the number of solver calls. We separate these effects by evaluating each trained model under both call budgets.

At 432 updates, one-step MeanFlow had 0.749~m less spread than FM4 but 0.044~m more than one-call FM. The increase from one to four calls was larger under MeanFlow by 0.151~m [0.138, 0.165]. This difference grew to 0.374~m [0.342, 0.407] by 864 updates and 0.420~m [0.393, 0.448] by 1,728 (Fig.~\ref{f04}). At 1,728 updates, the corresponding difference in trajectory dispersion was 0.388~m on the historical recordings. The paired 95\% interval is [0.348, 0.429]~m. Resampling both training pairs and development recordings gave [0.389, 0.452] at 1,728 updates.

\subsection{Error and distributional fidelity}
A change in predictive dispersion can reflect either improved coverage of plausible trajectories or increased prediction error. We therefore evaluate trajectory accuracy and distributional fidelity alongside dispersion.

We use the joint energy score in Appendix~\ref{app:pair-score}, with $d$ equal to the Euclidean distance between concatenated planar paths divided by $\sqrt{80}$. In development, four calls increased ADE by 0.200~m [0.163, 0.242] under FM and 0.503~m [0.456, 0.550] under MeanFlow at 1,728 updates. Yet the energy score improved by 0.462~m [0.409, 0.520] and 0.353~m [0.308, 0.403], respectively. The opposite changes in ADE and energy score show that the effect of additional solver calls depends on whether the evaluation emphasizes individual trajectory accuracy or the distribution of generated plans.

\begin{figure*}[t]
\fig{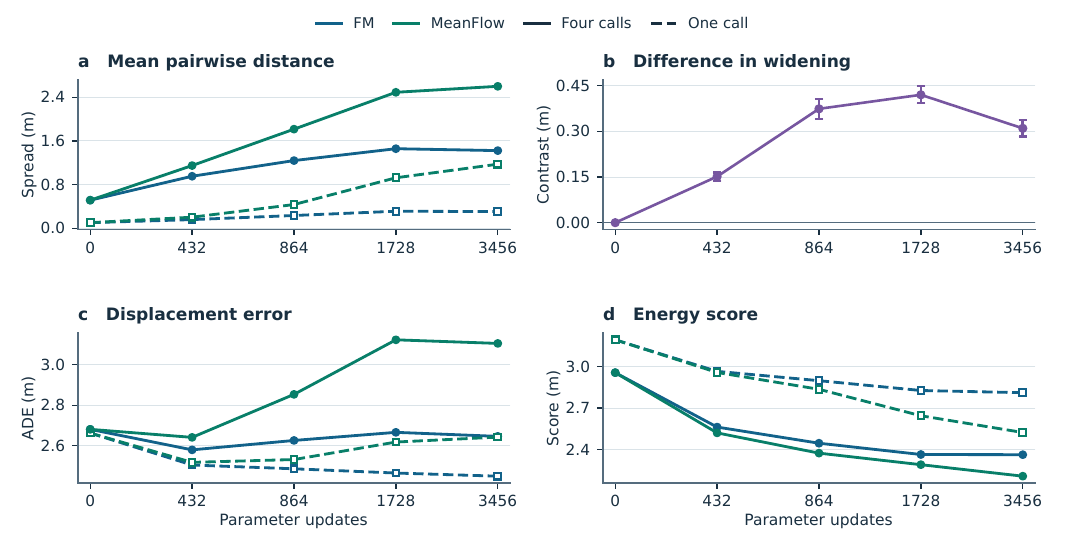}{Training budget and evaluation criterion. Each horizontal position is a checkpoint, equally spaced for readability. (a) Spread is the mean distance between different draws. (b) The four-call increase under MeanFlow minus that under FM, with 95\% recording intervals. (c) Mean displacement error to the demonstration. (d) The energy score compares joint paths and rewards spread when supported by the data. Lower is better in (c,d). All panels use the same 3,392 development scenes and five paired fits after initialization.}
\end{figure*}

\begin{table}[t]
\caption{Timed motion after 1,728 updates. Development means over five paired fits. Rank 6 is the frequency with which the demonstration is most distant from the other paths.}
\centering\footnotesize\setlength{\tabcolsep}{4.5pt}
\begin{tabular*}{\linewidth}{@{\extracolsep{\fill}}lrrrr@{}}\toprule
Objective & Calls & $W_{\mathrm{pair}}$ (m) & Rank 6 (\%) & $U$ available\\\midrule
FM & 1 & 0.314 & 96.0 & No\\
FM & 4 & 1.457 & 47.0 & Yes\\
MeanFlow & 1 & 0.926 & 77.5 & No\\
MeanFlow & 4 & 2.489 & 32.5 & Secants\\\bottomrule
\end{tabular*}\label{tab:spread}
\end{table}

\subsection{Sensitivity to optimization time}
At 3,456 updates $\Delta W_{\mathrm{pair}}$ remained positive in every fit but fell to 0.310~m [0.283, 0.337] in development and 0.295~m [0.257, 0.334] in the historical cohort. The development change since 1,728 updates was $-0.110$~m [$-0.124$, $-0.096$]. One-step MeanFlow spread increased to 1.174~m while four-call spread reached 2.598~m. The corresponding FM values were 0.308 and 1.423~m. The opposing directions of ADE and energy score persisted for both objectives. The contrast thus depends on the training budget.

One possible explanation is explicit sensitivity to interval length. We tested this by forcing $r=\lambda$ at inference in the interval network while retaining each update length. On a paired 704-scene development subset at 1,728 updates, the normal and forced settings gave $\Delta W_{\mathrm{pair}}$ of 0.440 and 0.444~m. The difference was $-0.004$~m [$-0.012$, 0.004], although individual one-call plans moved by 0.127~m on average. Most of the aggregate contrast survived this change of input.

For a complementary check, pool the five plans and the demonstration. Rank each path by distance to the mean of the other five. Under conditional exchangeability the demonstration has probability $1/6$ of being farthest, splitting ties uniformly. Even the lowest observed rate in Table~\ref{tab:spread} was 32.5\% [30.3, 34.6]. Bias, insufficient spread and a difference between planner and driver information can all violate exchangeability.

\begin{figure*}[t]
\includegraphics[width=\linewidth]{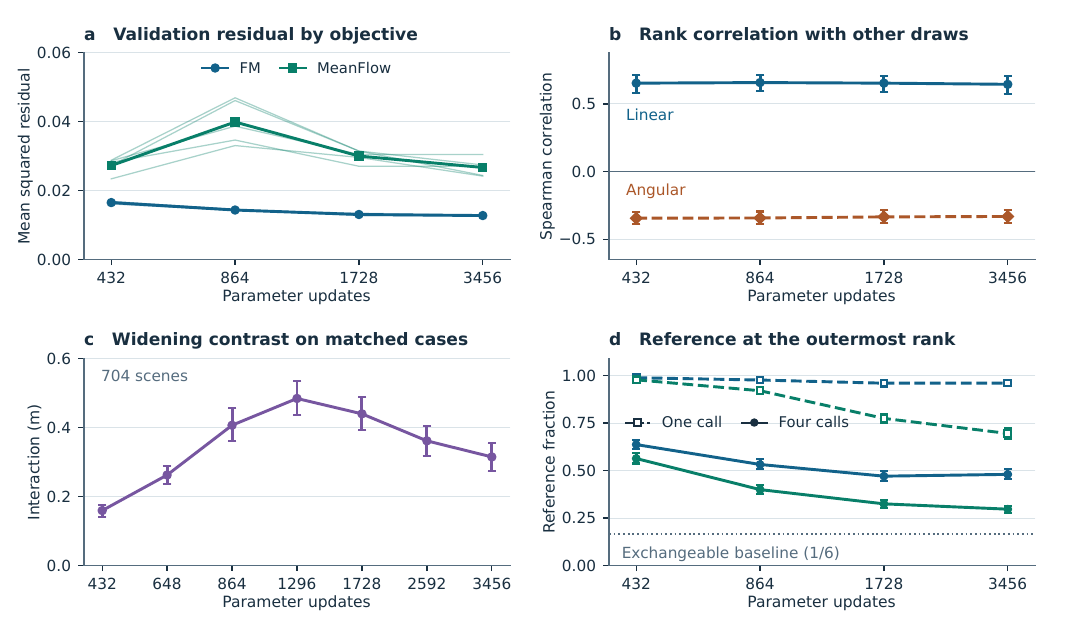}
\caption{Training diagnostics. The validation objectives in (a) have different targets. In (b) the same plans support two different associations with peer variance. The additional budgets in (c) use a fixed development subset. In (d) each curve gives the frequency with which the logged path lies farthest from the mean of the five other paths. Pointwise intervals condition on the five fitted pairs.}
\end{figure*}
\subsection{Training size, learning rates and compute}
At 432, 864, 1,728 and 3,456 updates the mean validation losses for FM were 0.0165, 0.0144, 0.0131 and 0.0128. The corresponding MeanFlow training-objective values on validation data were 0.0273, 0.0399, 0.0300 and 0.0267. The MeanFlow sequence is nonmonotone. At 3,456 updates the association of FM4 field variation with peer variance still changed sign across coordinates. The development correlations were 0.645 and $-0.332$ in the two charts. Only 29.7\% of references were farthest for four-call MeanFlow, compared with 69.5\% for its single-call version. Both exceed the 16.7\% benchmark.

With a fixed 352-scene development subset, a single seed and 432 updates, increasing the number of training sources from 27 to 54 to 108 gave $\Delta W_{\mathrm{pair}}$ of 0.076, 0.121 and 0.129~m. Halving all three learning rates at 108 sources reduced the contrast to 0.046~m. The size of the contrast thus depends on data reuse and learning rate. At 3,456 updates, on 704 development cases, forcing diagonal queries changed the contrast from 0.315 to 0.322~m.

MeanFlow evaluates a directional derivative during training. We therefore compare both equal update counts and approximately matched training times on shared A100 devices.

On the same 704 cases, we paired 864, 1,728 and 3,456 FM updates with 648, 1,296 and 2,592 interval updates. This yielded contrasts of 0.165, 0.448 and 0.401~m, compared with 0.407, 0.440 and 0.315~m at equal update counts. Fewer interval updates can increase or decrease the contrast. The logged training times depend on contention and the three-quarter ratio only approximates a common cost.

\subsection{Transferring the estimator across generators}\label{app:transfer}

The preceding experiments show that the training objective and solver budget influence the distribution of generated trajectories. We next examine whether the relationship between local sensitivity and margin variation persists across these different generators.

\judfig{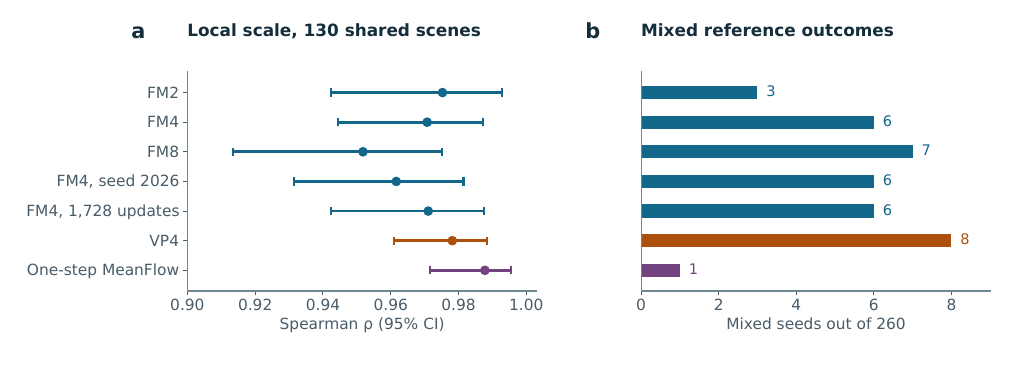}{\textbf{Which evidence transfers across generators?} We use the same two seeds and perturbations in 130 eligible scenes from 44 sources. Left, association of gradient-based margin standard deviation with empirical standard deviation over 128 perturbations, with 5,000 paired recording bootstrap replicates. Right, the number of seeds yielding both CV outcomes. The default weights use training seed 3402 and 432 updates. Numbers after model names denote network evaluations per solve.}

We evaluated seven matched configurations on three scenes per recording. Only 130 of 132 scenes had actors. For the expanded stress test, a separate 64-draw search identified 145 scenes in 37 recordings for one-step MeanFlow and 831 scenes in 44 recordings for VP4. Of 290 and 1,662 signed anchors, 225 and 1,596 yielded mixed outcomes, respectively. Figure~\ref{j:6} compares common scenes across configurations. Table~\ref{tab:probability} compares estimators within each model's selected boundary cases.

\begin{table}[ht]
\caption{Paired Brier loss difference (RMS8 minus full VJP). Positive values favor the derivative. The post hoc comparisons use the same anchors within each row.}\label{tab:rms}
\centering\footnotesize\setlength{\tabcolsep}{2.5pt}
\renewcommand{\arraystretch}{1.10}
\begin{tabular*}{\linewidth}{@{\extracolsep{\fill}}lrr@{}}\toprule
Generator & Difference & Recording interval\\\midrule
FM4 & $-0.00068$ & $[-0.00165,0.00020]$\\
VP4 & $0.00011$ & $[-0.00057,0.00071]$\\
MeanFlow & $0.00212$ & $[0.00089,0.00328]$\\
FM4, fixed norm & $0.00012$ & $[-0.00067,0.00088]$\\
\bottomrule\end{tabular*}
\end{table}

RMS8 and the uncalibrated full VJP gave similar loss on the FM4 and VP4 panels. MeanFlow favored the full VJP (Table~\ref{tab:rms}). In the fixed-norm FM4 experiment, losses were 0.21659 for MC8, 0.19429 for RMS8, 0.19417 for the full VJP and 0.19302 for the paired correction. The RMS and shrinkage comparisons on VP4 and MeanFlow apply the same formulas after model-specific anchor selection.

\subsection{Truncating the reverse pass}\label{app:truncated-vjp}

We compare the number of differentiated updates on the 150 historical anchors in Appendix~\ref{app:matched-margins}. Table~\ref{tab:jac-cost} measures cost after conditioning. Figure~\ref{j:7} measures the full pipeline and the effect of batching.

\begin{table}[t]
\caption{Estimating local CV overlap. All VJP scales in this cost comparison are fitted on development recordings. Errors use all 150 seeds. Times are medians over nine FP32 batches of 16 on a shared A100, excluding encoding and seed search. Memory is peak allocated GPU memory.}
\label{tab:jac-cost}
\centering\footnotesize\setlength{\tabcolsep}{3pt}
\begin{tabular}{@{}lrrr@{}}
\toprule
Estimator & Brier & ms/batch & MiB \\
\midrule
Full VJP & 0.1957 & 113 & 542 \\
Two-step truncated VJP & 0.1970 & 92 & 327 \\
One-step truncated VJP & 0.1989 & 82 & 217 \\
\midrule
2 perturbations & 0.2459 & 64 & 162 \\
4 perturbations & 0.2290 & 83 & 242 \\
8 perturbations & 0.2134 & 135 & 403 \\
\bottomrule
\end{tabular}
\end{table}

We replace the early update Jacobians by identities and retain the full forward pass. We independently fit a multiplier of the predicted standard deviation for each backward depth by development cross-entropy. The multipliers are 0.9971, 0.5455 and 0.3707 for four, two and one differentiated steps. The calibrated full VJP gives 0.195747 against 0.195750 for the primary unscaled estimate. A separate stream gives independent perturbations for each anchor, with the first $k$ used for $k=2,4,8$. For $b$ observed violations the estimate is $(b+0.5)/(k+1)$. The reference perturbations are independent.

On a shared A100 we use FP32 and randomize method order per batch, with one warm-up per method on the first batch and CUDA synchronization before and after each measurement. Timing includes trajectory generation, geometry and return of scores or norms to the CPU. Encoding, random bank construction, bisection and subsequent offline calibration are excluded. We reset the peak allocation counter before each method. Of 150 anchors, 144 fill nine batches of 16. The last six enter the accuracy calculation only. The 95th percentile batch times for the full VJP, two-step truncated VJP and one-step truncated VJP are 120, 96 and 84~ms, respectively, versus 67, 87 and 138~ms for two, four and eight perturbations. Hardware contention and the small number of batches limit extrapolation to a vehicle.

For the depth comparison we optimize $\log c_h$ on $[-6,4]$ using development log loss, clipping probabilities to $[10^{-6},1-10^{-6}]$ and flooring gradient norms at $10^{-10}$. The uncalibrated probability comparison uses $c_K=1$.

The calibrated two-step truncated VJP saves 21~ms per batch (Table~\ref{tab:jac-cost}). Its Brier increase is 0.00122 [$-0.00002$, 0.00297]. Keeping only the last update increases loss by 0.00313 [0.00044, 0.00639]. Eight independent perturbations cost more than the full VJP here and increase Brier loss by 0.0177 [0.0110, 0.0246].

\subsection{Batch size, numerical precision and latency}\label{app:batch-timing}

The preceding benchmark measures the cost of differentiation after scene conditioning. We now evaluate the full estimation pipeline, including scene encoding, trajectory generation, decoding and geometric evaluation, across different batch sizes and numerical precisions. The two timing studies use separate measurement protocols, and comparisons are paired within each study.

\judfig{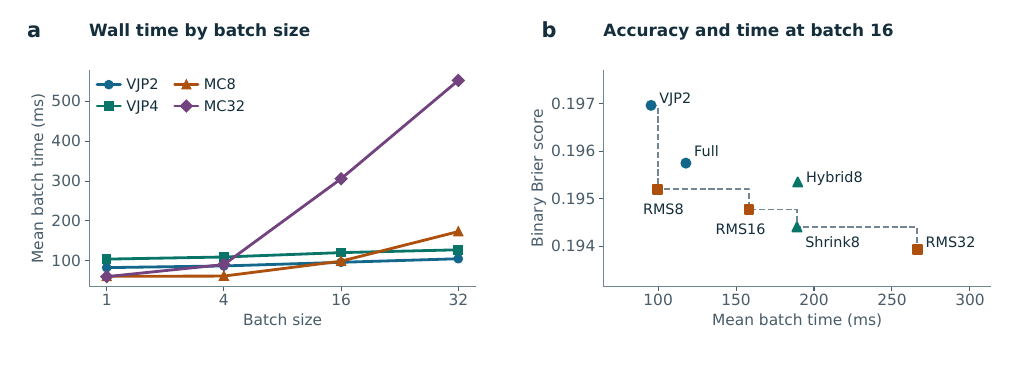}{\textbf{Batching changes the ordering.} Left, mean FP32 wall time with encoding on an A100 across batch sizes. Right, accuracy and runtime for a second FP32 experiment at batch 16. VJP2 denotes the two-step truncated VJP and VJP4 the full VJP. MC8 in (a) uses Jeffreys smoothing. Hybrid8 and Shrink8 in (b) denote paired correction without and with shrinkage, respectively. The dashed line joins nondominated point estimates. The vertical range magnifies the competing estimators and excludes the unsmoothed eight-draw count (0.2222). Estimates use the historical 150-anchor panel and each panel uses its own timing pass.}

The main cost sweep uses 150 historical anchors from 26 recordings and separate development scales from 302 anchors in 53 recordings. We evaluate the reference perturbations in FP32 across precision settings. We measure synchronized wall time from resident collated inputs and also time a separate cached scope. A single A100-SXM4-40GB processes methods in randomized order after warm-up. We exclude I/O, initialization and seed search. At batch 16 we use nine full batches for latency, retaining the final six anchors for accuracy. Other batch sizes use eight full batches for timing. The encoder stays FP32, with decoder autocast for the lower precision comparisons. Under BF16 the full VJP scored 0.2106 and 16 draws scored 0.2086. The historical FP32 score for eight draws in this sweep uses $(k_{\rm hit}+0.5)/9$. The validation panel uses $k_{\rm hit}/8$.

At batch 16 in FP32, a calibrated two-step truncated VJP took 96.2\,ms per batch, close to 99.0\,ms for eight independent draws with Jeffreys smoothing. Brier loss was 0.1970 versus 0.2149. Antithetic sampling scored 0.1997 and four paired finite differences scored 0.1991. Both paired intervals against the two-step truncated VJP include zero. At batch one, 32 samples took 60.3\,ms versus 82.9\,ms for the two-step truncated VJP. With BF16 decoding the nominal sign differed from FP32 on 31 of 150 anchors.

A second timing experiment uses paired Gaussian directions to compare the continuous control with counting, full differentiation and the paired correction. At batch 16 RMS8 took 99.75\,ms per batch with loss 0.19520 and the uncalibrated full VJP took 117.85\,ms with loss 0.19575. Shrinking the eight-draw correction gave 0.19440 at 189.08\,ms. Timings and accuracy are paired within each experiment. At batch one in this second experiment, 150 timed anchors gave 60.30\,ms for RMS8 and 105.89\,ms for the full VJP.

\subsection{Early exit in sequential selection}\label{app:early-exit}

We applied the switching-cost certificate in an exploratory offline timing comparison on 132 natural scenes, three per recording. All five candidates used the original FM4 context and matched noise bank. On an A100 with FP32 and one scene per call, we measured two randomized passes after two warm-ups per implementation. Timing includes the encoder, decoding, any required margin computation, differentiation, host transfers and selection. It excludes input loading, initial seed generation and simulation. Among 132 scenes, two had no actors and 97 passed the focal probability test. The selected trajectory matched the sequential reference exactly in position. Generating all five together preserved the index but introduced a maximum positional discrepancy of 0.152\,mm.

Early exit reduced mean sequential selection time by 36.07\%, from 206.89\,ms to 132.27\,ms. Generating all five candidates in parallel took 110.20\,ms. Relative to sequential and parallel evaluation, the paired differences were $-74.62$ [$-82.08$,$-66.98$] and $+22.07$ [$+14.68$,$+29.64$]\,ms, respectively, using 10,000 recording resamples and two Bonferroni-adjusted 97.5\% intervals. The gated median of 108.56\,ms conceals a 95th percentile of 209.21\,ms, compared with 117.55\,ms in parallel. Skipping saved only 2.98\,ms relative to parallel generation on average in the 99 eligible scenes, while expansion cost 97.22\,ms more on the other 33. The parallel Fixed scale selector took 60.34\,ms and chose a different index on two scenes.

Early exit reduces the average number of evaluated candidates from five to two while preserving every selection. Its computational benefit is largest under sequential evaluation, where unnecessary candidate generation can be avoided. Appendix~\ref{app:intervene} evaluates exact early exit under feedback.

%% file: sections/appendices/F.tex
\section{Decision semantics and persistent failures}\label{sup:F}\label{app:behavior}

The meaning of a gap depends on the traffic participants, timing and behavioral criterion~\citep{gapaccept}. A planner can accept the same gap in several geometrically distinct ways. Conversely, grouping plans by endpoint can conceal a difference in arrival order.

Which differences between plans change an interaction? We first compare the labels induced by the same five trajectories. We then measure how much variation in overlap remains within each label and examine cases where every draw produces the same failure.

\subsection{Maneuver and interaction decisions}
Appendix~\ref{app:total-variance} separates variation within and across decisions. If the ball of radius $b>0$ about the mean lies within one decision class, the probability of leaving it is at most $\E\|P-\E P\|^2/b^2$ by Markov's inequality. A boundary through the mean removes this guarantee.

The five partitions defined in Appendix~\ref{protocol:labels} distinguish endpoint, kinematics, route adherence, interaction order and timing. In Pittsburgh the five paths agree on turning left. Three enter the conflict square and two pass outside it (Fig.~\ref{f06}). All five clear the recorded actor.

\begin{figure*}[t]
\fig{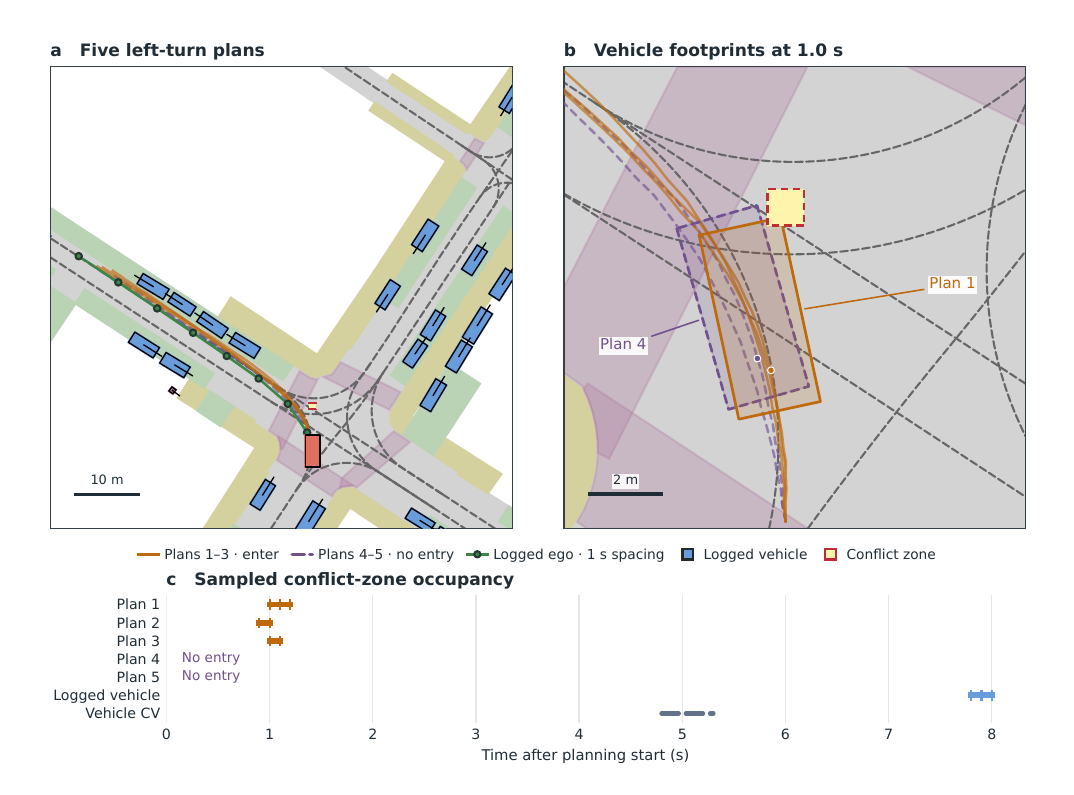}{One turn, different crossing decisions in Pittsburgh. (a) All five plans turn left. The orange paths enter the square. The dashed purple paths miss it. The green trace is the logged ego motion. (b) The footprints of plans 1 and 4 at 1.0~s. (c) Sampled occupancy intervals. The constant-velocity (CV) forecast predicts an earlier arrival than the log. Both imply the same order here. None of the five plans overlaps a logged actor. The selected case illustrates a decision split without a change in the safety outcome.}
\end{figure*}

\paragraph{Sensitivity to traffic motion.}
Of 1,024 projected crossings in the combined archive, only 601 had observed occupancy by the selected track. Among the 319 historical crossing scenes 289 tracks were continuously observed through the validation window, but only 167 were seen in the square over the forecast. Of the resulting 835 comparisons, 789 involved no ego entry. Overall agreement would be dominated by this class. At 5~Hz, 99.5\% of historical crossing labels agreed with the 10~Hz rule. Reducing extrapolated speeds by 20\% left only 80.3\% unchanged. A numerically repeatable rule can be sensitive to assumptions about traffic.

\subsection{How much outcome variation survives grouping?}
If a decision label captures the safety-relevant differences between plans, trajectories assigned to the same label should also exhibit similar overlap outcomes. We assess this relationship by measuring the variation that remains within each decision class.

We measure logged overlap against time-aligned logged actors using oriented boxes. The forecast is evaluated directly, without tracking or actor response. This screen considers vehicles, pedestrians and bicycles. It assigns no responsibility. For the five outcomes $Y_{cj}$ in scene $c$, let $\bar Y_c$ and $\bar Y_{cd}$ be the scene and scene--class means. For nonzero total within-scene variation, define
\begin{equation}
 R_D=\frac{\sum_{cj}(Y_{cj}-\bar Y_{c,D_{cj}})^2}
 {\sum_{cj}(Y_{cj}-\bar Y_c)^2}.
\end{equation}

More classes can lower $R_D$ mechanically. Under a uniform permutation of a scene's labels that preserves their counts, a scene with $m$ draws and $k$ classes retains in expectation $(m-k)/(m-1)$ of its centered sum of squares. Each class mean is the mean of a sample without replacement. Summing the finite-population variances of those means, weighted by class size, gives the complementary fraction $(k-1)/(m-1)$.

\begin{figure}[t]
\fig{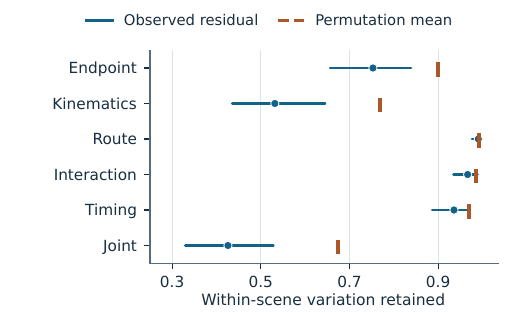}{Residual variation in logged overlap for 965 eligible historical scenes, including 137 with mixed outcomes. Whiskers show 95\% recording intervals. Orange ticks give exact within-scene label permutation expectations. Joint uses endpoint, kinematic, route and refined interaction labels.}
\end{figure}

Of 1,728 historical scenes, 319 qualified for the crossing rule and 646 for the lead rule. The remaining 763 were unassigned. Among eligible scenes, 50 changed interaction class across five draws and 70 changed its refinement. The interaction classes left 96.7\% of within-scene outcome variation, against 98.4\% under permutation (Fig.~\ref{f07}). Timing reduced the fraction to 93.6\%. Kinematics alone left 53.2\% against 76.9\% under permutation. The joint partition retained 42.6\% [33.0, 52.8]. These are in-sample partitions. Even an outcome-informed lookup leaves substantial variation, and constant failures contribute zero to both sums.

On 41 historical scenes with different interaction classes among the four peers, versus 924 with agreement, adding $U$ changed discrimination by 0.012 [$-0.009$, 0.039]. At 1,728 updates the change was 0.001 [$-0.017$, 0.021], while the rank gain for peer variance remained 0.048 [0.031, 0.071]. The signal for dispersion is more reproducible than the evidence for these interaction choices.

\paragraph{More samples and more detailed labels.}
In a separate archive of 100 FM4 trajectories per scene for 53 development recordings, 30 scenes qualified for an interaction. Counting the first five draws identified four mixed scenes. At 100 draws ten had mixed outcomes, but only three of the 30 changed interaction order or lead response. At 100 draws, kinematic grouping left 51.0\% of within-scene squared variation, interaction grouping 99.6\% and the joint label 49.1\%. The additional draws revealed six scenes with disagreements that the first five plans missed. The large residual variation shows that trajectories sharing the same interaction label can still differ substantially in their overlap outcomes.

\subsection{Predicting variation from one trace}\label{app:independent}

We return to the original FM4 configuration to match the feedback experiment. We replay the first listed training seed (3402) at 432 updates on all 5,120 scenes. We match input hashes, checkpoint, solver and noise. All 25,600 archived plans agreed exactly with the replay. We retained every velocity, intermediate action and mean action-token representation before the final decoder layer at each query.

We progressively enrich the predictor inputs to determine which information available during generation improves prediction beyond the decoded plan and observed traffic.

\begin{table}[ht]
\protocolcaption{tab:predictor-inputs}{Predictor inputs for fixed plans.}
\centering\footnotesize
\renewcommand{\arraystretch}{1.08}
\begin{tabular*}{\linewidth}{@{}p{0.14\linewidth}@{\extracolsep{\fill}}p{0.79\linewidth}@{}}
\toprule
ID & Information source\\\midrule
B0 & Development-set constant\\
B1 & Field ratio $U$\\
B2 & Summary statistics of the generation trace\\
B3 & Complete velocity observations\\
B4 & Intermediate generation states\\
B5 & Hidden representations\\
B6 & Decoded trajectory features\\
B7 & Scene and actor features\\
B8 & Physical trajectory and scene baseline\\\midrule
B9 & B8 + B1\\
B10 & B8 + B2\\
B11 & B8 + B3\\
B12 & B8 + B5\\
B13 & B8 + independent sampling statistics\\
\bottomrule
\end{tabular*}
\end{table}

For B1--B13 in Table~\ref{tab:predictor-inputs}, we fit ridge regression to log-transformed continuous targets and logistic regression to binary targets. The first trace predicts variance and behavioral disagreement across the four peers. B13 uses five \emph{additional} draws from a disjoint noise stream. We score the focal plan for motion error and overlap.

\paragraph{Keys and input information.}
The record key includes recording, scene, timestamp, checkpoint digest, solver, draw and latent digest. A batch index locates the numerical arrays. The five original paths were matched to their archives independently of the secondary five used as inputs to the higher-cost comparator. The full focal trace has four queries, each with seven windows of 20 poses and four coordinates. With $g_i$ denoting the field at query $i$, B1 uses the field ratio $U=\sum_i\|g_{i+1}-g_i\|/\max(10^{-12},\sum_i\|g_i\|)$. At four calls, $\mathrm{accel}=4U$ when the denominator floor is inactive. Channel rescaling can change $U$. Unequal step sizes can change the ratio computed from state increments, and one call provides no velocity difference.

The B0 binary ranking ties all pairs and its rank correlation is undefined. B2 contains angular and increment ratios, numerator and denominator, directional and magnitude changes, total turning, chord-to-path ratio, a local difference proxy, changes in clean estimates, four channel and seven block ratios, and the three consecutive difference norms. The local proxy is the largest adjacent difference norm divided by eight. It estimates the size of a local Euler versus trapezoidal correction. B2 contains an effective copy of B1 under equal Euler steps.

B3 contains all 2,240 field entries, B4 the 1,680 states after the first three updates and B5 the 1,024 entries formed by averaging the pre-output representations over tokens at each call. B6 includes positions and circular headings, length, peak speed, minimum acceleration, mean absolute jerk and a curvature proxy with a speed floor of 0.5~m/s. B7 uses longitudinal speed, actor counts, nearest distance, a route sampling count and the four nearest actor states with zero padding. B8 concatenates B6 and B7 with first predicted contact time, minimum axis margins over three and eight seconds, and time of the eight-second minimum under the CV forecast. Missing contact is assigned 9~s. B13 augments B8 with independent planar, endpoint, longitudinal, lateral, pair-distance, heading and speed dispersion summaries. It adds 20 field evaluations per scene. Recording intermediate arrays and computing features incur memory and arithmetic costs even when the solver makes no additional calls.

\paragraph{Predictor fit and evaluation.}
The first candidate in each development scene supplies the training example. Only the interaction tasks require eligibility. Four independent peer paths determine whether any two of their labels differ and whether any peer overlaps a logged actor. Only draw zero is scored for these scene tasks. For within-scene ranking we reapply the frozen focal-overlap predictor to all draws. Continuous responses use $\log(1+y)$ and ridge regression with penalty 100. The logistic inverse regularization parameter is 0.01. Scaling uses development means and standard deviations, with transformed values clipped at magnitude 12. We also retain 24-component development principal projections and fixed random projections. The boosting control uses 65 iterations with at most 12 leaves, minimum leaf count 40 and rate 0.08. The neural control has 32 hidden units, 60 epochs at most, batch size 128 and penalty 0.3.

\begin{figure}[t]
\fig{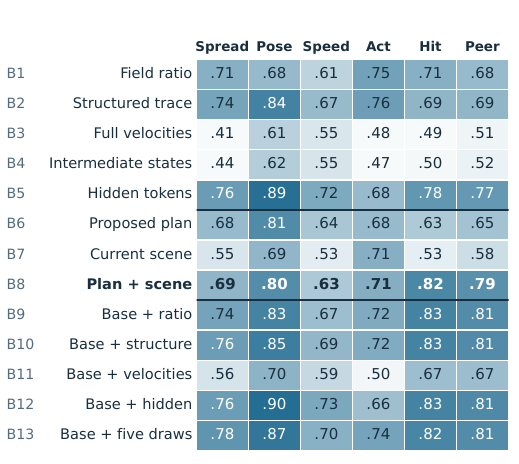}{Information available in one FM4 solve. The first column gives rank correlation with peer variance. Others give AUROC for endpoint, speed-class and interaction disagreement among four peers, focal overlap and any peer overlap. Historical cohort, 1,728 scenes, with 965 eligible for interaction. Darker cells indicate larger values. B8 includes current-actor extrapolation along the plan. Only B13 requires five additional solves.}
\end{figure}

Adding $U$ to the trajectory and environment baseline increased the rank correlation with peer variance from 0.690 to 0.741, a difference of 0.051 [0.034, 0.075] (Fig.~\ref{f05}). Adding the pooled hidden representations reached 0.760. The independent five-draw summary reached 0.782. The raw velocity array yielded lower predictive accuracy under the same linear readout. A linear function of velocities cannot in general compute norms of differences, much less a ratio. The linear predictor can access the field ratio $U$ directly when it is supplied as a feature.

A five-fit nuPlan comparison used gradient-boosted trees with three motion features as the baseline. Adding the field ratio $U$ increased the mean historical rank correlation with independent four-plan variance from 0.686 to 0.746. Table~\ref{tab:score-contrasts} evaluates the richer input set across checkpoints.

On focal overlap, B8 to B9 changed Brier loss from 0.0829 to 0.0806 and negative log likelihood from 0.2824 to 0.2751. Recall at false-positive rate at most 5\% changed from 0.339 to 0.344. At 80\% coverage, retaining low predicted risk reduced the observed overlap fraction from 0.0543 to 0.0514. The neural AUROC changed from 0.817 to 0.819. Adding 24 projected initial-noise coordinates, 24 random features, shuffled structural features or a second copy of plan geometry to the linear B8 model gave 0.806, 0.813, 0.814 and 0.819, respectively. The initial noise norm alone scored 0.510.

\begin{table*}[t]\centering\footnotesize
\caption{Changes after adding the field ratio $U$ to a fixed linear readout specification. Each fit uses its own development targets and historical predictions. Entries are paired differences [pointwise 95\% recording intervals]. The first metric is a rank correlation, the next two are AUROCs and the last is mean mixed-scene concordance. The mixed set changes with the planner.}
\setlength{\tabcolsep}{2.05pt}
\begin{tabular}{rrcccc}\toprule
Seed & Updates & Peer variance & Interaction disagreement & Focal overlap & Mixed scenes\\\midrule
3402 & 432 & +0.0509 [+0.0337, +0.0754] & +0.0121 [-0.0092, +0.0392] & +0.0121 [+0.0052, +0.0191] & -0.0118 [-0.0376, +0.0126]\\
2026 & 432 & +0.0510 [+0.0355, +0.0712] & +0.0108 [-0.0057, +0.0335] & +0.0099 [+0.0022, +0.0180] & -0.0043 [-0.0295, +0.0204]\\
3402 & 864 & +0.0526 [+0.0341, +0.0779] & -0.0002 [-0.0130, +0.0148] & +0.0164 [+0.0094, +0.0249] & -0.0096 [-0.0411, +0.0199]\\
3402 & 1,728 & +0.0479 [+0.0305, +0.0707] & +0.0005 [-0.0165, +0.0205] & +0.0162 [+0.0078, +0.0264] & +0.0082 [-0.0243, +0.0394]\\
3402 & 3,456 & +0.0507 [+0.0315, +0.0761] & +0.0130 [-0.0053, +0.0395] & +0.0167 [+0.0069, +0.0278] & +0.0330 [-0.0003, +0.0676]\\
\bottomrule\end{tabular}\label{tab:score-contrasts}
\end{table*}
We resample whole recordings for the pointwise intervals on paired differences. In particular, intervals on generalization metrics condition on a trained predictor and are not simultaneous across the many probes. Repeated training-subset fits and alternative capacities measure sensitivity. Lack of a detectable gain does not imply equivalence. The data-processing inequality bounds what a summary could reveal to an unrestricted observer. A feasible regression function can still perform better on a summary than on its inputs.

\subsection{Simultaneous sensitivity analysis}
We treated the 20 contrasts in Table~\ref{tab:score-contrasts} as a single exploratory family after the initial examination. For each contrast, estimate its scale by the standard deviation across 10,000 common bootstrap replicates. In each replicate take the largest absolute centered deviation divided by its scale across the 20 entries. The 95th percentile of these maxima was 3.027 for recording resampling. We use that multiple of each estimated scale for a symmetric simultaneous band. The five peer-variance and four of five focal-overlap bands excluded zero. None of the interaction or within-scene bands did. Grouping by 14 vehicle identifiers in place of 27 recordings gave the same counts. The simultaneous bands cover these 20 exploratory contrasts conditional on the fitted models.

Across the 158 scenes with mixed outcomes at both 432 and 3,456 updates, the change in the within-scene increment was 0.0469 [0.0060, 0.0868]. Requiring the same two noise draws to retain the same positive and negative roles left 574 pairs in 153 scenes and a change of 0.0354 [$-0.0167$, 0.0848]. These restrictions condition on outcomes. They assess sensitivity to which comparisons remain possible.

\subsection{Ranking scenes and selecting plans}
A risk score can distinguish difficult scenes from easy ones while assigning similar scores to competing plans within the same scene. Since trajectory selection requires the latter distinction, we evaluate both scene-level discrimination and within-scene ranking.

In 1,728 historical scenes, 189 first proposals overlapped a logged actor. Adding the field ratio $U$ to the plan and environment increased the area under the receiver operating characteristic curve (AUROC) of the linear model from 0.820 to 0.832. The paired gain was 0.012 [0.005, 0.019]. Average precision rose from 0.401 to 0.438. The baseline reached 0.849 with boosted trees. The corresponding gain fell to 0.001 [$-0.010$, 0.012]. Changing the readout changed how much information was accessible from motion alone.

Within a scene, the planner chooses among candidates. For a score $s$, let $A_c$ be the fraction of overlapping versus clear pairs in scene $c$ for which the overlapping plan receives the higher score, counting ties as one half. We average $A_c$ equally over scenes with both outcomes. We do not refit the scene predictor. Of the historical scenes, 1,433 always cleared the other actors, 98 always overlapped and 197 had mixed outcomes.

The field ratio $U$ ordered mixed pairs at 0.617 [0.557, 0.671]. Yet augmenting the linear physical baseline changed within-scene concordance from 0.754 to 0.742, a difference of $-0.012$ [$-0.038$, 0.013] (Fig.~\ref{f08}). At 1,728 training updates the difference was 0.008 [$-0.024$, 0.039]. At 3,456 updates it reached 0.0330 [$-0.0003$, 0.0676] in 235 mixed scenes. Each checkpoint changes which scenes are mixed. Pooled AUROC assigns little weight to candidates from the same scene. Among all positive--negative pairs only 974, or 0.014\%, came from a common scene. A predictor that assigns every plan in a scene the same score can rank scenes well and tie every such pair.

\begin{figure*}[t]
\fig{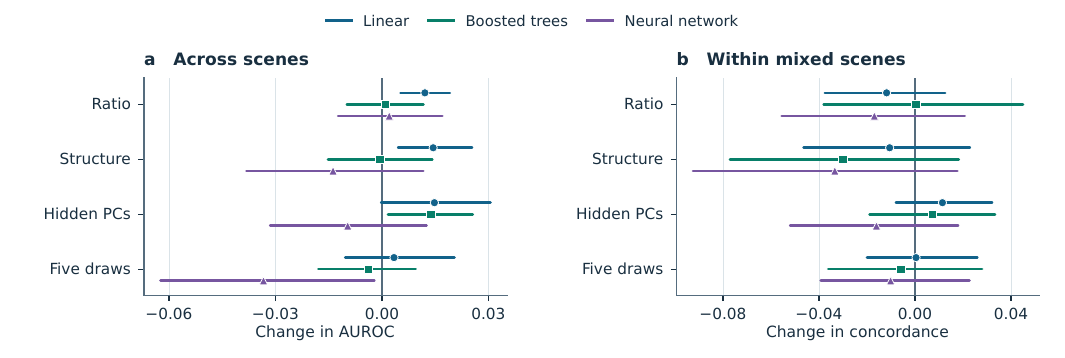}{Value of adding one information source to the plan and current context, conditional on a fitted readout. (a) First-draw logged overlap on 1,728 historical scenes. (b) Within-scene discrimination in the 197 mixed scenes. Hidden PCs are 24 principal components fitted on development data. Whiskers give pointwise 95\% intervals from resampling recordings. Negative values favor the baseline.}
\end{figure*}

The difference between pooled AUROC and within-scene concordance highlights the importance of evaluating uncertainty at the level where the planning decision is made.

\subsection{Predicting overlap with recorded actors}

We define the prediction target as overlap with a logged actor over eight seconds. The predictors use only the proposed plan, the current scene or model observations. In the initial 214 eligible scenes there are 20 logged overlaps. A standardized logistic regression ($C=0.1$) trained on 207 eligible development scenes uses signed margin, projected time to collision (TTC), log-transformed independent-bank margin variance and \textit{accel}. Adding the margin gradient norm and local violation probability improves AUROC by 0.0088 [0.0003, 0.0196]. We retain the same models on 1,500 additional eligible scenes with 169 overlaps from the same 27 recordings. Here AUROC rises from 0.8452 to 0.8497.

The richer follow-up fits on 3,326 valid scenes from the 53 development recordings. Its physical controls include positions, headings, speed, acceleration, jerk, curvature, local scene features, CV interaction features and TTC. We add \textit{accel}, then jointly add $\log(1+\|\nabla_e m\|)$ and the local violation probability. Logistic regression uses standardized features clipped to $\pm12$ and $C=0.01$. Histogram boosting uses 65 rounds, learning rate 0.08, at most 12 leaves and at least 40 observations per leaf. On the 1,500 scenes the AUROC increments are 0.0083 [$-0.0019$, 0.0194] and 0.0086 [$-0.0029$, 0.0201]. This follow-up changes both training size and features.

The transfer set comprises 576 complete archival scenes from 24 recordings disjoint from development and the historical panels. Four lack a usable current margin. On the remaining 572, the negative nominal gap alone scores AUROC 0.8232 versus 0.7995 for the local violation probability. For the linear model, adding the two derivative features changes AP from 0.443 to 0.489 and AURC from 0.0265 to 0.0255. For boosting the respective changes are 0.489 to 0.471 and 0.0224 to 0.0230. All paired intervals for these changes include zero. These are archival comparisons, with no prospective evaluation.

\subsection{Persistent errors under a fixed stability rule}\label{app:persistent-errors}
We now return to the central question of whether a stable generation process implies a reliable driving decision. We identify scenes that exhibit low velocity variation, low positional variance and consistent decisions across repeated draws, and examine how often all generated plans overlap a recorded actor.

We determine the lower quartiles of the median field ratio $U$ and planar sample variance across all development scenes. Among interaction-eligible scenes we require both quantities below their cutoffs and agreement across the five draws on every label $D_1$ through $D_5$. The classification uses no overlap outcome. Transferring the cutoffs to historical scenes identified 318 of 965 eligible scenes. Six of these 318 had five overlaps, versus 62 of 647 other eligible scenes. The difference was $-7.7$ percentage points [$-12.0$, $-3.4$]. Persistent overlap occurs less frequently in the stable group, yet the six persistent cases show that agreement across generation traces and decisions can coexist with repeated violations of the recorded overlap criterion.

Of the 318 stable scenes, 310 started below 0.5~m/s in absolute longitudinal speed. We therefore examine the comparison within the low-speed group.

\paragraph{Speed, responsibility and repeatability.}
Within the low-speed stratum, six of 310 stable scenes and 28 of 283 other scenes had five overlaps. Above the threshold, the corresponding counts were zero of eight and 34 of 364. Removing the 41 first-plan rear-approach cases from the historical sample left a linear AUROC increment of 0.011 [0.005, 0.018]. This retrospective restriction uses outcome information and is unsuitable for choosing a plan online.

The stable membership rule was frozen on the first five plans. Independent polygon checks on five additional draws per eligible scene gave six of 318 and 61 of 647 persistent overlaps. The second set retains the original class labels and uses fresh noise under the same fitted network.

All six persistent cases in the historical stable group overlapped the same respective track on all five original draws. In three cases the first intersecting vehicle was behind the ego vehicle and approximately aligned with it on all draws. In the other three, the logged ego trajectory also intersected an annotation. All six also overlapped on each of five additional draws. Among the 62 other persistent cases, 47 did so.

\paragraph{What can be inferred from a stable margin?}
A small gradient can accompany a poor plan. Among 414 additional historical proposals whose gradient norm is at or below the development lower quartile, 13 overlap a logged actor. Only four of these 13 have local violation probability at least one half. The local violation probability conditions on extrapolated motion, whereas the overlap label follows the recorded actor. An error in the actor forecast can shift the boundary itself.

\subsection{External evidence from non-reactive tracking}\label{app:risk}

We next examine whether persistent failures under apparently stable generation also occur in other driving models and evaluation environments.

We independently reconstructed five historical NAVSIM panels from ReWorld, DriveLaW and SimWAM~\citep{xia2026reworld,xia2025drivelaw,zhao2026simwam}. They share 2,000 scenes from 29 recordings. Each has five proposals per scene. The historical screen uses within-panel lower quartiles for field variation and dispersion, plus unanimity on a maneuver and proximity label. Its composite outcome is loss of any collision, drivable-area or time-to-collision compliance. These operational definitions differ from the nuPlan screen.

In ReWorld with scene-specific noise, 14 of 187 stable scenes and 96 of 1,813 others failed the composite check on all draws. The difference was 2.19 percentage points [$-2.04$, 6.57]. Only three stable scenes consistently lost collision compliance, all from one recording. All five panel intervals for composite risk differences crossed zero (Fig.~\ref{f09}). The Jaccard overlap between stable sets under distinct and shared noise was 0.304 for ReWorld and 0.075 for SimWAM.

\begin{figure*}[t]
\fig{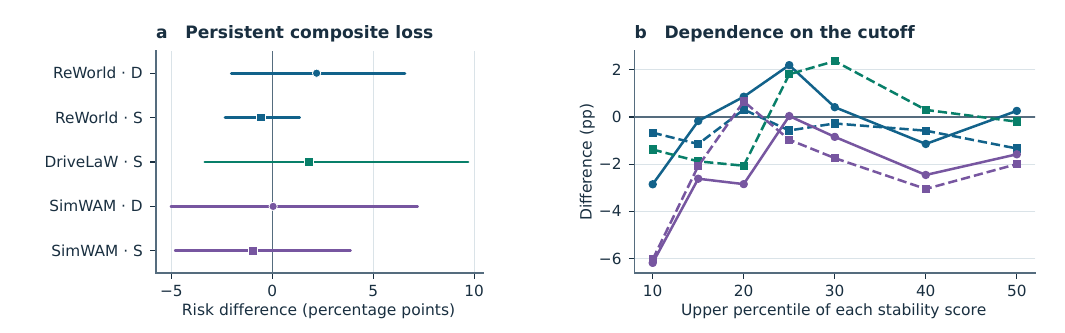}{Repeated NAVSIM evaluations with distinct (D, circles) or shared (S, squares) noise streams. (a) Stable minus other risk of a composite loss on all five proposals, with 95\% recording intervals conditional on membership. Each panel revisits the same 2,000 scenes. (b) Varying both percentile cutoffs together. The vertical axis is in percentage points. The panels use the historical maneuver and proximity labels.}
\end{figure*}

The stable groups contained 187 and 332 for ReWorld, 123 for DriveLaW, and 97 and 119 for SimWAM. The corresponding event counts were 14, 18, 11, 6 and 6. Each difference uses all remaining scenes in its own panel as comparator. The archived sensitivity tables separate conditional membership, recomputed within-resample quartiles, varying cutoffs and component outcomes. Ratio statistics with zero comparator risk are undefined. We count the valid resamples for each statistic individually.

\paragraph{Incremental prediction across models.}
We separately recomputed the historical rankings from saved per-plan predictions for native collision-compliance loss. Adding the field ratio $U$ to the existing plan and context predictors changed pooled AUROC by $-0.00044$ and $-0.00023$ for ReWorld under distinct and shared noise, $-0.00047$ for DriveLaW and $+0.00134$ and $-0.00182$ for SimWAM. Each panel contributes 10,000 predictions on the shared scenes. The pooled AUROCs compare trajectories across the full panel.

\paragraph{Generated increments and tracked motion.}
We reconstructed the ReWorld example identified by token \texttt{5d7eedc503ef575c} from each original action array using the archived clipping and inverse normalization. The maximum coordinate discrepancy was zero. The first proposal contained three negative longitudinal increments, with a minimum finite-difference rate of $-2.49$~m/s. The minimum tracked speed was positive at 0.747~m/s. Here the sign of an individual generated increment differs from the sign of the tracked longitudinal speed.

Across the evaluated models, stable motion can coexist with repeated failures. The variation in stable-set membership across noise streams further shows that stability estimates depend on the sampled trajectories.

\subsection{A delayed departure in Boston}\label{app:queue}
We selected this nuPlan development scene retrospectively because all five FM4 proposals overlapped the same following car in log replay. The first overlap occurred at 6.7\,s for every proposal. Figure~\ref{f01}a shows the first draw in sampling order. The hatched region is the intersection of the two oriented vehicle footprints at 7.5\,s. By 8\,s, the five proposed rear-axle positions were only 5.4--8.5\,cm ahead of the starting position. The recorded driver had advanced 19.97\,m.

Figure~\ref{f01}b shows a separate reactive simulation from the same scene. We used the same FM4 weights with a different noise stream, replanned at 10\,Hz and tracked the same follower. At 7.5\,s the bracket marks the 2.87\,m gap between the two footprints. Their smallest sampled separation over the first 8\,s was 1.46\,m. The ego vehicle advanced 3.10\,m.

In Fig.~\ref{f01}c, the logged curve follows the recorded driver, the fixed curve follows plan~1 from (a), and the rollout curve follows the executed motion in (b). The fixed and replanned positions nearly coincide early in the episode. In Fig.~\ref{f01}d, the logged follower is the vehicle replayed in (a). Its simulated counterpart in (b) ends 4.24\,m behind the initial ego rear axle, while the recorded follower ends 3.25\,m ahead of that point. Both panels use the initial ego heading as the longitudinal axis. Negative positions denote locations behind the origin.

\paragraph{Separating ego motion from follower motion.}
All five proposals agreed on the decision labels and the recorded demonstration remained clear. In the reactive simulation, the simulated ego first crossed 0.5~m at 6.3~s, versus 3.6~s in the log. Substituting that executed trajectory into the logged traffic still produced overlap. Comparing the five fixed plans with the simulated follower instead yielded no overlap. These geometric comparisons hold one trajectory fixed at a time. The simulated follower reacted to the executed trajectory.

The comparison separates two aspects of the Boston failure. The delayed departure persists under replanning, while the overlap outcome changes with the follower's motion. This distinction illustrates how traffic interaction can alter the safety consequences of a persistent planning behavior.

%% file: sections/appendices/G.tex
\section{Open-loop trajectory selection on nuPlan}\label{sup:G}\label{app:open-selection}

\subsection{Paired selection protocol}\label{app:open-protocol}

We evaluated risk-aware trajectory selection on nuPlan v1.1 across Boston, Pittsburgh, Las Vegas and Singapore. The study covers 68,256 decision points, including 33,102 for validation and 35,154 from 132 source recordings for testing.

Each selector receives the same five FM4 trajectories at a given decision, with weights, initial noise and switching cost held fixed. We evaluate the chosen footprint at 10\,Hz over the next eight seconds. Predicted conflict rate (PCR) uses a constant-velocity (CV) forecast from the current observation. Logged overlap rate (LOR) uses the actors' time-aligned recorded positions. Selection uses the current scene and candidate plans. The recorded future enters only the LOR evaluation. A decision contributes one event if any sampled pose overlaps an actor.

\paragraph{Selection costs and calibration.}
For candidate $i$ let $r_{i,j}=(x_{i,j},y_{i,j})$ be its rear-axle position in metres at tick $j$, with $x$ pointing forward. The first candidate has index zero. In the objective of Section~\ref{method:selection}, we use $\eta=0.005$ and
\[
 d_i=\frac{0.02}{30}\sum_{j=1}^{30}\|r_{i,j}-r_{0,j}\|_2
       +0.02\,[x_{0,30}-x_{i,30}]_+ ,
\]
where $[u]_+=\max(u,0)$. The first term penalizes mean planar deviation over three seconds. The second penalizes lost forward progress at three seconds.

Let $m_i$ be the minimum signed safety margin under the eight-second CV forecast, in metres. Jacobian selection uses $\Phi(-m_i/\max(\sigma_{m,i},10^{-11}))$, with $\sigma_{m,i}=0.1\|\nabla_{e_i} m_i\|_2$. Here $e_i$ is the initial noise for candidate $i$. Fixed scale uses $\Phi(-m_i/0.085598)$ with the scale fitted on development data. For \textit{accel}, we divide the sum of the norms of successive velocity differences by the mean velocity norm floored at $10^{-12}$. This gives $4U$ when the floor is inactive. Clipped clearance uses $-\operatorname{clip}(m_i,-1,1)$. Time to collision uses $[1-\mathrm{TTC}_i/8]_+$, where $\mathrm{TTC}_i$ is the first predicted overlap time in seconds or 9 if none occurs.

We use each score in place of $p_i$ without further rescaling, add the same deviation and switching costs, and select the lowest index attaining the minimum. All selectors keep the first candidate when no actor is eligible. The first-candidate baseline always keeps it. We evaluate all five candidates for clipped clearance because its score can be negative.

\subsection{Paired changes in overlap}\label{app:paired-overlap}

\begin{table}[ht]
\caption{Event counts for the selections in Table~\ref{tab:select-main}. The reduction is the \textit{accel} rate minus the Jacobian rate in percentage points. Paired 95\% intervals use 10,000 bootstrap samples of source recordings.}\label{tab:op-performance}
\centering\footnotesize\setlength{\tabcolsep}{2.5pt}
\renewcommand{\arraystretch}{1.10}
\begin{tabular*}{\linewidth}{@{\extracolsep{\fill}}lrrrr@{}}\toprule
Outcome & \textit{accel} & Jacobian & Reduction & 95\% CI\\\midrule
PCR & 7,810 & 6,452 & 3.863 & [3.626, 4.122]\\
LOR & 2,818 & 2,543 & 0.782 & [0.615, 0.955]\\
LOR, mixed & 672 & 332 & 11.463 & [10.020, 13.048]\\
\bottomrule\end{tabular*}
\end{table}

The selectors chose different plans at 14,413 test decisions. In 967 of these decisions, exactly one selected plan overlapped a recorded actor. \textit{accel}-based selection chose that plan 621 times and Jacobian selection did so 346 times. Across the full test split, this corresponds to 7.8 fewer overlaps per 1,000 decisions (Table~\ref{tab:op-performance}).

\subsection{Candidate feasibility and selection}\label{app:feasibility}

The aggregate reduction in logged overlap depends on which alternatives are available to the selector. We therefore group decisions by the predicted conflict status of their five candidates. Mixed decisions have one to four conflicting candidates. When all candidates share the same conflict status, reranking can change the magnitude of the gap while preserving its sign.

\begin{table}[ht]
\caption{Logged overlap by forecast status. Counts refer to decisions. Net equals the \textit{accel} count minus the Jacobian count.}\label{tab:op-groups}
\centering\scriptsize\setlength{\tabcolsep}{2.5pt}
\renewcommand{\arraystretch}{1.10}
\begin{tabular*}{\linewidth}{@{\extracolsep{\fill}}lrrrr@{}}\toprule
Status & Decisions & \textit{accel} & Jacobian & Net\\\midrule
Mixed & 2,966 & 672 (22.66\%) & 332 (11.19\%) & $+340$\\
All conflict & 6,451 & 1,221 (18.93\%) & 1,244 (19.28\%) & $-23$\\
All clear & 25,358 & 922 (3.64\%) & 964 (3.80\%) & $-42$\\
No target & 379 & 3 (0.79\%) & 3 (0.79\%) & 0\\\midrule
Overall & 35,154 & 2,818 (8.02\%) & 2,543 (7.23\%) & $+275$\\
\bottomrule\end{tabular*}
\end{table}

In the mixed group, the mean selected gap increased from 0.159 to 1.092\,m. These decisions account for 8.44\% of the test set and 340 fewer logged overlaps (Table~\ref{tab:op-groups}). The two groups with unanimous forecasts offset 65 of those gains.

\subsection{Variation across cities and recordings}

\begin{table}[ht]
\caption{Logged overlap rates by city. The final column gives the relative reduction compared with \textit{accel}.}\label{tab:op-cities}
\centering\footnotesize\setlength{\tabcolsep}{2.5pt}
\renewcommand{\arraystretch}{1.10}
\begin{tabular*}{\linewidth}{@{\extracolsep{\fill}}lrrrr@{}}\toprule
City & Decisions & \textit{accel} & Jacobian & Reduction\\\midrule
Singapore & 5,270 & 8.05\% & {6.87\%} & {14.62\%}\\
Boston & 3,010 & 13.49\% & {12.26\%} & {9.11\%}\\
Las Vegas & 22,688 & 6.93\% & {6.40\%} & {7.69\%}\\
Pittsburgh & 4,186 & 9.91\% & {8.60\%} & {13.25\%}\\
\midrule
{Overall} & {35,154} & {8.02\%} & {7.23\%} & {9.76\%}\\
\bottomrule\end{tabular*}
\end{table}

Table~\ref{tab:op-cities} reports the city-level results. Omitting one test recording at a time yielded absolute reductions of 0.758 to 0.804 percentage points. On the separate validation split, LOR fell by 8.26\% relative to \textit{accel}. The reduction in logged overlap is observed in all four cities and persists when individual recordings are excluded, indicating that the aggregate improvement is distributed across the evaluated data.

\subsection{Physical criteria, progress and imitation}\label{app:physical-criteria}

To examine the contribution of physical information to trajectory selection, we compare Jacobian selection with alternative criteria based on time to collision, nominal clearance and a common margin scale. Table~\ref{tab:op-physical} reports all six selectors.

\begin{table}[ht]
\caption{Six selectors on the same 35,154 decisions. Each count records a selected trajectory overlapping logged traffic.}\label{tab:op-physical}
\centering\small\setlength{\tabcolsep}{2.5pt}
\renewcommand{\arraystretch}{1.10}
\begin{tabular*}{\linewidth}{@{\extracolsep{\fill}}lrr@{}}\toprule
Selector & Overlaps & LOR\\\midrule
First candidate & 2,905 & 8.26\%\\
\textit{accel} & 2,818 & 8.02\%\\
Time to collision & 2,564 & 7.29\%\\
Jacobian & 2,543 & 7.23\%\\
Fixed scale & 2,524 & 7.18\%\\
Clipped clearance & 2,462 & 7.00\%\\
\bottomrule\end{tabular*}
\end{table}

Compared with \textit{accel}, Jacobian selection reduced mean travel by 0.265\,m and increased average and final displacement errors relative to the recorded driver by 0.047 and 0.137\,m, respectively. All four selectors incorporating physical constraints achieve lower logged overlap than \textit{accel}. The lowest overlap rate is obtained by clipped clearance, highlighting the importance of nominal separation in open-loop trajectory selection. Appendix~\ref{app:fixed-scale} compares nominal clearance and local sensitivity under closed-loop replanning.

%% file: sections/appendices/H.tex
\section{Closed-loop planning and contact prediction}\label{sup:H}\label{app:navtest}

NAVSIM~\citep{dauner2024navsim} evaluates tracking against a recorded environment. The nuPlan simulator~\citep{nuplan} permits repeated decisions with responsive vehicles. Sequential monitors also depend on warning opportunities and the allowed reaction time~\citep{resetmonitor}. We distinguish fixed-plan overlap, tracked compliance and at-fault events under feedback, then ask what the field adds to each available physical comparison.

We evaluate two forms of feedback. In the NAVTEST experiment the ego policy replans under logged traffic or a responding follower. In nuPlan, eligible surrounding vehicles respond to the ego motion through an intelligent driver model. NAVTEST counts four-second windows with a new contact. The nuPlan study uses the simulator's at-fault classification and measures warning lead times.

Table~\ref{tab:feedback-guide} summarizes the two protocols.

\begin{table}[!ht]
\protocolcaption{tab:feedback-guide}{Closed-loop evaluation protocols.}
\centering\footnotesize
\setlength{\tabcolsep}{2pt}
\renewcommand{\arraystretch}{1.12}
\begin{tabular*}{\linewidth}{@{\extracolsep{\fill}}lll@{}}
\toprule
Protocol & NAVTEST & nuPlan\\
Appendices & H.1--H.6 & H.7--H.13\\\midrule
Objective & Trajectory selection & Warning and\\
 & and new contacts & intervention\\
Unit & 4\,s window & Simulation episode\\
Replanning & Every 0.5\,s & Every 0.1\,s\\
Traffic & Logged traffic or & Intelligent driver\\
 & follower response & model\\
Outcome & New-contact windows & At-fault contact\\
\bottomrule
\end{tabular*}
\end{table}

\subsection{NAVTEST protocol and traffic response}\label{app:navtest-protocol}

We evaluated all 12,146 NAVTEST windows from 136 driving logs and 44 source recordings across Boston, Pittsburgh, Las Vegas and Singapore. We used the same vector-input FlowPlanner architecture for fine-tuned four-step flow matching (FM4), FM4 with the original weights, four-step variance-preserving diffusion (VP4) and one-step MeanFlow.

In our custom NAVTEST protocol, the ego vehicle replanned every 0.5\,s for 4\,s. At each decision, the planner generated five trajectories from the updated vehicle state and observations. A linear quadratic regulator (LQR) tracked the selected plan through five kinematic bicycle updates at 10\,Hz. Each window therefore contained eight decisions. We paired noise draws by scene and decision time across policies.

\paragraph{Logged traffic.} The ego vehicle replanned in closed loop while other participants followed their recorded trajectories.

\paragraph{Follower response.} The nearest vehicle following in the same direction could decelerate longitudinally in response to the simulated ego vehicle. The planner observed the resulting traffic state at subsequent decisions. Other participants followed their recorded trajectories.

Fifteen model--policy combinations across the two traffic conditions yielded 364,380 rollouts. One window began in contact. We count a new contact if the ego footprint intersects a vehicle, pedestrian or bicycle at any simulation tick in one of the other 12,145 windows. Each window contributes at most once, irrespective of fault. Windows can overlap in time. We resample the 44 source recordings 10,000 times, preserving the pairing of starts across policies.

\subsection{Contact rates across generators}

\begin{figure*}[t]
\centering\includegraphics[width=.86\linewidth]{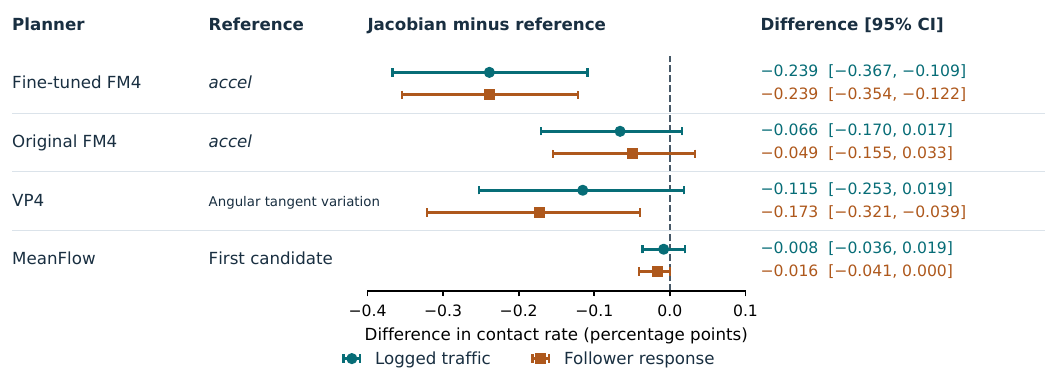}
\caption{Difference in the percentage of NAVTEST windows with new contact, in percentage points (Jacobian minus the model reference). Each horizontal interval is a pointwise 95\% paired bootstrap interval over source recordings. Both traffic conditions start from the same scenes.}\label{fig:cl-effects}
\end{figure*}

Table~\ref{tab:contact-main} gives the counts and relative changes. Figure~\ref{fig:cl-effects} shows the paired absolute differences. The reference is \textit{accel} for both FM4 checkpoints, angular tangent variation for VP4 and the first candidate for one-step MeanFlow. Fine-tuned FM4 yields the largest relative reductions under both traffic models. For this planner the absolute reduction is 0.239 percentage points in each condition. The proportion of new-contact windows fell from 1.787\% to 1.548\% with logged traffic and from 1.606\% to 1.367\% with follower response. The corresponding 95\% intervals for the absolute reduction are [0.109, 0.367] and [0.122, 0.354] percentage points.

\subsection{Initial risk and executed motion}\label{app:executed-motion}

Closed-loop contact rates reflect both the quality of the risk estimate and the actions selected from it. To isolate risk identification, we first evaluate both estimators under the same execution policy.

At the first decision, we scored the first candidate to predict contact over 4\,s under a policy that always selected the first candidate. Among 11,895 windows with a dynamic participant and no initial contact, 219 had a subsequent contact. Combining physical clearance with local sensitivity raised AUROC from 0.658 to \textbf{0.793} relative to \textit{accel}, a paired gain of 0.135 (95\% CI $[0.064,0.215]$).

\begin{table*}[t]
\caption{Fine-tuned FM4 on NAVTEST. The first row scores the initial plan under a common execution policy. Other rows evaluate each selector under logged traffic unless indicated. Changes use unrounded scores.}\label{tab:cl-performance}
\centering\small\setlength{\tabcolsep}{2.5pt}
\renewcommand{\arraystretch}{1.10}
\begin{tabular*}{\linewidth}{@{\extracolsep{\fill}}lrrr@{}}
\toprule
Metric & \textit{accel} & Jacobian (ours) & Change\\
\midrule
\multicolumn{4}{@{}l}{\textbf{Risk identification}}\\
Contact prediction AUROC $\uparrow$ & 0.658 & \textbf{0.793} & $\mathbf{+0.135}$\\
\midrule
\multicolumn{4}{@{}l}{\textbf{Closed-loop safety}}\\
New-contact windows $\downarrow$ & 217 & \textbf{188} & $\mathbf{-13.36\%}$\\
New-contact windows with follower response $\downarrow$ & 195 & \textbf{166} & $\mathbf{-14.87\%}$\\
Windows with NC penalty $\downarrow$ & 251 & \textbf{227} & $-9.56\%$\\
Windows with TTC penalty $\downarrow$ & 503 & \textbf{467} & $-7.16\%$\\
Windows with any safety penalty $\downarrow$ & 1,082 & \textbf{1,041} & $-3.79\%$\\
Windows with DAC penalty $\downarrow$ & \textbf{616} & 618 & $+0.32\%$\\
\midrule
\multicolumn{4}{@{}l}{\textbf{Overall driving performance}}\\
Replanning PDM score $\uparrow$ & 85.64 & \textbf{85.72} & $+0.08$\\
Comfort score $\uparrow$ & 98.58 & \textbf{98.60} & $+0.02$\\
Progress score $\uparrow$ & \textbf{77.72} & 77.49 & $-0.22$\\
Mean distance traveled & 20.04\,m & 19.92\,m & $-0.12$\,m\\
\bottomrule
\end{tabular*}
\end{table*}

Over eight decisions in each of 12,146 logged-traffic windows, \textit{accel} replaced the first candidate 45,888 times and Jacobian selection did so 2,786 times, a relative reduction of 93.93\%. We scored the resulting ego trajectories under logged traffic. A penalty means less than full credit for no at-fault collisions (NC), time to collision (TTC) or drivable area compliance (DAC). The count of windows with any penalty fell by 41 (Table~\ref{tab:cl-performance}). The paired difference in replanning PDM score was 0.083 points (95\% CI $[-0.151,0.337]$), with mean travel decreasing by 0.61\%.

\subsection{The first decision on shared inputs}\label{app:first-disagreement}

In 11,785 of 12,146 logged-traffic windows, the selectors differed at least once. At first disagreement, ego state, observations and all five plans were identical. A nonpositive signed safety margin under a 4\,s constant-velocity (CV) forecast defined a predicted conflict.

\begin{table}[ht]
\caption{Predicted conflict at first disagreement under logged traffic. Rows show the forecast under \textit{accel}-based selection and columns the forecast under Jacobian selection.}\label{tab:cl-first}
\centering\footnotesize\setlength{\tabcolsep}{2.5pt}
\renewcommand{\arraystretch}{1.10}
\begin{tabular*}{\linewidth}{@{\extracolsep{\fill}}lrr@{}}\toprule
\textit{accel} & Jacobian clear & Jacobian conflict\\\midrule
Clear & 10,393 & 0\\
Conflict & 455 & 937\\
\bottomrule\end{tabular*}
\end{table}

The selectors chose plans on the same side of the forecast boundary in 11,330 windows and on opposite sides in 455 (Table~\ref{tab:cl-first}). Among the 455 windows, 15 ended in contact only for \textit{accel}, one only for Jacobian and 439 had matching contact outcomes.

At first disagreement, Jacobian selection chose the conflict-free plan in all 455 cases with opposite predictions. Over the full rollout, 14 fewer of these windows had a new contact. This accounts for $14/29\approx48.28\%$ of the net reduction in new-contact windows under logged traffic.

The remaining net reduction of 15 windows came from two groups. The 937 windows in which both selected plans had a predicted conflict contributed 11 (12 new contacts only for \textit{accel}, one only for Jacobian). Windows in which both plans were conflict-free contributed four (11 only for \textit{accel}, seven only for Jacobian). One of these 10,393 windows began in contact, leaving 10,392 eligible for the new-contact comparison. In the other 361 windows the selectors agreed throughout, with no net change in contacts.

\subsection{Contacts paired by starting state}

\begin{table}[ht]
\caption{Contact outcomes for the same 12,145 initially clear starts under each traffic condition.}\label{tab:cl-pairs}
\centering\footnotesize\setlength{\tabcolsep}{2.5pt}
\renewcommand{\arraystretch}{1.10}
\begin{tabular*}{\linewidth}{@{\extracolsep{\fill}}lrr@{}}\toprule
Outcome & Logged & Follower response\\\midrule
Neither policy & 11,919 & 11,942\\
Both policies & 179 & 158\\
\textit{accel} only & \textbf{38} & \textbf{37}\\
Jacobian only & 9 & 8\\
\midrule
Net reduction & 29 & 29\\
Relative reduction & 13.36\% & 14.87\%\\
\bottomrule\end{tabular*}
\end{table}

After the first 0.5\,s of tracking, each policy generates its next five plans from its own state. The paired outcomes therefore capture the combined effect of selection and later feedback. Table~\ref{tab:cl-pairs} includes every eligible start, including those where both initial plans had the same conflict status.

\paragraph{How does a forecast translate into contact?}
Two Boston windows illustrate the role of feedback. We selected windows where only \textit{accel}-based selection chose a predicted conflict at first disagreement under follower response. For each direction of the contact difference we took the first example by dataset index. In one, the initial selection changed the forecast gap from $-0.111$ to $+0.035$\,m. The \textit{accel}-based branch made contact at 2.3\,s and the Jacobian branch stayed clear. In the other, the first disagreement at 1\,s changed the gap from $-0.263$ to $+0.015$\,m. Here the Jacobian branch made contact at 3.2\,s and the \textit{accel}-based branch stayed clear. Fixed scale matched the Jacobian outcome in both cases. Both examples improve the predicted safety margin at the first disagreement, yet their subsequent contact outcomes differ. Because each policy executes only the first half-second of its plan before replanning, later decisions and traffic responses can change the consequences of the initial choice.

\subsection{When Does Local Sensitivity Improve Trajectory Selection?}\label{app:fixed-scale}

For Fixed scale, we replaced $\sigma_m$ in Eq.~\eqref{eq:boundary-prob} with a common standard deviation of $0.085598$\,m fitted on development data. At a shared state, both variants used the same candidates, physical margin and selection penalties. Because $\Phi$ is strictly increasing, minimizing the fixed-scale violation probability before applying penalties is equivalent to maximizing the nominal margin.

At equal nominal margins, Fixed scale assigns identical probabilities even when the plans respond differently to perturbations of the initial noise. The Jacobian estimator captures this variation through the margin gradient. On the 1,596 matched-margin FM4 anchors, Brier loss fell from 0.21855 with Fixed scale to 0.19324 with the Jacobian estimator. We observed the same direction of change on VP4 and MeanFlow (Table~\ref{tab:probability}).

This improvement did not extend to closed-loop contact reduction (Table~\ref{tab:contact-main}). For fine-tuned FM4, Fixed scale yielded 178 new-contact windows under logged traffic and 155 with follower response, compared with 188 and 166 for Jacobian selection. The selectors chose different plans in 1,165 logged-traffic windows. At their first disagreement, both plans were free of predicted conflict in 858 windows and both had a predicted conflict in 307. Thus, the choice of scale changed the selected plan within each side of the forecast boundary.

The local violation probability describes how a plan responds to noise perturbations under a fixed traffic forecast. In closed loop, the vehicle tracks only the first half-second of each plan before replanning, and traffic can deviate from the forecast. Favoring larger nominal margins might leave more room for tracking or forecast errors. Testing this explanation would require varying these errors independently.

The comparison reveals complementary roles for nominal clearance and local sensitivity. Nominal clearance determines the position of a plan relative to the decision boundary, while its gradient characterizes the response to perturbations of the initial noise. Candidate-specific sensitivity improves local probability estimation at matched margins, and nominal clearance provides a strong criterion for closed-loop trajectory selection. See Appendix~\ref{app:physical-criteria} for the corresponding open-loop comparison.

\subsection{Reactive nuPlan simulation}\label{app:feedback}\label{app:warning}

The NAVTEST experiments evaluate how trajectory selection affects contact under recorded traffic and follower response. We now extend the analysis to reactive nuPlan simulation, where surrounding vehicles can respond to ego motion and the simulator assigns responsibility for contact. This setting also allows us to examine how early an uncertainty signal can warn of an upcoming event.

We evaluate the temporal FM4 and MeanFlow planners with 150 plans and 149 controller updates per episode. Every 0.1~s a new observation conditions an eight-second plan. Eligible vehicles react through an intelligent driver model. Pedestrians follow the log. A linear quadratic tracker controls a kinematic bicycle. We match the route, initial scene and noise by tick. The states can diverge after the first action.

We pair FM4 and one-step MeanFlow on 266 starts, with two sets of 106 from 53 development recordings and 54 from 27 historical recordings. Each episode contributes a binary at-fault outcome.

Each development recording contributes one start with the smallest predetermined scene hash and a second chosen by a relative-motion proximity screen. For actor-relative position $r$, velocity $d$, width $w$ and ego velocity $v$, the screen maximizes
\begin{equation}
 \frac{[1+0.15\min(\|v\|,12)+0.12\min(\|d\|,10)]e^{-t/4}}
 {\max(1,1+\|r+td\|-1.15-w/2)}
\end{equation}
over current vehicles and pedestrians and $t=0,0.25,\ldots,4$~s. Selection uses the initial record before simulator initialization. A subsequent start is at least 18~s from earlier selections in that recording. This design weights the two selection rules equally.

For mapped eligible vehicles we use the nuPlan intelligent driver model with desired speed 10~m/s, minimum gap 1~m, headway 1.5~s, maximum acceleration 1~m/s$^2$, comfortable deceleration 2~m/s$^2$ and 100~m radius. Initialization requires a valid route and compatible initial occupancy. Pedestrians and static obstacles follow recorded detections. This simulator configuration excludes bicycles. Current observations are annotations, without a learned perception stack. The ego vehicle uses Pacifica parameters. Its linear quadratic tracker looks ahead ten steps. Overlap windows are decoded to positions relative to the current rear axle and transformed once to world coordinates. The mean one-tick plan-to-execution discrepancy in the first cohort was 0.066~m for FM4 and 0.069~m for MeanFlow. Mean expert-route progress scores were 0.869 and 0.858. Comfort compliance was 86.8\% and 89.6\%, respectively.

The native metric first considers whether the ego vehicle is stopped. A contact with a stopped track or an active frontal contact can incur responsibility. Active lateral contact can also incur responsibility when the ego vehicle leaves common or connected route objects. We use the native timestamps. Contacts with cones can count. Multiple events in one episode count once for episode incidence. The simulator has no impact dynamics. No post-contact observation contributes to forecasting.

\begin{table}[t]
\centering\footnotesize
\caption{Initial feedback cohort. Counts are episodes with native at-fault contact. Forward travel is the mean per episode of summed positive heading-projected increments.}
\setlength{\tabcolsep}{3.0pt}
\begin{tabular}{lrrrr}\toprule
Configuration & Hash & Challenge & Both & Forward (m)\\\midrule
FM4 & 9/53 & 8/53 & 17/106 & 73.80\\
MeanFlow, one call & 6/53 & 8/53 & 14/106 & 71.94\\\bottomrule
\end{tabular}\label{tab:feedback}
\end{table}

The two configurations shared 14 at-fault episodes. Three additional episodes involved FM4 alone (Table~\ref{tab:feedback}). Two events per configuration involved traffic cones. With only three discordant recordings a two-sided exact paired sign test gives $p=0.25$. The challenge rule did not consistently enrich this endpoint. Logged forward travel averaged 76.29~m. Neither configuration exhibited backward speeds below $-0.2$~m/s, a failure seen previously with a separate distance-indexed planner.

\begin{figure*}[t]
\fig{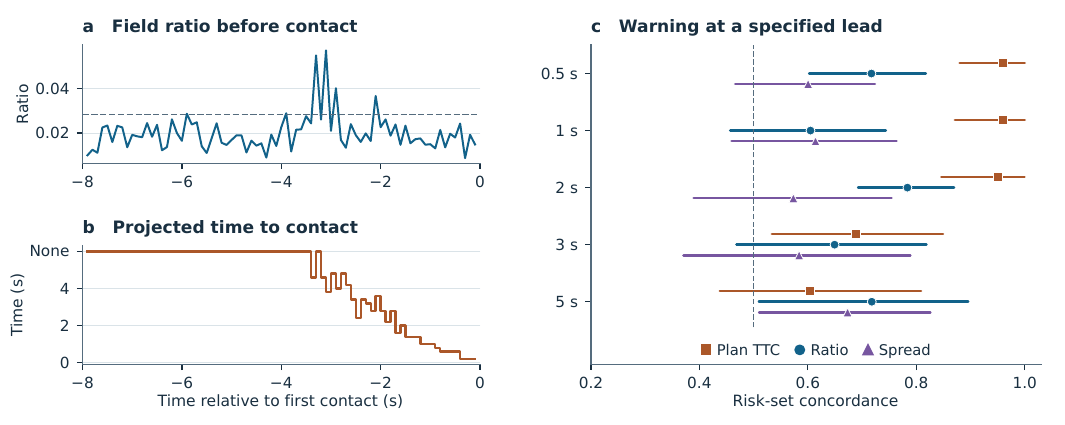}{First-contact warning under repeated FM4 planning. (a,b) In a challenge episode with a first at-fault contact at 8.0~s, the field ratio $U$ briefly crosses its development threshold (dashed). Extrapolating current actors along the proposed plan reveals a sustained conflict closer to contact. None denotes no overlap within five projected seconds. (c) Risk-set concordance outside the six calibration recordings. Cases at leads of 0.5, 1, 2, 3 and 5~s number 15, 13, 12, 11 and 7. Whiskers give 95\% recording intervals. The example belongs to calibration and is excluded from (c).}
\end{figure*}

\subsection{Warning lead time and false alarms}

The first six recordings calibrate thresholds on pre-contact ticks after the initial plan. Their 1,718 FM4 observations give strict rules $U>0.028411$ (rounded) and projected TTC below 3.2~s. We translate actors along current velocities and test their footprints against planned ego poses every 0.2~s for five seconds. An absent intersection receives a sentinel of six seconds. Spread uses four extra draws every fifth tick, retained for at most 0.4~s. They never affect execution. The field ratio $U$ is undefined for one-step MeanFlow.

At a target lead, cases must have an observation within 0.05~s of that lead and at least one earlier plan. Controls from other recordings must remain free of any contact through the corresponding event tick. Pairs give half credit for ties. All repeated observations of a recording share its bootstrap multiplicity. For moving windows we stop prediction at the first contact, exclude competing first contacts and censor incomplete negative windows. A new alarm starts only on crossing the persistence requirement after a clear state. Onsets with complete five-second follow-up free of contact are false. An alarm beginning earlier and persisting through a window need not have a new onset in that window.

\begin{table*}[t]\centering\footnotesize
\caption{FM4 first-contact warning across all prespecified leads. Cases are events with an eligible plan. Sources count recordings contributing cases. Values are concordances with larger scores indicating more danger. Inter-replan plan change compares plans from consecutive replanning decisions. Ratio denotes the field ratio $U$. The last column gives the paired difference with a pointwise 95\% recording interval. We withhold estimates with fewer than five case recordings. The first two cohorts omit calibration recordings and share sources.}
\begin{tabular}{lrrrrrrrrc}\toprule
Cohort & Lead (s) & Cases & Sources & Pairs & Ratio & Spread & \shortstack{Inter-replan\\plan change} & Plan TTC & Ratio minus TTC\\\midrule
Initial & 0.5 & 15 & 15 & 1259 & 0.717 & 0.600 & 0.697 & 0.959 & $-0.242\ [-0.365, -0.129]$\\
Initial & 1 & 13 & 13 & 1078 & 0.605 & 0.614 & 0.702 & 0.960 & $-0.355\ [-0.516, -0.197]$\\
Initial & 2 & 12 & 12 & 989 & 0.784 & 0.573 & 0.737 & 0.950 & $-0.166\ [-0.282, -0.042]$\\
Initial & 3 & 11 & 11 & 901 & 0.649 & 0.584 & 0.609 & 0.689 & $-0.039\ [-0.297, +0.217]$\\
Initial & 5 & 7 & 7 & 560 & 0.718 & 0.673 & 0.768 & 0.604 & $+0.113\ [-0.159, +0.374]$\\
\midrule
Later starts & 0.5 & 9 & 8 & 766 & 0.612 & 0.604 & 0.785 & 0.937 & $-0.325\ [-0.525, -0.080]$\\
Later starts & 1 & 7 & 6 & 589 & 0.677 & 0.681 & 0.635 & 0.843 & $-0.166\ [-0.273, -0.012]$\\
Later starts & 2 & 6 & 6 & 502 & 0.715 & 0.552 & 0.683 & 0.808 & $-0.093\ [-0.333, +0.164]$\\
Later starts & 3 & 5 & 5 & 416 & 0.692 & 0.776 & 0.668 & 0.956 & $-0.263\ [-0.512, +0.000]$\\
Later starts & 5 & 5 & 5 & 416 & 0.680 & 0.724 & 0.618 & 0.560 & $+0.120\ [-0.058, +0.285]$\\
\midrule
Historical & 0.5 & 7 & 6 & 337 & 0.579 & 0.513 & 0.534 & 0.918 & $-0.340\ [-0.613, -0.115]$\\
Historical & 1 & 6 & 5 & 286 & 0.654 & 0.566 & 0.409 & 0.904 & $-0.250\ [-0.638, +0.013]$\\
Historical & 2 & 6 & 5 & 286 & 0.664 & 0.503 & 0.664 & 0.879 & $-0.215\ [-0.385, +0.037]$\\
Historical & 3 & 4 & 4 & 187 & -- & -- & -- & -- & --\\
Historical & 5 & 4 & 4 & 187 & -- & -- & -- & -- & --\\
\bottomrule\end{tabular}\label{tab:lead}
\end{table*}
Table~\ref{tab:lead} shows the support at each lead. Five seconds before contact the field ranked higher than projected TTC on both development cohorts, although neither paired interval excluded zero. Shorter leads admit more cases, so differences across rows mix changes in the score with changes in case composition. At half a second the physical comparison is consistently stronger. This proximity can leave too little time for a corrective action.

In the remaining 94 episodes per arm, FM4 experienced 16 at-fault first contacts. One happened at 0.1~s and allowed no warning under our requirement for a previous plan.

At a nominal two-second lead, 12 cases from 12 recordings supported 989 comparisons (Fig.~\ref{f10}). Concordance was 0.784 [0.693, 0.870] for $U$, 0.573 [0.389, 0.754] for four-sample dispersion and 0.950 [0.846, 1.000] for shorter projected time to collision (TTC). Projected TTC uses the current plan and current actor velocities. The paired field-minus-TTC difference was $-0.166$ [$-0.282$, $-0.042$]. Combining ranks of negative projected clearance and $U$ raised concordance by 0.017 [$-0.012$, 0.051] over clearance alone. All net improvement came from breaking ties among the 77 pairs with equal clearance.

Using separate calibration percentiles, both $U$ and projected TTC registered an alarm before each of 15 evaluable contacts. Only 14 of 15 had a new onset in the preceding five seconds for each score. $U$ produced 558 false onsets in 855.6~s of complete five-second follow-up, versus 39 for projected TTC. Requiring five consecutive high readings reduced these counts to 28 and 11 while retaining warnings for five and 15 cases, respectively. The thresholds were calibrated separately for each signal.

\subsection{Contact within the next two seconds}\label{app:two-second}

The lead-time analysis evaluates warning signals at specified intervals before a known contact. For online prediction, the system must instead assess risk at every eligible observation. We therefore evaluate whether an at-fault contact occurs within the following two seconds. We count only the first contact of an episode.

Five folds hold out whole source recordings outside calibration. Standardization is fitted on training folds. The logistic penalty is 0.005 times the squared coefficient norm on mean log loss, with free intercept. The closed-loop physical baseline (B8) uses one plan pose per second, two-second displacement, inter-replan plan change, kinematics, actor counts, closure, clearance and estimated time to contact. Its features differ in resolution from those used for fixed plans. The diagnostic comparisons include projections of velocities, states and hidden tokens, separate full arrays, independent resampling, duplicate motion and random inputs.

Of 10,988 evaluable FM4 ticks, 266 were positive, from only 15 recordings. Raw $U$ gave AUROC 0.652 and average precision 0.035. A recording-disjoint logistic model using proposed motion, environment and projected conflict reached 0.990 and 0.785. Adding $U$ changed AUROC by $-0.00007$ [$-0.00022$, 0.00008]. The strong physical baseline observes near-contact states throughout the window. Lead-specific concordance uses a single observation at the stated time before contact.

Removing projected clearance and both TTC features reduced initial physical AUROC to 0.755. Adding the field ratio $U$ changed this value by $-0.00033$ [$-0.00306$, 0.00255]. In the second development cohort the analogous increment was 0.00595 [0.00068, 0.01152], while average precision fell by 0.00033. With full physical inputs the second development cohort contained 149 positive ticks among 11,018. Its grouped AUROC increment was 0.000114 [$-0.000138$, 0.000683]. Transferring the initial fits to later starts of the same recordings gave $-0.000326$ [$-0.001012$, 0.000065]. These comparisons depend on the input set and partly reuse recordings.

Even under independent sampling, 20 events give an approximate worst-case 95\% recall half-width of 0.22. About 97 are needed for 0.10. The unit of analysis for recall is the event. Thresholds were set on calibration recordings.

\subsection{Different starts on the same roads}
The first cohort fell below the expansion criterion of 20 FM4 first at-fault contacts. We therefore repeated the selection rule on two further disjoint starts per recording. The second 106 pairs produced 13 FM4 and 11 MeanFlow at-fault episodes, 11 shared. The hash and challenge strata contributed two and 11 FM4 events, respectively. These observations revisit all 53 sources.

Outside calibration, six events from six recordings allowed a two-second comparison among 12 FM4 events from 11 recordings. Over 502 pairs, concordance was 0.715 for $U$ and 0.808 for projected TTC. The contrast was $-0.093$ [$-0.333$, 0.164]. When we kept the initial thresholds and required five consecutive readings, $U$ warned for none of the 12 cases and projected TTC warned for nine. The corresponding false onset counts were 12 and nine over 852~s. Persistence removed useful warnings as well as transient excursions.

\subsection{Transfer to different recordings}
We froze the predictors and thresholds before evaluating 54 new starts on the 27 historical recordings. Both planners had at-fault contact at the same eight starts, five involving vehicles. With no discordant starts, the sample leaves comparative safety unresolved. At a nominal two-second lead, six FM4 cases from five recordings contributed 286 pairs. Concordance was 0.664 for the field ratio $U$ and 0.879 for projected TTC. The paired difference was $-0.215$ [$-0.385$, 0.037]. Adding $U$ to the frozen two-second window model changed AUROC by $-0.00020$ [$-0.00116$, 0.00031]. Only three of these six events involved vehicles. The others involved a cone and two generic objects. The physical signal ranked higher in each cohort, with considerable uncertainty about the gap.

To assess performance under class imbalance, we additionally report average precision. Adding structured field features changed it by $-0.021$ in the initial cross-validation and $-0.011$ on transfer to the second development cohort. In the historical cohort the change was $+0.049$ [0.001, 0.102]. This exploratory reversal involved six positive recordings and many feature comparisons. It argues for retaining the structured measurements in future studies without selecting an alarm from these data.

\judfig{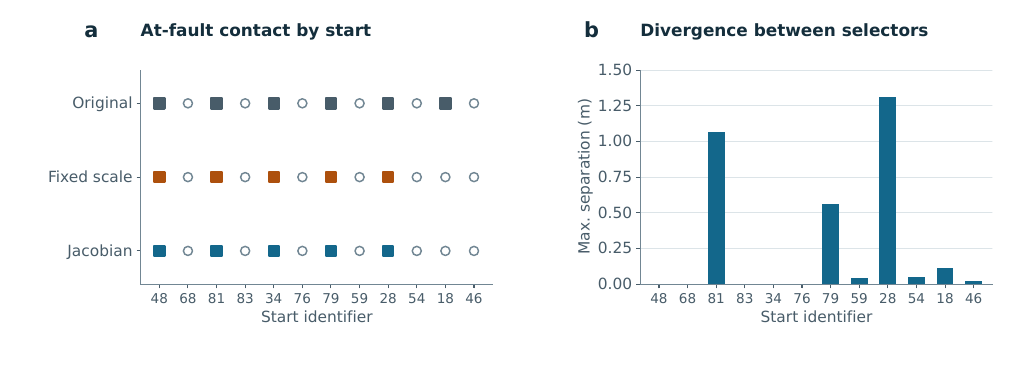}{\textbf{Different actions can leave the same outcome.} Left, filled squares mark at-fault contacts under reactive simulation at 12 deliberately enriched development starts. Circles indicate no at-fault contact. Right, maximum distance between the simulated ego positions under Jacobian selection and Fixed scale at matched ticks. Starts follow the frozen case and control order.}

\paragraph{Sampling and calibration on the transfer cohort.}
We excluded all candidate starts within 18~s of the original 27 historical temporal simulations. Of 1,728 historical candidates, 1,539 remained. Each recording supplied one hash and one challenge start. The closest selected start to a previous one in that recording was 20.249~s away. The history and development cohorts share no recording but do share 14 vehicle identifiers. The eight at-fault starts occurred across seven recordings. Each policy had four events in each stratum, with mean progress scores of 0.907 for FM4 and 0.893 for MeanFlow across strata. With identical paired outcomes, every bootstrap resample yields a difference of zero.

For the closed-loop predictors in Appendix~\ref{app:two-second}, B8 uses one planned pose per second, two-second displacement, plan revision between replans, ego kinematics, nearby actors, clearance, closing speed, TTC and planned braking. B9 adds the field ratio $U$. The fixed-plan B8 and B9 in Appendix~\ref{app:independent} use the full trajectory at 10\,Hz.

In 6,323 eligible FM4 ticks, 127 were positive. Averaging the probabilities of the five fixed development fits, B8 gave AUROC 0.9655 and average precision 0.5646. B9 changed average precision by 0.0068. Adding hidden features instead gave an AUROC increment of 0.0048 [$-0.0074$, 0.0140] and average precision increment of 0.0505. Extrapolating both ego and actor velocities without a fitted predictor gave average precision 0.672. In the second development cohort its average precision of 0.726 exceeded that of the within-cohort cross-validated model (0.629) but fell below that of the transferred model (0.753). Performance of one feature family does not order all the fitted models.

In the historical cohort, seven first contacts had at least one previous warning opportunity. At five consecutive readings, the field ratio $U$ warned before one of seven events and projected TTC before six. The false onset counts were six and four in 490~s. At the two-second lead, the combined percentile score changed concordance by $-0.014$ [$-0.073$, 0.047] over negative projected clearance. The small positive point gains on the two development cohorts did not transfer. Only three of these six eligible events involved vehicles. One involved a cone and two involved generic objects. Moving to the nearest available observation at least two seconds before the event yielded concordances of 0.629 and 0.881 for the field ratio $U$ and planned TTC. At the nominal lead, 9,961 of 10,000 bootstrap resamples had evaluable comparisons.

A sensitivity analysis used the initial calibration recordings to restrict false onsets to 60 per hour, tightening the original thresholds. Each selected operating point had one false onset over 116.5~s. In the historical cohort the field ratio $U$ then warned for three of seven events with 40 false onsets. Projected TTC warned for six with ten false onsets. Only one event had a new projected TTC alarm two to five seconds before contact. Calibration exposure was too short to ensure a common realized false-alarm rate.

\paragraph{Dependence on controller and representation.}
In a separate set of 27 paired starts, both temporal policies completed every episode without at-fault contact. An earlier distance-indexed planner produced 35 at-fault episodes in 88 simulations, 12 after continuous projection of its negative reference and 13 with triggered projection. That comparison concerns a different trajectory representation and controller intervention. We exclude those episodes from every field-warning analysis.

\subsection{Derivative warnings on recorded simulation states}

The preceding warning experiments establish how velocity variation and projected traffic conflict relate to future contact. We next investigate whether normalizing the physical margin by its local sensitivity improves warning performance on recorded simulation states.

The derivative replay draws only from the initial 106 paired starts of the larger 266-start simulation study. In the FM4 arm we select first contacts between 3~s inclusive and 14~s exclusive by hash, pairing each with a contact-free episode, preferring the same city, cohort and similar initial actor count. All 12 recordings are distinct. All six selected contacts are at fault under the simulator metric. We reproduce all 150 ticks per episode, checking the archived motion and contact metric, and compute derivatives every fifth tick. No alarm changes a plan.

For contact within two seconds, negative standardized margin and shorter projected time to collision give similar tick-level AUROC (0.842 and 0.836), but average precision favors time to collision (0.256 versus 0.713).

After removing unavailable margins, post-contact observations and censored windows, 248 ticks support a two-second warning label. The 24 positive ticks come from six events. Of 5,000 recording resamples, 4,999 have both classes. At each held-out pair we set a separate strict threshold per score from the other pairs' negative ticks, targeting 5\% false alarms. Realized negative-tick rates are 8.0\% for $-\mu_m/\sigma_m$ and 9.8\% for shorter TTC. These rules warn before one and four of six contacts, respectively. Saturation of the Gaussian CDF produces exact ties and no alerts for the raw probability at this strict cutoff.

\subsection{Interventions on the same twelve starts}\label{app:intervene}

A warning score can identify an approaching contact without changing the executed trajectory. To evaluate its value for intervention, we now allow each policy to select alternative plans during the same twelve simulated episodes.

\begin{table}[ht]
\caption{Reactive pilot on twelve enriched starts. Fault counts at-fault episodes. Changes counts candidate replacements out of 360 opportunities. Progress and native closed-loop score (CLS) are episode means. Hindsight is an infeasible oracle over the complete policies on each start.}
\label{tab:controlall}
\centering\small
\begin{tabular}{@{}lrrrr@{}}\toprule
Policy & Fault & Changes & Progress & CLS\\\midrule
Original & 6 & 0 & 0.831 & 0.495\\
Fixed high & 5 & 78 & 0.830 & 0.532\\
Random candidate & 6 & 273 & 0.830 & 0.495\\
\textit{accel} & 6 & 144 & 0.831 & 0.495\\
TTC & 5 & 43 & 0.830 & 0.532\\
Fixed scale & 5 & 24 & 0.830 & 0.532\\
Jacobian & 5 & 25 & 0.830 & 0.533\\
TTC + Jacobian & 5 & 34 & 0.829 & 0.532\\
Adaptive & 5 & 34 & 0.829 & 0.532\\
Random timing & 6 & 26 & 0.828 & 0.495\\
Hindsight & 5 & -- & 0.833 & 0.533\\
\bottomrule\end{tabular}
\end{table}

Four extra proposals are available every fifth tick during each 150-tick simulation. For a switch we charge 0.005 plus 0.02 per metre of mean planar difference over three seconds and 0.02 per metre of positive forward shortfall at three seconds. All candidate scores are computed in both primary policies to match work. Both policies receive matched exogenous noise and observe their own states after divergence. We fitted the standard deviation for Fixed scale on the development cohort that includes these recordings.

Table~\ref{tab:controlall} compares complete episodes on the same twelve starts. We compare the original policy with nine alternative policies and a gated implementation, yielding 120 additional rollouts. The high-budget comparator minimizes negative gap clipped to $[-1,1]$ plus the deviation and switch penalties. \textit{accel}-based selection minimizes $KU$ plus the same penalties. The TTC score is $\max(0,1-\mathrm{TTC}/8)$, with time in seconds. The combined score averages TTC score and Jacobian probability. The adaptive policy expands this combined selector only for focal TTC below 3.2 seconds or probability at least 0.05, with a valid actor. Random timing uses the observed number of adaptive expansions for that start and uniformly draws their positions without replacement. This is an ex-post budget comparison. It differs from uniform candidate selection.

The Jacobian and Fixed scale selectors (Fig.~\ref{j:9}) changed plans 25 and 24 times in 360 opportunities. Their mean normalized progress was 0.8298 and 0.8301, compared with 0.8313 originally. The paired difference was $-0.00028$ [$-0.00205,0.00177$] from 10,000 recording resamples stratified by original case label. Neither selector avoided the two cone contacts. Both selectors had the same five at-fault episodes.

Both adaptive and random timing used 105 expansions and 2,220 plans. At-fault outcomes differed only on the Boston start, where adaptive timing avoided a contact. Their paired mean difference of $-0.083$ has a descriptive interval of $[-0.25,0]$ with one discordant pair. The TTC and Fixed scale policies also avoided this contact. Choosing the best policy per start in hindsight, minimizing faults and then contacts before maximizing progress, left five at-fault episodes.

\paragraph{Exact early exit in simulation.}
We repeated all twelve episodes with the exact early exit. Of 360 opportunities, 18 had no actors and 236 met the probability condition. Only 106 required extra plans. Total generated plans fell from 3,240 to 2,224, and vectorized decoder calls fell from 8,640 to 7,624. The same test can skip 252 opportunities for Fixed scale. Observed actors matched the full policy at every tick.

Across all 1,800 simulation ticks, exact early exit preserves the selected trajectories, control actions and simulated vehicle states while reducing the number of generated plans by 31.36\%. This experiment verifies that the switching-cost criterion can eliminate unnecessary candidate evaluations without changing the resulting closed-loop behavior in these episodes.

%% file: sections/appendices/I.tex
\begingroup
\renewcommand{\arraystretch}{1.15}
\section{Jacobian Spectra and Decision Risk}\label{sup:I}

Does greater sensitivity of a generated trajectory to initial noise imply greater decision risk? We investigate this question using the endpoint Jacobian analysis of \citet{extsimple}. The Jacobian spectral norm measures the largest local change in the generated action under a unit perturbation of the initial noise. Whether this change affects a driving decision depends on the direction of the perturbation relative to the physical decision boundary and the nominal safety margin.

We first examine how the choice of output coordinates affects spectral sensitivity. We then compare the spectral norm and the margin gradient in estimating local violation probabilities, identifying decision risk and selecting trajectories on nuPlan and NAVTEST. The probability models and trajectory selection rules are our adaptations of the spectral diagnostic to autonomous driving.

\subsection{Spectral Sensitivity in Native and Physical Coordinates}\label{app:spectral-planners}

For a fixed scene $C$, let $F(e,C)$ denote the final action in the planner's training coordinates, before decoding. Both the initial noise and the action comprise seven overlapping segments of 20 steps with four channels per step.

The native action representation includes overlapping trajectory segments and heading channels. Consequently, its Euclidean norm depends on how physical trajectories are encoded. To examine whether this representation affects our comparison, we additionally compute the spectral norm after decoding the generated action into physical planar coordinates.

Let $D_{xy}$ merge the overlapping segments and recover the 80 planar positions in meters. We define
\begin{equation}\label{eq:spectral-coordinates}
 J_{\mathrm{native}}=\frac{\partial F(e,C)}{\partial e},
 \qquad J_{xy}=\frac{\partial D_{xy}(F(e,C))}{\partial e}.
\end{equation}
The two Jacobians have dimensions $560\times560$ and $160\times560$, respectively. We denote their spectral norms by $\sigma_1$ and $\sigma_{xy}$. Both use the same initial noise and generated trajectory. The planar representation removes the heading channels and repeated weighting of overlapping trajectory segments while expressing positions in meters. For either Jacobian $J$, the spectral norm is $\max_{\|v\|_2=1}\|Jv\|_2$.

We reuse the 1,728 historical scenes from 27 recordings in Table~\ref{tab:revision}. Each planner receives the same initial draws. FM1, FM4 and FM10 share weights and differ in the number of Euler steps. We use one checkpoint per training objective (seed 3402). For each planner, we measure $\sigma_1$ on the first candidate and estimate predictive dispersion from the other four plans.

\begin{table}[ht]
\caption{\textbf{Native endpoint Jacobians on historical scenes.} The fraction with $\sigma_1\leq1$ refers to the native training coordinates. Each row uses that planner's own dispersion and logged-overlap labels.}\label{tab:spectral-planners}
\experimenttable
\begin{tabular*}{\linewidth}{@{\extracolsep{\fill}}lrrrr@{}}\toprule
Planner & Median $\sigma_1$ & $\sigma_1\leq1$ & Dispersion $\rho$ & AUROC\\\midrule
FM1 & 0.058 & 98.61\% & 0.909 & 0.723\\
FM4 & 0.510 & 90.74\% & 0.805 & 0.665\\
FM10 & 0.635 & 83.97\% & 0.766 & 0.669\\
VP4 & 0.489 & 92.48\% & 0.783 & 0.674\\
MeanFlow & 0.068 & 98.03\% & 0.916 & 0.719\\\bottomrule
\end{tabular*}
\end{table}

\begin{figure*}[t]
\centering
\includegraphics[width=.96\textwidth]{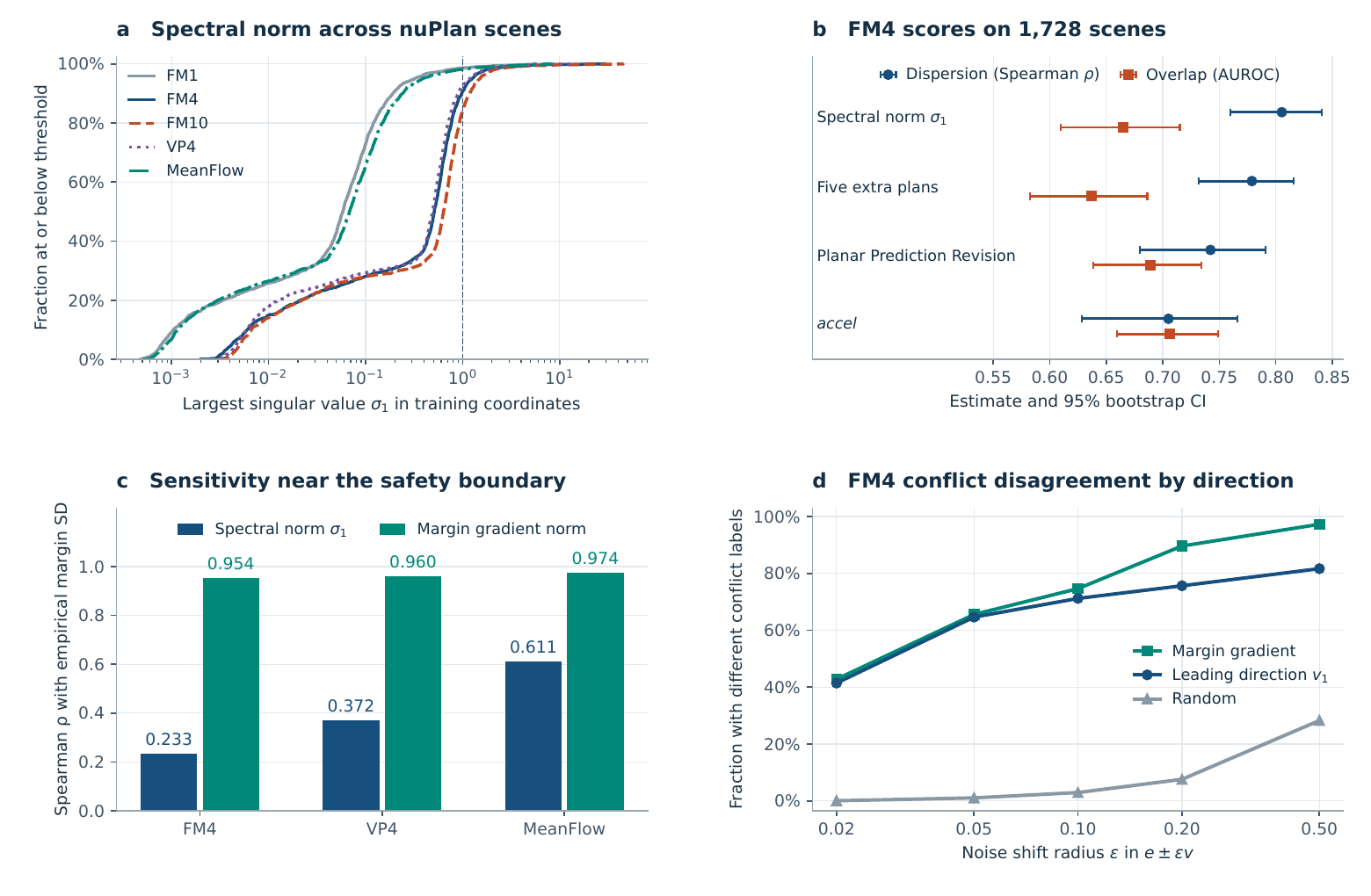}
\caption{\textbf{Action sensitivity and decision risk on nuPlan.}
\textbf{(a)} Empirical distributions of the native spectral norm. The vertical line marks unit amplification.
\textbf{(b)} First-candidate scores on the same historical scenes, with 95\% bootstrap intervals.
\textbf{(c)} Spearman correlations with the empirical standard deviation of the signed safety margin at the anchors in Table~\ref{tab:probability}.
\textbf{(d)} Fraction of FM4 anchors for which opposite shifts along a unit direction give different predicted conflict labels.}
\label{fig:spectral-nuplan}
\end{figure*}

Most sampled native Jacobians have spectral norm below one (Table~\ref{tab:spectral-planners}, Fig.~\ref{fig:spectral-nuplan}a). On FM4, the native spectral norm tracks dispersion more closely than \textit{accel} ($\Delta\rho=0.100$ [0.065, 0.140]) or the variance of five extra plans ($0.026$ [0.008, 0.046]). Yet its AUROC for the 189 first-candidate overlaps is lower than that of \textit{accel} by 0.042 [0.010, 0.075] and lower than that of the Jacobian violation probability by 0.146 [0.078, 0.211] (Fig.~\ref{fig:spectral-nuplan}b). The ranking also varies with speed. In a post hoc split at 1\,m/s, the dispersion correlations for the spectral norm and \textit{accel} are 0.576 and 0.226 at or above the threshold, and 0.808 and 0.827 below it.

Throughout this appendix we report pointwise 95\% percentile intervals from 10,000 paired bootstrap resamples of source recordings, conditional on the fitted planners. We compute differences before rounding. The reference dispersion in Table~\ref{tab:revision} uses four independent plans, so the correlations measure agreement with a finite-sample estimate.

\subsection{Sensitivity of the Physical Safety Margin}\label{app:spectral-projection}

Let $D$ decode the native action $y=F(e,C)$ into the 80 physical poses of $G(e,C)=D(y)$. Define $b=\nabla_y m(D(y),C)$, which includes the derivative of the decoder. Write $J=J_{\mathrm{native}}$. For a singular value decomposition $J=U\Sigma V^\top$ with left and right singular vectors $u_j$ and $v_j$, the chain rule gives
\begin{equation}\label{eq:spectral-margin}
 g=\nabla_e f=J^\top b,\quad
 \|g\|_2^2=\sum_{j=1}^{560}\sigma_j^2(u_j^\top b)^2 .
\end{equation}
Each direction contributes in proportion to its effect on the margin. Even when $\sigma_1$ dominates the spectrum, $|u_1^\top b|$ can vary across scenes. On the FM4 anchors its 10th and 90th percentiles are 0.046 and 7.026, although the median absolute cosine between $g$ and $v_1$ is 0.969.

We compare the three norms with the empirical margin standard deviation over the same 128 Gaussian perturbations per anchor as in Table~\ref{tab:probability}. The FM4, VP4 and MeanFlow anchors cover 44, 44 and 37 recordings, respectively. Figure~\ref{fig:spectral-nuplan}c shows the comparison in native coordinates.

\begin{table}[!ht]
\caption{\textbf{Sensitivity to initial noise in different output coordinates.} Spearman correlations with the empirical standard deviation of the signed safety margin.}\label{tab:spectral-coordinates}
\experimenttable
\begin{tabular*}{\linewidth}{@{\extracolsep{\fill}}lrrrr@{}}\toprule
Planner & Anchors & \shortstack[r]{Native\\spectral norm} & \shortstack[r]{Planar\\spectral norm} & \shortstack[r]{Margin\\gradient norm}\\\midrule
FM4 & 1,596 & 0.233 & 0.357 & \textbf{0.954}\\
VP4 & 1,662 & 0.372 & 0.514 & \textbf{0.960}\\
MeanFlow & 290 & 0.611 & 0.645 & \textbf{0.974}\\\bottomrule
\end{tabular*}
\end{table}

Does measuring sensitivity in physical coordinates account for the difference between the spectral norm and the margin gradient norm? Decoding the generated actions into planar trajectories increases the correlation with empirical margin variation from 0.233 to 0.357 on FM4, from 0.372 to 0.514 on VP4 and from 0.611 to 0.645 on MeanFlow (Table~\ref{tab:spectral-coordinates}). Nevertheless, the margin gradient norm remains more strongly correlated with margin variation across all three planners.

The corresponding differences between the margin gradient norm and the planar spectral norm are 0.598 [0.495, 0.689], 0.447 [0.367, 0.529] and 0.329 [0.182, 0.500]. Thus, the choice of output coordinates accounts for part of the observed gap. Even in physical coordinates, the spectral norm measures the maximum trajectory displacement without accounting for its alignment with the safety margin gradient.

This comparison changes the coordinate scale, segment weighting and treatment of heading simultaneously. It therefore does not isolate their individual contributions.

\subsection{Directional Perturbations near the Boundary}\label{app:spectral-directions}

To separate the direction of a perturbation from its size, we compare $e+\epsilon v$ and $e-\epsilon v$ for three choices of $v$. These are an independent random unit vector, $v_1$ and $g/\|g\|_2$. We hold the traffic forecast fixed and count pairs with opposite signs of the safety margin. Here $\epsilon$ specifies the length of a shift. In Table~\ref{tab:probability}, $\sigma$ specifies the standard deviation of each noise coordinate.

\begin{table}[ht]
\caption{\textbf{Conflict disagreement at $\epsilon=0.1$.} Each percentage counts pairs with one conflicting and one conflict-free plan among the indicated anchors.}\label{tab:spectral-directions}
\experimenttable
\begin{tabular*}{\linewidth}{@{\extracolsep{\fill}}lrrrr@{}}\toprule
Planner & Anchors & Random & $v_1$ & Margin gradient\\\midrule
FM4 & 1,596 & 2.94\% & 71.18\% & 74.62\%\\
VP4 & 1,662 & 3.07\% & 70.76\% & 75.63\%\\
MeanFlow & 290 & 1.03\% & 50.69\% & 52.76\%\\\bottomrule
\end{tabular*}
\end{table}

On FM4, 1,191 pairs disagree along the margin gradient and 1,136 along $v_1$, a difference of 3.45 percentage points [1.96, 5.23] (Table~\ref{tab:spectral-directions}). Compared with $v_1$, the margin gradient also increases disagreement by 4.87 percentage points [2.83, 6.90] for VP4 and 2.07 [0.36, 4.01] for MeanFlow. Both directions produce more disagreements than a random direction across the tested FM4 radii (Fig.~\ref{fig:spectral-nuplan}d).

Here $v_1$ maximizes local change in the native action, while $g/\|g\|_2$ maximizes the first-order increase in the margin.

\subsection{Local Violation Probability Estimation}\label{app:spectral-calibration}

To compare the information in each sensitivity measure under the same calibration protocol, we predict
\begin{equation}\label{eq:spectral-calibration}
 \hat p=\Phi\!\left(-\frac{\mu_m}{cs}\right),
 \qquad s\in\{1,\sigma_1,\sigma_{xy},\|g\|_2\}.
\end{equation}
For each planner and score we hold out one recording at a time and minimize Brier loss on the rest over 241 log-spaced values of $c$ from $10^{-4}$ to $10^2$. Table~\ref{tab:spectral-calibration} pools held-out predictions. In Table~\ref{tab:probability}, Fixed scale uses a development estimate and the Jacobian estimator uses $\sigma_m=0.1\|g\|_2$ directly.

\begin{table}[!ht]
\caption{\textbf{Brier loss under a common leave-one-recording-out calibration protocol.} The constant model uses $s=1$ in Eq.~\eqref{eq:spectral-calibration}.}\label{tab:spectral-calibration}
\experimenttable
\begin{tabular*}{\linewidth}{@{\extracolsep{\fill}}lrrrr@{}}\toprule
Planner & Constant & \shortstack[r]{Native\\spectral norm} & \shortstack[r]{Planar\\spectral norm} & \shortstack[r]{Margin\\gradient norm}\\\midrule
FM4 & 0.21721 & 0.22090 & 0.21773 & \textbf{0.19327}\\
VP4 & 0.22011 & 0.21893 & 0.21619 & \textbf{0.19510}\\
MeanFlow & 0.15210 & 0.14870 & 0.14591 & \textbf{0.12761}\\\bottomrule
\end{tabular*}
\end{table}

Measuring spectral sensitivity in physical coordinates reduces Brier loss for all three planners. However, on FM4, the difference between the calibrated planar spectral norm and a common scale is 0.00052 [$-0.00177$, 0.00272]. This interval includes zero, so we find no clear advantage over a common scale on FM4. In contrast, replacing the planar spectral norm with the margin gradient norm reduces Brier loss by 0.02446 [0.02089, 0.02862]. The margin gradient also yields the lowest Brier loss on VP4 and MeanFlow.

\begin{figure*}[t]
\centering
\includegraphics[width=\textwidth]{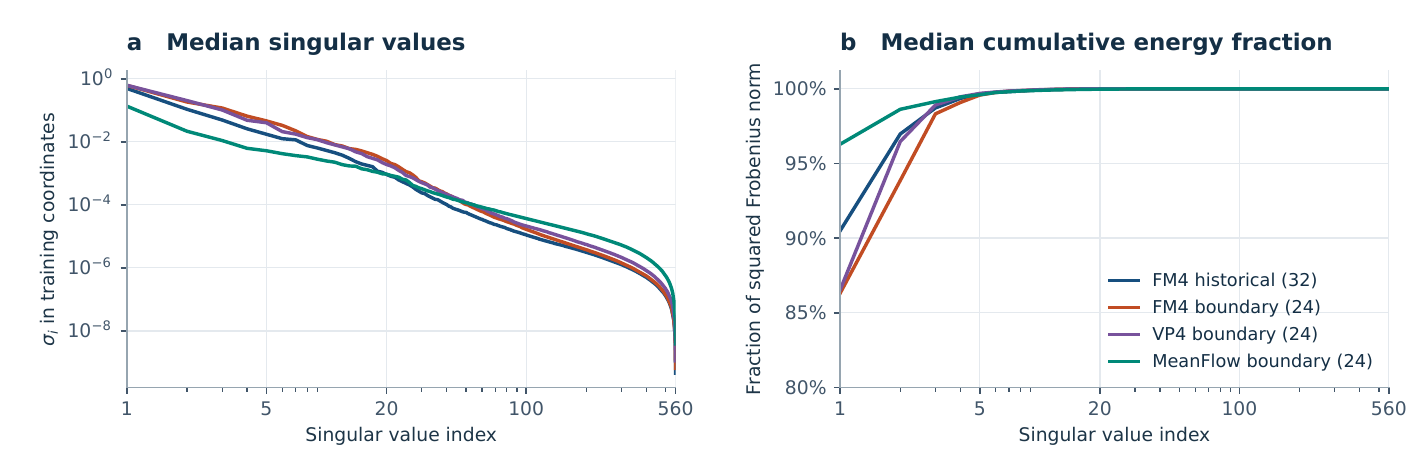}
\caption{\textbf{Direct checks of the native endpoint Jacobian.} The first batches from the four cohorts provide 104 explicit Jacobians in total. Left, median singular value at each index. Right, median fraction of the squared Frobenius norm captured by the leading singular values. Parentheses give batch sizes.}
\label{fig:spectral-checks}
\end{figure*}

As an exploratory check, we replace $\|g\|_2$ in Eq.~\eqref{eq:margin-scale} with the absolute central difference along $v_1$ at radius 0.02. This requires two extra plans per anchor and gives losses of 0.19501, 0.19769 and 0.12785 in table order, close to the full gradient results.

\subsection{Predictive Dispersion and Risk Identification}\label{app:spectral-risk}

Does closer agreement with predictive dispersion improve risk identification? On 35,154 nuPlan decisions, both spectral norms correlate more strongly with predictive dispersion than \textit{accel}. The planar spectral norm achieves the highest correlation among the four scores ($\rho=0.794$), yet its AUROC for detecting logged overlap is 0.649, compared with 0.678 for \textit{accel} and 0.727 for the Jacobian violation probability (Table~\ref{tab:spectral-risk}).

\begin{table}[!ht]
\caption{\textbf{Predictive dispersion and risk identification with fine-tuned FM4.} The first two metrics use 35,154 nuPlan decisions. We score the first candidate and estimate dispersion from the other four. Contact AUROC uses 11,895 eligible NAVTEST windows under a fixed first-candidate policy. Bold marks the best value among the four scores shown.}\label{tab:spectral-risk}
\experimenttable
\begin{tabular*}{\linewidth}{@{\extracolsep{\fill}}lrrr@{}}\toprule
Score & \shortstack[r]{Dispersion\\$\rho\,\uparrow$} & \shortstack[r]{Overlap\\AUROC $\uparrow$} & \shortstack[r]{Contact\\AUROC $\uparrow$}\\\midrule
\textit{accel} & 0.668 & 0.678 & 0.658\\
Native spectral norm & 0.786 & 0.655 & 0.653\\
Planar spectral norm & \textbf{0.794} & 0.649 & 0.659\\
Jacobian violation probability & 0.058 & \textbf{0.727} & \textbf{0.793}\\\bottomrule
\end{tabular*}
\end{table}

We observe a similar distinction on NAVTEST. Holding the execution policy fixed, the native and planar spectral norms achieve contact prediction AUROCs of 0.653 and 0.659, respectively, compared with 0.658 for \textit{accel} and 0.793 for the Jacobian violation probability. Negative nominal margin achieves an AUROC of 0.830 under this protocol.

These results show that a score can closely track predictive dispersion while providing limited information about whether a generated trajectory leads to contact. Figure~\ref{fig:spectral-decisions}a,b contrasts predictive dispersion with variation in the signed safety margin.

\begin{figure*}[t]
\centering
\includegraphics[width=\textwidth]{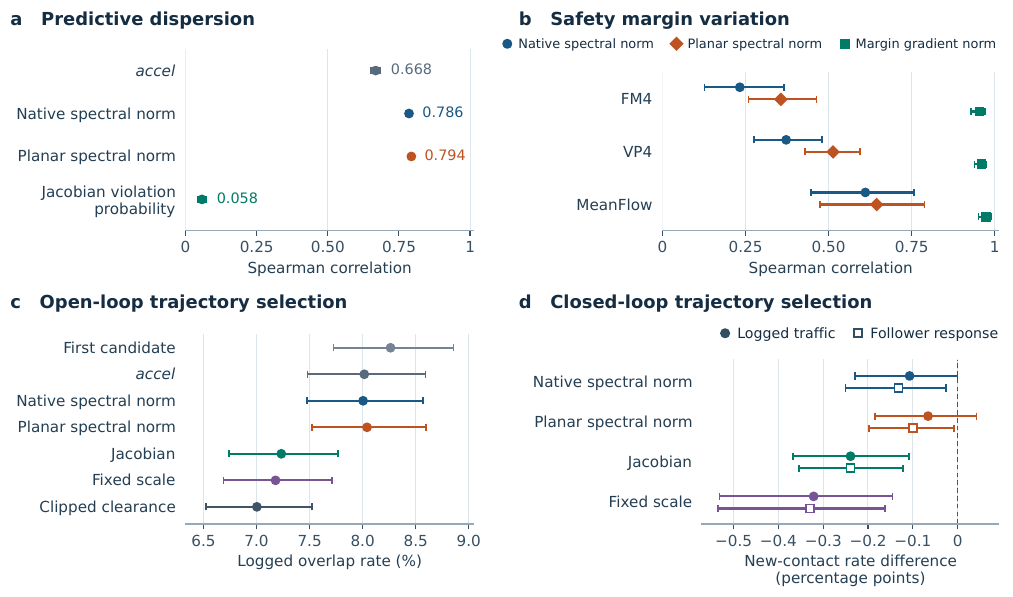}
\caption{\textbf{Jacobian spectral sensitivity and driving decisions.}
\textbf{(a)} Spearman correlation with predictive dispersion on 35,154 nuPlan decisions.
\textbf{(b)} Correlation with empirical safety margin variation at matched-margin anchors.
\textbf{(c)} Logged overlap rates under open-loop trajectory selection.
\textbf{(d)} Differences in new-contact rates relative to \textit{accel} under logged traffic and follower response. Error bars indicate pointwise 95\% paired bootstrap intervals over source recordings. Panels (a), (c) and (d) use fine-tuned FM4. In (d), negative differences indicate fewer new-contact windows than with \textit{accel}.}
\label{fig:spectral-decisions}
\end{figure*}

\subsection{Open-Loop Trajectory Selection}\label{app:spectral-selection}

We next examine whether spectral sensitivity improves trajectory selection. For each spectral norm, we select the candidate that minimizes the sum of the raw score and the penalties in Appendix~\ref{app:open-protocol}. On the 35,154 decisions in Section~\ref{sec:open}, the native spectral norm yields 2,814 logged overlaps, compared with 2,818 for \textit{accel}. The paired difference in overlap rates is $-0.011$ percentage points [$-0.185$, 0.159]. The planar spectral norm yields 2,827 overlaps. Jacobian selection yields 271 fewer overlaps than the native spectral norm, corresponding to a difference of 0.771 percentage points [0.588, 0.963] (Table~\ref{tab:spectral-selection}, Fig.~\ref{fig:spectral-decisions}c).

\begin{table}[!ht]
\caption{\textbf{Open-loop trajectory selection on 35,154 nuPlan decisions.} All selectors share five fine-tuned FM4 candidates per decision. We keep the first candidate when no actors are eligible. Replacement refers to the first candidate. ADE is the average displacement error relative to the logged trajectory.}\label{tab:spectral-selection}
\experimenttable
\begin{tabular*}{\linewidth}{@{\extracolsep{\fill}}lrrrr@{}}\toprule
Selector & \shortstack[r]{Logged\\overlaps $\downarrow$} & \shortstack[r]{Overlap\\rate $\downarrow$} & Replacement & \shortstack[r]{ADE\\(m)}\\\midrule
First candidate & 2,905 & 8.264\% & 0.00\% & 2.563\\
\textit{accel} & 2,818 & 8.016\% & 39.48\% & 2.503\\
Native spectral norm & 2,814 & 8.005\% & 56.82\% & 2.565\\
Planar spectral norm & 2,827 & 8.042\% & 76.68\% & 2.566\\
Jacobian & 2,543 & 7.234\% & 5.15\% & 2.550\\
Fixed scale & 2,524 & 7.180\% & 5.81\% & 2.550\\
Clipped clearance & \textbf{2,462} & \textbf{7.003\%} & 17.63\% & 2.549\\\bottomrule
\end{tabular*}
\end{table}

When candidates disagree on predicted conflict, the native spectral norm yields 55 fewer overlaps than \textit{accel}. However, it yields 18 additional overlaps when all candidates predict conflict and 33 additional overlaps when all candidates are conflict-free. These differences offset 51 of the 55 fewer overlaps observed in the disagreement subset (Table~\ref{tab:spectral-status}).

\begin{table}[!ht]
\caption{\textbf{Logged overlaps by candidate conflict status.} Disagreement means that one to four candidates conflict with the constant-velocity forecast. Native and Planar denote the two spectral norms.}\label{tab:spectral-status}
\experimenttable
\begin{tabular*}{\linewidth}{@{\extracolsep{\fill}}lrrrrr@{}}\toprule
\shortstack[l]{Candidate\\conflict status} & Decisions & \textit{accel} & Native & Planar & Jacobian\\\midrule
Disagreement & 2,966 & 672 & 617 & 616 & \textbf{332}\\
All conflicting & 6,451 & 1,221 & 1,239 & 1,240 & 1,244\\
All conflict-free & 25,358 & 922 & 955 & 968 & 964\\
No eligible actors & 379 & 3 & 3 & 3 & 3\\\bottomrule
\end{tabular*}
\end{table}

The spectral norms also differ in numerical scale, which affects the relative weight of the selection penalties. Without penalties, the native and planar spectral norms yield 2,830 and 2,831 overlaps, respectively. With within-candidate rank normalization and common penalties, the corresponding counts are 2,828 and 2,830. The similarity in overall overlap counts therefore persists under both controls. For rank normalization we map the five scores at each decision to $(r-1)/4$, where $r$ is the ascending rank with ties averaged.

On the separate 1,728 historical scenes, the native spectral norm, \textit{accel} and Jacobian selection yield 154, 171 and 152 logged overlaps with penalties, respectively. The paired difference between the native spectral norm and Jacobian selection is 0.12 percentage points [$-0.87$, 0.98].

\subsection{Closed-Loop Trajectory Selection}\label{app:spectral-closed}

We evaluate both spectral norms under closed-loop replanning using the NAVTEST protocol in Section~\ref{sec:closed}. Each policy selects from five candidates every 0.5\,s and subsequently replans from its own execution history. We evaluate new contacts on 12,145 initially contact-free windows under each traffic model.

\begin{table}[!ht]
\caption{\textbf{Closed-loop trajectory selection on NAVTEST with fine-tuned FM4.} We count new-contact windows among 12,145 initially contact-free starts and first-candidate replacements over all 97,168 decisions per traffic model. Logged denotes logged traffic and Follower denotes follower response. Bold marks the fewest contacts and the lowest replacement rate among active selectors.}\label{tab:spectral-closed}
\experimenttable
\begin{tabular*}{\linewidth}{@{\extracolsep{\fill}}lrrrr@{}}\toprule
 & \multicolumn{2}{c}{New contacts $\downarrow$} & \multicolumn{2}{c@{}}{Replacement}\\
\cmidrule(lr){2-3}\cmidrule(l){4-5}
Selector & Logged & Follower & Logged & Follower\\\midrule
First candidate & 219 & 195 & 0.00\% & 0.00\%\\
\textit{accel} & 217 & 195 & 47.23\% & 47.30\%\\
Native spectral norm & 204 & 179 & 60.78\% & 60.79\%\\
Planar spectral norm & 209 & 183 & 77.34\% & 77.35\%\\
Jacobian & 188 & 166 & \textbf{2.87\%} & \textbf{2.89\%}\\
Fixed scale & \textbf{178} & \textbf{155} & 3.90\% & 3.89\%\\\bottomrule
\end{tabular*}
\end{table}

Under logged traffic, the native and planar spectral norms yield 204 and 209 new-contact windows, respectively, compared with 217 for \textit{accel}. Both paired confidence intervals for the differences in contact rates include zero. With follower response, the corresponding counts decrease to 179 and 183, compared with 195 for \textit{accel}. The paired differences are $-0.132$ [$-0.250$, $-0.026$] and $-0.099$ [$-0.198$, $-0.008$] percentage points, respectively (Table~\ref{tab:spectral-closed}, Fig.~\ref{fig:spectral-decisions}d).

Jacobian selection yields 188 new-contact windows under logged traffic and 166 with follower response. Although both counts are lower than those of the native spectral norm, the paired confidence intervals include zero in both settings. Relative to the planar spectral norm, Jacobian selection reduces new-contact rates by 0.173 [0.067, 0.273] and 0.140 [0.045, 0.230] percentage points, respectively.

{\clubpenalty=10000 The selectors also differ substantially in how often they replace the first candidate. Under logged traffic, the native and planar spectral norms replace 60.78\% and 77.34\% of first candidates, respectively, compared with 2.87\% for Jacobian selection. Fixed scale yields the fewest new-contact windows in both settings, consistent with Appendix~\ref{app:fixed-scale}.\par}

We added the planar spectral norm as an exploratory closed-loop comparison after examining the open-loop and matched-margin results.

\subsection{Numerical Checks and Computational Cost}\label{app:spectral-compute}

The historical analysis uses 15,552 native spectral estimates, covering five FM4 candidates and the first candidate for each of four other solver configurations in 1,728 scenes. The 3,548 matched-margin anchors bring the native total for these two analyses to 19,100. We additionally compute the planar spectral norm for the first FM4 candidate in each historical scene and for all 3,548 anchors.

For these analyses we estimate both norms with ten Krylov iterations using Jacobian products, repeating with 20 if the maximum relative residual exceeds $10^{-3}$. For an orthonormal basis $Q$ of the Krylov subspace of $J^\top J$, we compute the largest eigenpair of $(JQ)^\top JQ$ on the CPU. Its unit eigenvector mapped through $Q$ gives the leading direction for the chosen output coordinates. Across 104 checks against direct singular value decomposition, the maximum relative error in $\sigma_1$ is below $6.64\times10^{-7}$. For the same 104 examples, the maximum relative error in $\sigma_{xy}$ is below $1.5\times10^{-6}$.

Figure~\ref{fig:spectral-checks} shows the singular spectra of these batches. The leading singular value accounts for a median 90.5\% of the squared Frobenius norm on the historical FM4 batch and 86.3\% on the FM4 boundary batch. Even a dominant mode must project onto the margin gradient in action space to affect the decision (Eq.~\ref{eq:spectral-margin}).

We also recompute logged overlap from the decoded trajectories. All 8,640 historical FM4 labels agree with the archived labels, including 926 overlaps. The first candidates match the archived planar coordinates exactly. For the remaining candidates the maximum coordinate difference is below 0.8\,mm.

In the 14 historical scenes without eligible actors, we assign $-\mu_m$ the lowest risk rank and set the margin gradient norm and violation probability to zero (Table~\ref{tab:revision}). All selectors keep the first plan in these scenes.

On the formal benchmarks, we start with five Krylov iterations and expand the subspace to 7, 10, 15 or 24 iterations as needed until the maximum relative eigenpair residual in the batch is at most $0.002$. For 640 candidates from 128 nuPlan decisions, the maximum relative differences from a separate ten-step calculation are below $2\times10^{-6}$ for $\sigma_1$ and $3\times10^{-6}$ for $\sigma_{xy}$. All 175,770 open-loop candidates match the archived planar positions and headings exactly.

On NAVTEST, we measure both spectral norms over the full 80-step output and track the first four seconds of each selected plan, replanning every 0.5\,s. At shared histories the largest planar coordinate difference from the archived candidates is below 0.44\,mm. We use the archived candidates at these states to preserve exact pairing. Each policy makes 97,168 decisions per traffic model. Until the follower responds, the two traffic models share the same history for that policy. After a response, we recompute the candidates at each subsequent decision, for 12,434 decisions with the native spectral norm and 12,476 with the planar spectral norm.

\begin{table}[ht]
\caption{\textbf{Generation and scoring on an A100.} Time per batch and peak allocated GPU memory at batch size 24. The batch-size-16 timings in Section~\ref{sec:tests} use a separate protocol.}\label{tab:spectral-compute}
\experimenttable
\begin{tabular*}{\linewidth}{@{\extracolsep{\fill}}lrr@{}}\toprule
Score & Time (ms) & Memory (MB)\\\midrule
\textit{accel} & 49.9 & 144\\
Jacobian violation probability & 98.0 & 805\\
Native spectral norm (10 steps) & 1,359.7 & 1,634\\\bottomrule
\end{tabular*}
\end{table}

\newpage
\paragraph{Timing protocol.}
We fix a batch of 24 FM4 anchors and reuse the same scene encoding for every score. The timed region includes the forward pass through all four steps, trajectory decoding and score computation. We synchronize the A100 before and after each timed call and randomize the order of methods within each trial. Table~\ref{tab:spectral-compute} reports medians over ten trials following two warm-ups.

The ten-step native spectral estimate takes $13.9\times$ as long as the Jacobian violation probability in this implementation. The spectral calculation requires repeated products with $J$ and $J^\top$ and includes the CPU eigensolve. Differentiating the signed safety margin yields the gradient in one VJP and avoids computing any singular vectors.

The Jacobian spectral norm provides a useful measure of local action sensitivity and closely tracks predictive dispersion in our experiments. Its effectiveness for trajectory selection varies across evaluation settings. Measuring sensitivity in physical coordinates improves agreement with empirical safety margin variation, although a substantial gap remains relative to the margin gradient. Together, these results highlight the importance of accounting for both the direction of trajectory perturbations relative to the physical decision boundary and the nominal safety margin.
\endgroup